\documentclass[10pt,letterpaper]{article}
\usepackage{amsmath}
\usepackage{imprintx-report}

\newcommand{\ReportTitle}{{\fontsize{18.5}{21}\selectfont EgoTUI:} Egocentric Tactile Universal Interface from Human to Humanoid}
\newcommand{\ReportAuthors}{{\raggedright\bfseries Junhang~Wei\textsuperscript{1,*\,\dag}, Wenjia~Li\textsuperscript{1,*}, Chaofan~Zhang\textsuperscript{2,*}, Ziming~Dou\textsuperscript{1}, Wenkai~Xie\textsuperscript{1}, Zhentao~Fu\textsuperscript{1}, Xingyu~Zhang\textsuperscript{1,2}, Shengxuan~Fan\textsuperscript{1,2}, Ziyi~Wang\textsuperscript{1}, Wenxuan~Ma\textsuperscript{1,2}, Chao~Xue\textsuperscript{1,2}, Xin~Hu\textsuperscript{1}, Shuo~Wang\textsuperscript{2}, Bibo~Fei\textsuperscript{1}, Shaowei~Cui\textsuperscript{1,2,\ddag}\par}%
\vspace{2.5pt}{\sffamily\fontsize{9.2}{12}\selectfont\color{ImprintBody}\textsuperscript{1}ImprintX Robotics\quad\textsuperscript{2}Institute of Automation, Chinese Academy of Sciences (CASIA)}\par
\vspace{1.5pt}{\sffamily\fontsize{8.2}{11}\selectfont\color{ImprintMuted}\textsuperscript{*}Equal contribution\enspace\textperiodcentered\enspace\textsuperscript{\dag}Project leader\enspace\textperiodcentered\enspace\textsuperscript{\ddag}Corresponding author: \href{mailto:cuishaowei@imprintx.cn}{\texttt{cuishaowei@imprintx.cn}}}}
\newcommand{\ReportDate}{December 2026}
\newcommand{\ReportURL}{}
\newcommand{\ReportResources}{%
  \reportlink[globe]{https://dev.imprintx.cn/egotui}{Project Page}\hspace{0.55em}%
  \reportlink[hand-paper]{https://imprintx.com/en/products/imprint-glove}{Imprint TUI}\hspace{0.55em}%
  \reportlink[microchip]{https://imprintx.com/en/products/imprint-egotac}{Imprint FeelHub}}
\hypersetup{pdftitle={EgoTUI: Egocentric Tactile Universal Interface from Human to Humanoid},
}

\newlength{\ReportTableWidth}

\makeatletter
\AtBeginDocument{\if@filesw\immediate\write\@auxout{\string\citation{egotui:bibstyle}}\fi}
\makeatother
\begin{document}
\makeReportTitle

\noindent\hfill\begin{minipage}{0.92\linewidth}
  \centering
  \captionsetup{type=figure,font=imprintteasercap,skip=4pt}%
  \includegraphics[width=\linewidth]{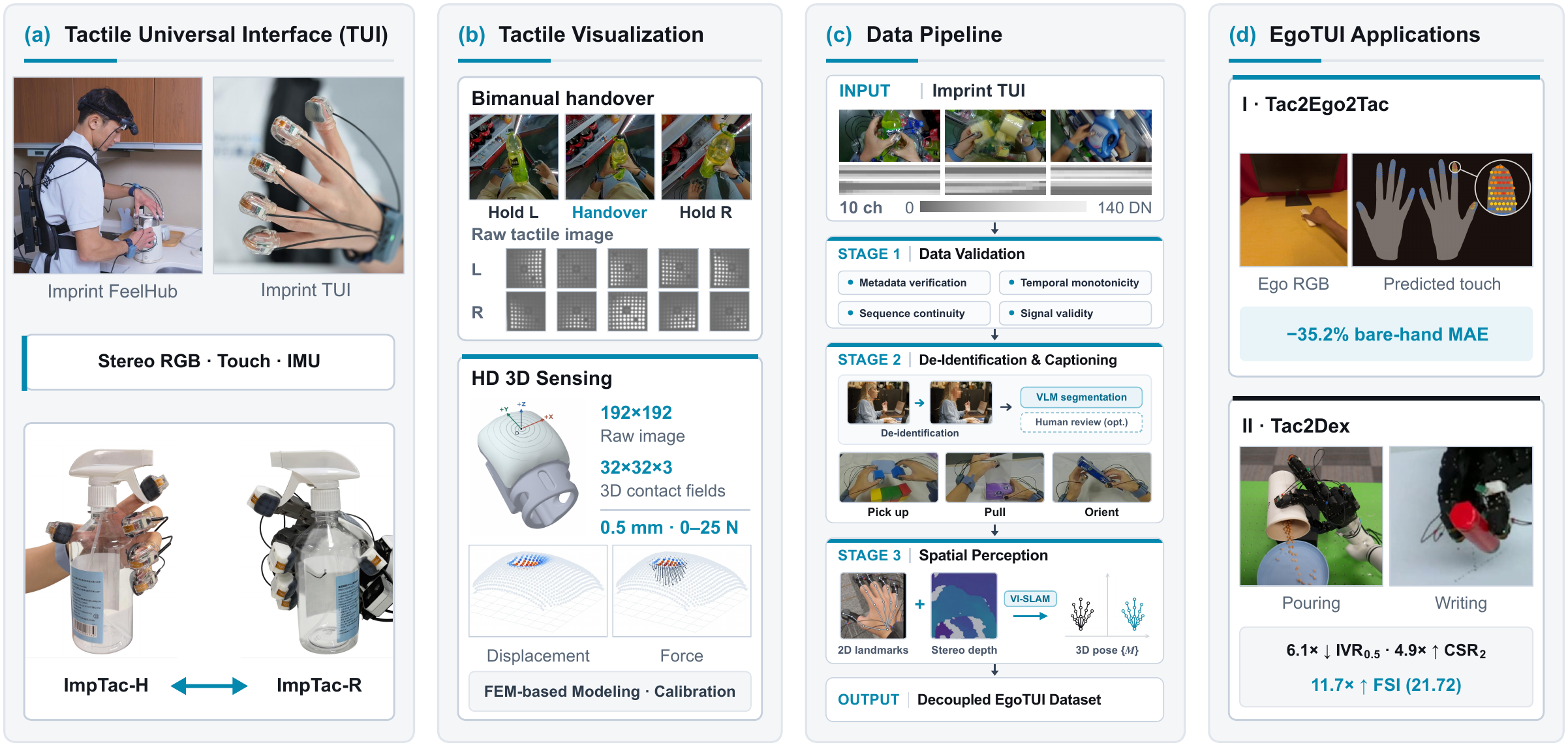}
  \caption[]{\textbf{Overview of the EgoTUI egocentric vision--tactile infrastructure.}
  \textbf{(a)}~\textbf{Tactile Universal Interface (TUI)}: \textbf{Imprint FeelHub} integrates stereo RGB, head/wrist IMUs, and bimanual \textbf{Imprint TUI} units, mounting identical ImpTac modules on human (\textbf{ImpTac-H}) and robotic (\textbf{ImpTac-R}) fingers~\cite{imprintxTUI,imprintxFeelHub}.
  \textbf{(b)}~\textbf{Tactile visualization}: bimanual handover tactile images and FEM-calibrated 3D displacement and contact force fields ($32 \times 32$ grid).
  \textbf{(c)}~\textbf{Data pipeline}: three-stage validation, de-identification and captioning, and stereo--SLAM spatial perception exporting decoupled datasets.
  \textbf{(d)}~\textbf{EgoTUI applications}: bare-hand tactile transfer (\textbf{Tac2Ego2Tac}) and tactile-grounded dexterous manipulation (\textbf{Tac2Dex}).}
  \label{fig:overview}
\end{minipage}\hfill\null\par\vspace{7pt}

\begin{reportabstract}
Egocentric human video scales dexterous manipulation data collection yet lacks the high-dimensional tactile sensing needed for contact-rich tasks. Parallel-jaw grippers and bulky  visuotactile sensors make data collection with bare hands unfeasible, whereas tactile gloves and exoskeletons provide only sparse or scalar tactile measurements while obscuring hand appearance. \textbf{EgoTUI} is an egocentric vision--tactile infrastructure designed to acquire high-dimensional tactile signals without compromising egocentric visual observation or human--robot hardware parity (Figure \ref{fig:overview}). EgoTUI centers on the \textbf{Imprint Tactile Universal Interface (Imprint TUI)}---deployed within the \textbf{Imprint FeelHub} capture system---paired with physics-grounded tactile modeling and a data processing platform (\textbf{Imprint Workbench}). Specifically, identical ImpTac tactile modules mount on human fingers (\textbf{ImpTac-H}) and robotic fingers (\textbf{ImpTac-R}) in a shared coordinate frame, eliminating cross-sensor heterogeneity. Leaving the palm and finger shafts uncovered preserves natural dexterity and bare-skin cues. A sensing model trained with motorized positioning stage calibration and finite-element-method (FEM) data augmentation maps raw tactile images to spatially resolved \textbf{3D displacement and contact force fields}, along with resultant forces. \textbf{Imprint Workbench} converts raw FeelHub recordings into validated, de-identified multimodal datasets with semantic captions and 3D spatial annotations. For spatial perception, stereo geometry and simultaneous localization and mapping (SLAM) recover 3D hand poses in world coordinates under severe occlusion. The platform retains \textbf{continuous vision--tactile streams through occlusion} and exports 3D trajectories only when geometrically verified.

\textbf{Two Downstream Applications:} \textbf{(1)~Tac2Ego2Tac} extends calibrated tactile supervision to bare-hand video, using the palm and finger shafts left exposed by Imprint TUI for localized Tac2Ego editing with minimal RGB domain shift and transferring calibrated tactile ground truth to Ego2Tac predictors via one-time encoder alignment. It reduces bare-hand intensity mean absolute error (MAE) on PressureVision by $35.2\%$ ($0.57$ vs.\ $0.88$) while achieving the lowest error on the tactile-glove OpenTouch benchmark. 
\textbf{(2)~Tac2Dex} transfers multimodal human manipulation experience acquired via Imprint FeelHub to a dexterous robotic hand. Specifically, we propose contact-aware retargeting to map human motions onto effective dexterous hand trajectories, and pair a diffusion-based policy with a tactile controller for policy learning and real-world deployment. Compared with baseline methods, contact-aware retargeting achieves the lowest object pose tracking errors ($0.98\,\mathrm{mm}$ in translation and $0.82^\circ$ in rotation), while reducing the interpenetration violation rate and increasing the active-contact satisfaction rate. 
Tac2Dex is further validated by real-world bean pouring and hand writing manipulation experiments.

\end{reportabstract}
\section{Introduction}\label{sec:intro}
\begin{figure}[!htbp]
  \centering
  \includegraphics[width=0.85\linewidth]{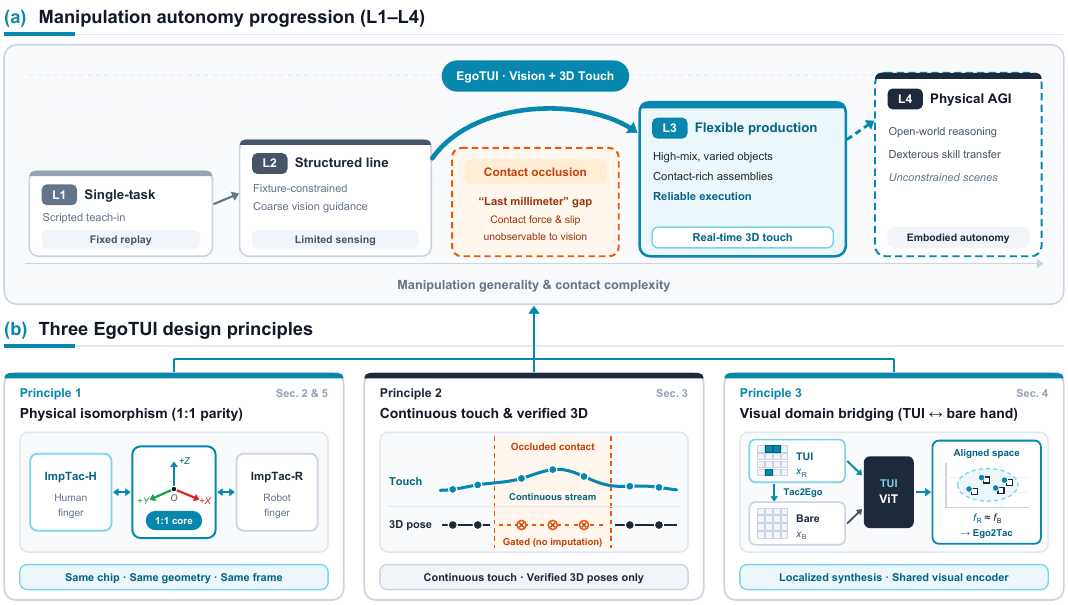}
  \caption[]{\textbf{Manipulation autonomy tiers (L1--L4) and EgoTUI's three principles.} \textbf{(a)}~Four-tier progression~\cite{pan2012programming,pedersen2016skills,villani2018hrc,billard2019trends}: L1--L2 cells rely on scripted replay and rigid fixtures, whereas vision-dominant pipelines stall before reliable \textbf{L3 flexible production} under contact occlusion. Incorporating direct tactile sensing removes this bottleneck to enable reliable L3 flexible production and accelerate progress toward \textbf{L4 Physical AGI}. \textbf{(b)}~Three principles supporting this transition: physical isomorphism with 1:1 human--robot sensor parity (Section~\ref{sec:hardware}), uninterrupted tactile capture with verified 3D geometry under occlusion (Section~\ref{sec:pipeline}), and hardware-enabled visual domain bridging to bare-hand video (Section~\ref{sec:tac2ego}).}
  \label{fig:autonomy}
\end{figure}

Drawing on levels-of-autonomy principles from AI capability taxonomies, autonomous driving, and robotics~\cite{parasuraman2000levels,beer2014lora,yang2017loa,sae2021j3016}, we frame embodied manipulation across four capability tiers (Figure~\ref{fig:autonomy}a)~\cite{billard2019trends}. At \textbf{L1} (\emph{single-task automation}) and \textbf{L2} (\emph{structured line automation}), robotic cells execute scripted teach-in replay or fixture-constrained routines with limited sensing and manual changeover~\cite{pan2012programming,pedersen2016skills,villani2018hrc}. \textbf{L3} (\emph{flexible production}) demands adaptive, high-mix manipulation involving diverse objects, variable tolerances, and contact-rich assemblies~\cite{pedersen2016skills,ravichandar2020lfd}. At the top tier, \textbf{L4} (\emph{Physical Artificial General Intelligence, Physical AGI}) represents general-purpose embodied autonomy with open-world reasoning, dexterous skill transfer, and reliable execution in unconstrained environments. Even reliable \textbf{L3 flexible production} remains an open challenge today. Vision-dominant systems handle coarse geometric variation, yet they routinely stall and require human intervention whenever physical contact deviates from modeling assumptions. Overcoming this L3 bottleneck to advance toward L4 Physical AGI requires resolving the ``last millimeter'' of physical contact (Figures~\ref{fig:overview} and~\ref{fig:autonomy}). Evidence from human sensorimotor neuroscience~\cite{johansson2009coding} and robotic manipulation theory~\cite{dahiya2010tactile,mason2018toward,billard2019trends,cui2021toward} shows that contact onset, grip-to-load force coordination, incipient slip arrest, and object handover are governed by local frictional mechanics. These local mechanics remain unobservable from kinematic priors and cameras alone. Fingertip tactile sensing is therefore essential to measure contact forces and deformation in real time, providing the physical feedback needed for reliable L3 flexible production.

\topic{Beyond teleoperation: Scaling tactile capture.}
Large-scale \textit{robot teleoperation} corpora such as Open X-Embodiment~\cite{openx2024embodiment}, DROID~\cite{khazatsky2024droid}, RoboMIND~\cite{wu2025robomind}, and AgiBot World~\cite{bu2025agibot} advance visuomotor policy learning. However, teleoperation remains hardware-bound, labor-intensive, and difficult to scale to bimanual dexterous manipulation. To decouple data collection from robot arms, recent work explores two main classes of \textit{robot-free} capture systems. First, handheld parallel-jaw tools provide jaw-level sensor parity, including vision-only UMI~\cite{chi2024umi}; force-sensing ForceMimic~\cite{liu2025forcemimic}; optical visuotactile ViTaMIn~\cite{liu2025vitamin}, ViTaMIn-B~\cite{li2025vitaminb}, and FreeTacMan~\cite{wu2025freetacman}; and piezoresistive Touch in the Wild~\cite{zhu2025touchwild}. Yet these tools cannot capture five-finger dexterity. Second, kinematic rigs (AirExo~\cite{fang2024airexo}, DexCap~\cite{wang2024dexcap}), haptic gloves (DOGlove~\cite{zhang2025doglove}), and hand exoskeletons (DexUMI~\cite{xu2025dexumi}) omit tactile sensing, focus on teleoperation feedback, or constrain and occlude the hand. \textit{Egocentric human video} offers far greater scalability, as demonstrated by Ego4D~\cite{grauman2022ego4d}, Ego-Exo4D~\cite{grauman2024egoexo4d}, EgoDex~\cite{hoque2026egodex}, and world-action pre-training in Dyna-2~\cite{dyna2026dyna2}. Even so, vision-only capture faces fundamental partial observability during contact-rich manipulation~\cite{kroemer2021review,cui2021toward}. Fingers wrapping around an object occlude the contact patch from head-mounted cameras precisely when contact onset, shear loading, incipient slip, and load migration occur. Although an object appears static in RGB frames, the mechanical state governing grasp stability evolves beneath the fingertips. Recent visuotactile studies confirm that direct tactile sensing is required to close this control gap~\cite{suresh2024neuralfeels,zhao2025ftac}. Closing both the scaling and observability gaps therefore requires pairing egocentric human capture with reliable tactile sensing.

\topic{Trade-offs in current tactile hardware.}
Existing tactile hardware faces trade-offs across \emph{wearability}, \emph{bare-hand visibility}, \emph{tactile dimensionality}, and \emph{human--robot parity} (Table~\ref{tab:comparison}):
\begin{itemize}
  \item \emph{Robot-mounted fingertip and skin sensors} capture rich local contact on robotic hands, including optical GelSight~\cite{yuan2017gelsight}, DIGIT~\cite{lambeta2020digit}, TacTip~\cite{wardcherrier2018tactip}, and DIGIT~360~\cite{lambeta2024digit360}, magnetic AnySkin~\cite{bhirangi2025anyskin}, piezoresistive 3D-ViTac~\cite{huang2024vitac}, opto-triboelectric SuperTac~\cite{li2026supertac}, and full-hand F-TAC Hand~\cite{zhao2025ftac}. However, the optical cavities, rigid housings, and robot-bound form factors of these devices prevent natural five-finger human wear.
  \item \emph{Full-hand tactile gloves} scale five-finger capture across piezoresistive, conductive-thread, e-skin, magnetic, and knit capacitive arrays, including STAG~\cite{sundaram2019stag}, ActionSense~\cite{delpreto2022actionsense}, OpenTouch~\cite{song2025opentouch}, TouchScale~\cite{li2026touchscale}, TouchAnything~\cite{zhou2026touchanything}, Ego2Real~\cite{bao2026ego2real}, Meta OSMO~\cite{yin2026osmo}, and Meta Tactus~\cite{guan2026tactus}. Full gloves obscure natural bare-skin cues and typically measure scalar pressure or sparse tactile elements (taxels) rather than sub-millimeter 3D fingertip force and displacement fields. Aside from OSMO, which uses a sparse magnetic layout, these gloves also differ physically from robotic sensors. Feature-space alignment methods such as LingBot-Touch~\cite{han2026lingbottouch} bridge heterogeneous sensors post hoc, yet they cannot recover unmeasured shear or establish 1:1 physical parity.
  \item \emph{Bare-hand video and proxy-contact corpora} preserve natural bare-hand appearance across benchtop PressureVision~\cite{grady2022pressurevision}; the 3D hand--object datasets HOT3D~\cite{banerjee2025hot3d} and ARCTIC~\cite{fan2023arctic}; and the egocentric corpora EgoDex~\cite{hoque2026egodex}, NVIDIA EgoScale~\cite{zheng2026egoscale}, and Being-H0.7~\cite{luo2026beingh07} (with geometry-proxy TactoHand~\cite{xi2026tactohand}). However, these corpora infer contact from geometry instead of measuring physical force under occlusion.
\end{itemize}

\begin{table}[!htbp]
  \centering
  \caption[]{\textbf{Comparison of EgoTUI with existing tactile and egocentric systems.} Systems are grouped by device category. EgoTUI combines five-finger wearability, an exposed palm and finger shafts, 1:1 physical isomorphism, spatially resolved 3D tactile fields, and separate exports for continuous observation streams and verified 3D hand trajectories (DoF: degrees of freedom; EMG: electromyography; Sync.: synchronized; parenthetical numbers denote taxel or sensor counts; \textcolor{ImprintAccent}{$\checkmark$}: full support;\ \textcolor{PendingInk}{$\triangle$}: partial or restricted;\ \textcolor{ImprintMuted}{\textbf{--}}: absent).}
  \label{tab:comparison}
  \scriptsize\setlength{\tabcolsep}{2.3pt}\renewcommand{\arraystretch}{1.08}\setlength{\extrarowheight}{0pt}
  \begin{tabularx}{\linewidth}{@{\hspace{4pt}}>{\raggedright\arraybackslash}X c l c c c l l@{\hspace{4pt}}}
    \toprule
    \tableheadrow
    \sffamily\textbf{System / Corpus} & \sffamily\textbf{Year} & \sffamily\textbf{Form Factor} & \sffamily\textbf{5-Finger} & \sffamily\textbf{Bare Skin} & \sffamily\textbf{1:1 Parity} & \sffamily\textbf{Tactile Sensing} & \sffamily\textbf{Sync \& 3D Verification} \\
    \midrule
    \multicolumn{8}{@{\hspace{4pt}}l}{\sffamily\bfseries\color{ImprintAccent}Robot-Mounted Fingertip \& Skin Sensors} \\
    GelSight~\cite{yuan2017gelsight} & 2017 & Robot fingertip & \textcolor{ImprintMuted}{\textbf{--}} & \textcolor{ImprintMuted}{\textbf{--}} & \textcolor{ImprintMuted}{\textbf{--}} & Optical visuotactile & Per-sensor \textperiodcentered\ N/A \\
    DIGIT~\cite{lambeta2020digit} & 2020 & Robot fingertip & \textcolor{ImprintMuted}{\textbf{--}} & \textcolor{ImprintMuted}{\textbf{--}} & \textcolor{ImprintMuted}{\textbf{--}} & Optical visuotactile & Per-sensor \textperiodcentered\ N/A \\
    DIGIT 360 (Meta)~\cite{lambeta2024digit360} & 2024 & Robot fingertip & \textcolor{ImprintMuted}{\textbf{--}} & \textcolor{ImprintMuted}{\textbf{--}} & \textcolor{ImprintMuted}{\textbf{--}} & Multimodal optical & On-chip \textperiodcentered\ N/A \\
    AnySkin~\cite{bhirangi2025anyskin} & 2025 & Magnetic skin & \textcolor{ImprintMuted}{\textbf{--}} & \textcolor{ImprintMuted}{\textbf{--}} & \textcolor{ImprintMuted}{\textbf{--}} & 3-axis magnetic (5) & Per-sensor \textperiodcentered\ N/A \\
    3D-ViTac~\cite{huang2024vitac} & 2024 & Robot finger pad & \textcolor{ImprintMuted}{\textbf{--}} & \textcolor{ImprintMuted}{\textbf{--}} & \textcolor{ImprintMuted}{\textbf{--}} & Piezoresistive (16$\times$16) & RGB-D \textperiodcentered\ 3D cloud \\
    F-TAC Hand~\cite{zhao2025ftac} & 2025 & Tactile robot hand & \textcolor{ImprintMuted}{\textbf{--}} & \textcolor{ImprintMuted}{\textbf{--}} & \textcolor{ImprintMuted}{\textbf{--}} & Full-hand optical (70\%) & On-hand \textperiodcentered\ N/A \\
    \midrule
    \multicolumn{8}{@{\hspace{4pt}}l}{\sffamily\bfseries\color{ImprintAccent}Full-Hand Tactile Gloves} \\
    STAG (MIT)~\cite{sundaram2019stag} & 2019 & Full-hand glove & \textcolor{ImprintAccent}{$\checkmark$} & \textcolor{ImprintMuted}{\textbf{--}} & \textcolor{ImprintMuted}{\textbf{--}} & Piezoresistive (548) & Sensor-only \textperiodcentered\ N/A \\
    ActionSense (MIT)~\cite{delpreto2022actionsense} & 2022 & Multi-sensor rig & \textcolor{ImprintAccent}{$\checkmark$} & \textcolor{ImprintMuted}{\textbf{--}} & \textcolor{ImprintMuted}{\textbf{--}} & Conductive glove + EMG & Sync. \textperiodcentered\ IMU + gaze \\
    OpenTouch~\cite{song2025opentouch} & 2025 & Full-hand glove & \textcolor{ImprintAccent}{$\checkmark$} & \textcolor{ImprintMuted}{\textbf{--}} & \textcolor{ImprintMuted}{\textbf{--}} & Piezoresistive (169) & Sync. \textperiodcentered\ tracked glove \\
    TouchScale (Tachin)~\cite{li2026touchscale} & 2026 & Full-hand glove & \textcolor{ImprintAccent}{$\checkmark$} & \textcolor{ImprintMuted}{\textbf{--}} & \textcolor{ImprintMuted}{\textbf{--}} & E-skin array (880) & Shared clock \textperiodcentered\ RGB-D \\
    TouchAnything~\cite{zhou2026touchanything} & 2026 & Full-hand glove & \textcolor{ImprintAccent}{$\checkmark$} & \textcolor{ImprintMuted}{\textbf{--}} & \textcolor{ImprintMuted}{\textbf{--}} & Pressure array & Sync. \textperiodcentered\ multi-view \\
    Ego2Real~\cite{bao2026ego2real} & 2026 & Full-hand glove & \textcolor{ImprintAccent}{$\checkmark$} & \textcolor{ImprintMuted}{\textbf{--}} & \textcolor{ImprintMuted}{\textbf{--}} & Full-palm array & Sync. \textperiodcentered\ RGB-D pose \\
    OSMO (Meta)~\cite{yin2026osmo} & 2026 & Tactile glove & \textcolor{ImprintAccent}{$\checkmark$} & \textcolor{ImprintMuted}{\textbf{--}} & \textcolor{PendingInk}{$\triangle$} & 3-axis magnetic (12) & Vision \textperiodcentered\ glove matching \\
    Tactus (Meta)~\cite{guan2026tactus} & 2026 & Knit glove & \textcolor{ImprintAccent}{$\checkmark$} & \textcolor{ImprintMuted}{\textbf{--}} & \textcolor{ImprintMuted}{\textbf{--}} & Capacitive (47) & 16-IMU pose \textperiodcentered\ calibrated \\
    \midrule
    \multicolumn{8}{@{\hspace{4pt}}l}{\sffamily\bfseries\color{ImprintAccent}Bare-Hand Egocentric Video \& World-Action Corpora} \\
    PressureVision~\cite{grady2022pressurevision} & 2022 & Bare-hand benchtop & \textcolor{ImprintAccent}{$\checkmark$} & \textcolor{ImprintAccent}{$\checkmark$} & \textcolor{ImprintMuted}{\textbf{--}} & Tabletop pressure pad & Multi-view \textperiodcentered\ static pad \\
    ARCTIC~\cite{fan2023arctic} & 2023 & Multi-view video & \textcolor{ImprintAccent}{$\checkmark$} & \textcolor{ImprintAccent}{$\checkmark$} & \textcolor{ImprintMuted}{\textbf{--}} & None (3D proximity) & Optical markers \\
    HOT3D~\cite{banerjee2025hot3d} & 2025 & Bare-hand video & \textcolor{ImprintAccent}{$\checkmark$} & \textcolor{ImprintAccent}{$\checkmark$} & \textcolor{ImprintMuted}{\textbf{--}} & None (3D proximity) & Aria 3D tracking \\
    EgoDex~\cite{hoque2026egodex} & 2026 & Bare-hand video & \textcolor{ImprintAccent}{$\checkmark$} & \textcolor{ImprintAccent}{$\checkmark$} & \textcolor{ImprintMuted}{\textbf{--}} & None (vision-only) & Headset \textperiodcentered\ stereo \\
    EgoScale (NVIDIA)~\cite{zheng2026egoscale} & 2026 & Video + glove & \textcolor{ImprintAccent}{$\checkmark$} & \textcolor{PendingInk}{$\triangle$} & \textcolor{ImprintMuted}{\textbf{--}} & None (vision-only) & Video \textperiodcentered\ glove retargeting \\
    TactoHand~\cite{xi2026tactohand} & 2026 & Bare-hand video & \textcolor{ImprintAccent}{$\checkmark$} & \textcolor{ImprintAccent}{$\checkmark$} & \textcolor{ImprintMuted}{\textbf{--}} & Pseudo-tactile (proxy) & Video \textperiodcentered\ mesh filter \\
    \midrule
    \multicolumn{8}{@{\hspace{4pt}}l}{\sffamily\bfseries\color{ImprintAccent}Isomorphic Tactile Interface (Ours)} \\
    \oursrow
    \textbf{EgoTUI (Ours)} & \textbf{2026} & \textbf{Imprint TUI} & \textcolor{ImprintAccent}{\textbf{$\checkmark$}} & \textcolor{ImprintAccent}{\textbf{$\checkmark$}} & \textcolor{ImprintAccent}{\textbf{$\checkmark$}} & \textbf{Capacitive 3D ($0.5$\,mm)} & \textbf{Hardware \textperiodcentered\ verified 3D} \\
    \bottomrule
  \end{tabularx}
\end{table}

\topic{EgoTUI: Bridging touch, vision, and embodiment.}
We introduce \textbf{EgoTUI} (Figure~\ref{fig:overview}), a vision--tactile infrastructure built around three design principles to resolve contact occlusion, enable reliable L3 flexible production, and advance toward L4 Physical AGI (Figure~\ref{fig:autonomy}b):
\begin{itemize}
  \item \emph{Principle~1: Physical isomorphism (Section~\ref{sec:hardware}).} Closing the human--robot embodiment gap directly at the physical interface replaces post-hoc adaptation with 1:1 sensor parity while preserving natural hand visibility and dexterity.
  \item \emph{Principle~2: Uninterrupted tactile capture and verified 3D geometry (Section~\ref{sec:pipeline}).} Visual occlusion during contact should neither cause tactile signals to be discarded nor compromise 3D accuracy; EgoTUI preserves continuous tactile measurements while grounding 3D hand poses strictly in verified stereo geometry and simultaneous localization and mapping (SLAM).
  \item \emph{Principle~3: Visual domain bridging (Section~\ref{sec:tac2ego}).} Minimizing visual intrusion at the hardware level aligns instrumented and bare-hand appearance, enabling scalable transfer of calibrated tactile supervision to bare-hand video without distorting contact geometry.
\end{itemize}

\topic{Contributions.}
This report presents the EgoTUI framework and its empirical evaluation across three core contributions:
\begin{enumerate}
  \item \textbf{Imprint TUI and Imprint FeelHub (Section~\ref{sec:hardware}):}
  We develop \textbf{Imprint TUI} with 1:1 isomorphic \textbf{ImpTac-H/R} modules and its capture system (\textbf{Imprint FeelHub}). The system synchronizes $30$\,Hz stereo RGB ($1600 \times 1200$), ten tactile channels ($0.5$\,mm spatial sensing resolution, $192 \times 192$ readout images), and three $200$\,Hz inertial measurement units (IMUs) via hardware triggers to within $0.53$\,ms (95th percentile, P95). Each ImpTac module spans a $0$--$25$\,N normal force range with a $0.2$\,N detection threshold (verified up to $26.57$\,N); a sensing model trained with five-axis motorized positioning stage (5-axis MPS) calibration and finite-element-method (FEM) data augmentation maps raw tactile images to 3D displacement and contact force fields, along with resultant forces.
  \item \textbf{Egocentric Vision--Tactile Data Pipeline (Section~\ref{sec:pipeline}):} We build \textbf{Imprint Workbench}, a three-stage pipeline uniting data validation, privacy de-identification, semantic captioning, and spatial perception. For spatial perception, its geometry-only cascade recovers occluded fingertip poses with an $11.6$\,mm P95 three-frame residual, avoiding the $68.7$\,mm median 3D discrepancy observed on a monocular baseline. SLAM transforms verified poses into world coordinates ($4.65$\,cm camera root-mean-square absolute trajectory error, ATE RMSE, on the EuRoC benchmark), while decoupled export preserves continuous vision--tactile streams.
  \item \textbf{Two Downstream Applications (Sections~\ref{sec:tac2ego}--\ref{sec:hopt}):} \textbf{Tac2Ego2Tac} converts Imprint TUI frames into bare-hand imagery (\textbf{Tac2Ego}) to supervise \textbf{Ego2Tac}, lowering bare-hand intensity mean absolute error (MAE) by $35.2\%$ relative to HOPE~\cite{jeon2026hope} on PressureVision~\cite{grady2022pressurevision} ($0.57$ vs.\ $0.88$) and achieving the lowest error on OpenTouch~\cite{song2025opentouch} ($1.21$ vs.\ $1.23$). 
  Enabled by the 1:1 physical isomorphism of ImpTac-H/R, \textbf{Tac2Dex} transfers human manipulation skills to a dexterous robotic hand via tactile-aware retargeting. Against five baselines, tactile-aware retargeting lowers object pose tracking error, reduces the interpenetration violation rate, and increases the active-contact satisfaction rate. Moreover, Tac2Dex is successfully deployed on a real-world dexterous hand for pouring and writing tasks.
\end{enumerate}
\FloatBarrier
\section{Imprint FeelHub}\label{sec:hardware}

We present Imprint FeelHub, a multimodal capture system that acquires synchronized visual, tactile, and inertial data during human manipulation. Imprint FeelHub centers on Imprint TUI, which establishes 1:1 human--robot physical isomorphism in tactile sensing to address cross-embodiment tactile transfer directly and eliminate post-hoc adaptation across heterogeneous sensors. Each Imprint TUI unit pairs a six-axis wrist IMU with five fingertip ImpTac modules that capture raw tactile images, from which spatially resolved 3D displacement and contact force fields, along with resultant forces, are reconstructed. Beyond Imprint TUI, Imprint FeelHub incorporates a head-mounted stereo RGB camera and the portable Imprint Pack to support real-time multimodal acquisition and storage. 
This section presents the hardware design of Imprint FeelHub and the calibration of ImpTac. Section~\ref{sec:hw-sync} describes the system architecture of Imprint FeelHub. Section~\ref{sec:hw-rep} details how calibration on the 5-axis MPS and FEM-based data augmentation enable 3D tactile sensing.

\subsection{Hardware Architecture and Mechanical Design}\label{sec:hw-sync}

\begin{figure}[!htbp]
  \centering
  \includegraphics[width=0.9\linewidth]{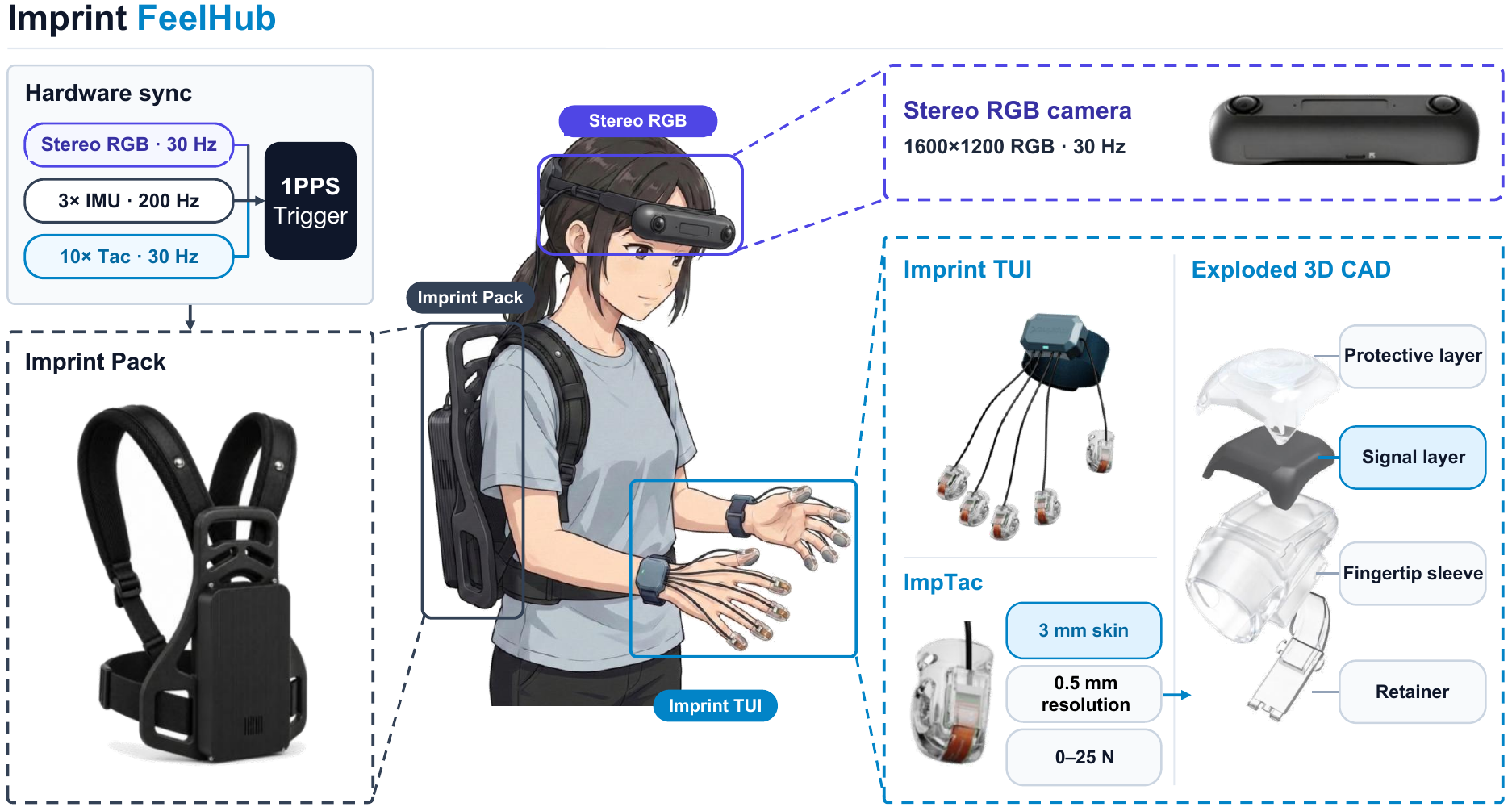}
  \caption[]{\textbf{Imprint FeelHub hardware architecture.} \textbf{Left:}~One-pulse-per-second (1PPS) hardware synchronization ($30$\,Hz stereo RGB, three $200$\,Hz IMUs, and ten $30$\,Hz tactile sensors; top) feeding \textbf{Imprint Pack} (bottom)~\cite{imprintxFeelHub}. \textbf{Center:}~On-body layout integrating the head-mounted stereo RGB camera, \textbf{Imprint Pack}, and two \textbf{Imprint TUI} units. \textbf{Right:}~Stereo RGB camera (top), five-finger \textbf{Imprint TUI} and close-up \textbf{ImpTac} module (bottom-left)~\cite{imprintxTUI}, and four-part exploded computer-aided design (CAD) assembly of ImpTac (bottom-right): protective layer, signal layer, fingertip sleeve, and retainer.}
  \label{fig:hw-architecture}
\end{figure}

During dexterous manipulation, load-bearing fingertips are routinely occluded by the manipulated object. Centered on \textbf{Imprint TUI}, \textbf{Imprint FeelHub} integrates fingertip tactile sensing with egocentric stereo vision and inertial measurement in a portable system (Figure~\ref{fig:hw-architecture})~\cite{imprintxTUI,imprintxFeelHub}.

\topic{Imprint FeelHub architecture.}
Imprint FeelHub coordinates three lightweight subsystems on a human operator (Figure~\ref{fig:hw-architecture}). First, each \textbf{Imprint TUI} unit pairs five \textbf{ImpTac} fingertip tactile modules with a $200$\,Hz IMU at the wrist~\cite{imprintxTUI}. Second, a head-mounted stereo RGB camera ($\approx 140$\,g) combines dual $1600 \times 1200$ global-shutter sensors with a rigidly co-located head IMU for stereo depth, SLAM, and visual--inertial odometry (VIO). Third, \textbf{Imprint Pack} supplies onboard power, processing, and synchronized storage~\cite{imprintxFeelHub}. Unlike hand exoskeletons or full-hand tactile gloves, Imprint TUI mounts strictly at the distal fingertips and wrist. The palm, dorsum, and proximal finger shafts remain completely exposed, preserving bare-skin friction, natural compliance, and unrestricted five-finger articulation.

\topic{ImpTac design and isomorphism.}
Each \textbf{ImpTac} module uses capacitive rather than optical visuotactile sensing, eliminating internal cameras, illumination assemblies, and optical cavities to keep the fingertip package compact and wearable. Upon contact, a curved elastomer stack deforms over a planar capacitive sensing chip, translating local mechanical deformation into spatial capacitance changes across the array. Its mechanical assembly comprises four components (Figure~\ref{fig:hw-architecture}):
\begin{enumerate}
  \item \textbf{Protective layer:} A $3$\,mm-thick elastomer skin forms the curved, spiral-textured contact surface, shielding the inner stack while deforming under normal and tangential loads.
  \item \textbf{Signal layer:} A compliant transduction layer beneath the protective layer couples elastomer deformation to the planar capacitive chip and flexible printed circuit (FPC) readout. It outputs an 8-bit $192 \times 192$ raw tactile image, achieving $0.5$\,mm spatial sensing resolution across a $0$--$25$\,N normal force range~\cite{imprintxTUI}.
  \item \textbf{Fingertip sleeve:} A rigid housing provides a recessed sensing bed for the planar chip and elastomer stack. An interchangeable mounting interface adapts the same module to human fingers (\textbf{ImpTac-H}) and robotic hands (\textbf{ImpTac-R}) (Figures~\ref{fig:overview}a and~\ref{fig:hw-architecture}).
  \item \textbf{Retainer:} A snap-fit rear clip locks the assembly together and provides FPC routing and cable strain relief.
\end{enumerate}
ImpTac-H and ImpTac-R share the same planar capacitive sensing chip, curved contact surface geometry, transduction stack, and canonical local coordinate frame $(O; +X, +Y, +Z)$, differing only in the mounting interface. By construction, this shared hardware geometry and sensing architecture align the contact coordinate frame and spatial representation between human and robotic hands without cross-sensor structural mismatch. 
Exploiting this physical consistency, we ground contact-aware five-finger retargeting in ImpTac-H signals and pair the resulting demonstrations with ImpTac-R contact feedback on the robotic hand (Section~\ref{sec:hopt}).

\begin{figure}[!htbp]
  \centering
  \includegraphics[width=\linewidth]{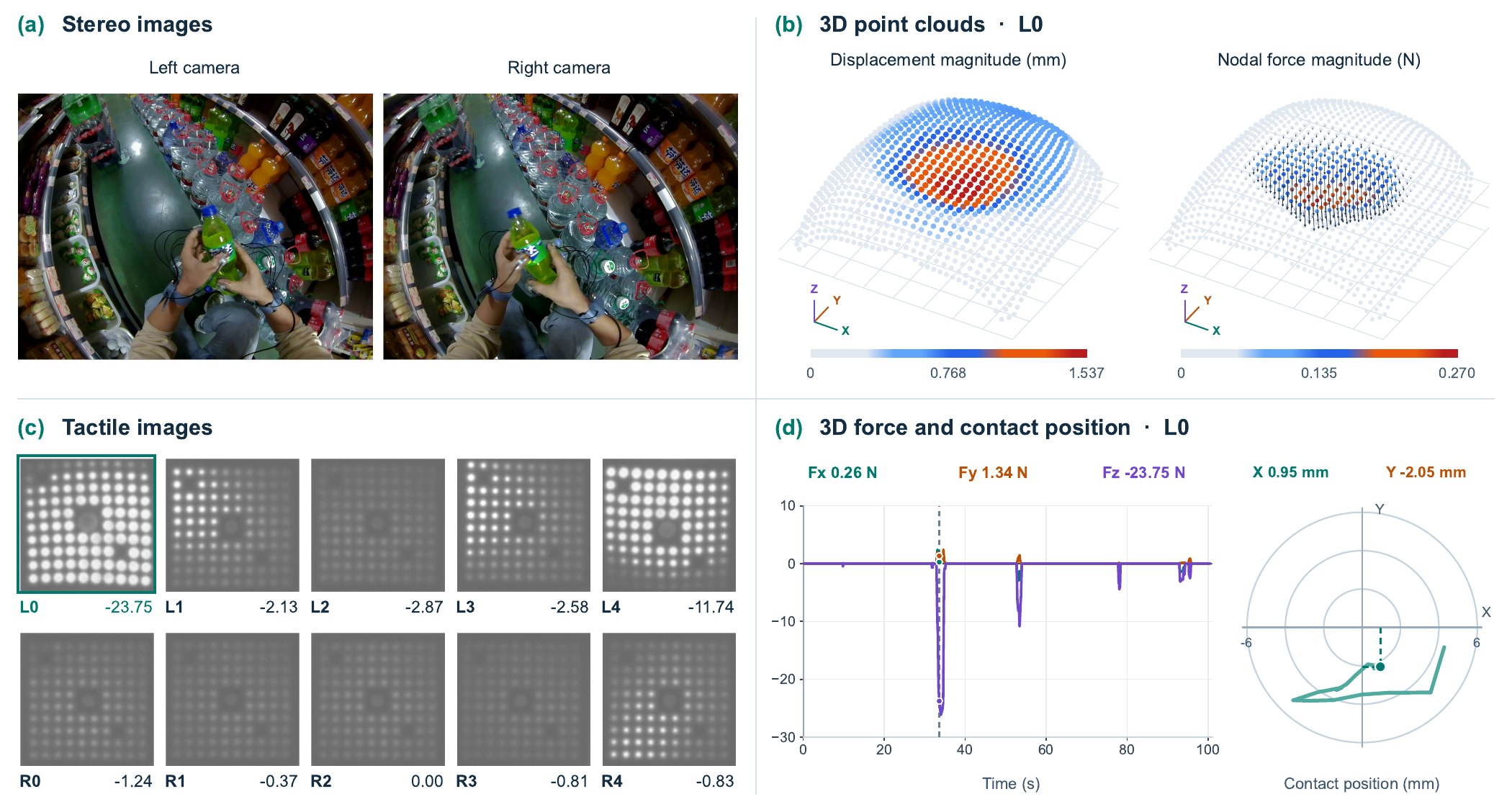}
  \caption[]{\textbf{Real-time vision--tactile visualization interface.} \textbf{(a)}~Synchronized egocentric stereo camera views (left / right camera) capturing the manipulation scene.
    \textbf{(b)}~Real-time 3D displacement field (in $\mathrm{mm}$) and 3D contact force field (nodal forces in $\mathrm{N}$) reconstructed from the selected tactile sensor (L0), color-coded by vector magnitude.
    \textbf{(c)}~Raw tactile images from 10 fingertip channels across both hands (L0--L4 for the left hand, R0--R4 for the right hand) with real-time normal force readouts ($F_z$, in $\mathrm{N}$); the active channel L0 ($F_z = -23.75\,\mathrm{N}$) is highlighted.
    \textbf{(d)}~Temporal profile of the 3D resultant force ($F_x, F_y, F_z$, in $\mathrm{N}$) over the full recording clip and the corresponding 2D center of pressure (CoP) trajectory ($X, Y$, in $\mathrm{mm}$) on the sensor surface for channel L0.}
  \label{fig:observations}
\end{figure}

\topic{Hardware-synchronized multimodal capture.}
Imprint FeelHub replaces post-hoc software timestamp matching with deterministic cross-rate hardware synchronization. The stereo RGB camera distributes a $30$\,Hz exposure trigger and a one-pulse-per-second (1PPS) clock reference directly to both Imprint TUI units. \textbf{Imprint Pack} then logs stereo RGB, all ten tactile channels, the head IMU, and both $200$\,Hz wrist IMUs in a unified session alongside the reconstructed 3D tactile outputs (Figure~\ref{fig:observations}). Table~\ref{tab:hw-specs} summarizes the sensing modalities, sampling rates, and hardware synchronization architecture, while Figure~\ref{fig:indentation}a--c reports empirical timing and force-envelope checks.

\begin{table}[!htbp]
  \centering
  \caption[]{\textbf{Imprint FeelHub multimodal sensing specifications.} Each row lists one synchronized sensor modality logged by Imprint Pack~\cite{imprintxFeelHub}.}
  \label{tab:hw-specs}
  \scriptsize\setlength{\tabcolsep}{3pt}\renewcommand{\arraystretch}{1.22}
  \begin{tabular*}{\linewidth}{@{\extracolsep{\fill}}l c l c l@{}}
    \toprule
    \tableheadrow
    \sffamily\textbf{Modality / Sensor} & \sffamily\textbf{Channels} & \sffamily\textbf{Sensing Parameters} & \sffamily\textbf{Rate} & \sffamily\textbf{Synchronization} \\
    \midrule
    Tactile (ImpTac-H / -R) & 10 (5/hand) & $3$\,mm curved pad, $0.5$\,mm spatial res., $192{\times}192$ readout; $0$--$25$\,N ($0.2$\,N) & $30$\,Hz & External trigger + 1PPS \\
    Egocentric stereo RGB & 2 (L/R) & $1600{\times}1200$ global-shutter RGB & $30$\,Hz & Master trigger + 1PPS \\
    Inertial (IMU) & 3 (2 wrist, 1 head) & 6-axis accelerometer \& gyroscope & $200$\,Hz & Hardware 1PPS lock \\
    \bottomrule
  \end{tabular*}
\end{table}

\subsection{High-Dimensional 3D Tactile Sensing}\label{sec:hw-rep}\label{sec:hw-cal}\label{sec:simulation}

\begin{figure}[!h]
  \centering
  \includegraphics[width=0.8\linewidth]{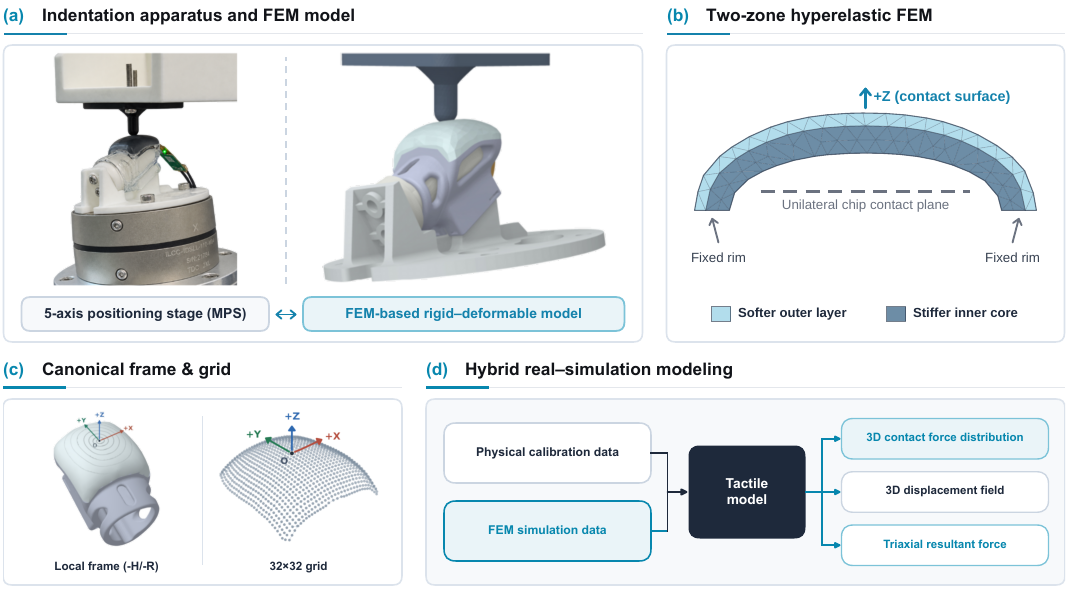}
  \caption[]{\textbf{5-axis MPS calibration and FEM-based tactile modeling.} \textbf{(a)}~Direct real-to-sim correspondence between the 5-axis MPS (a transparent ImpTac module mounted on a three-axis load cell beneath the indenter, left) and its FEM-based rigid--deformable model (right). \textbf{(b)}~Central cross-section ($Y = 0$) of the calibrated two-zone hyperelastic tetrahedral mesh distinguishing the softer outer elastomer layer, stiffer inner core, fixed rim, and unilateral chip contact plane. \textbf{(c)}~Canonical local frame $(O; +X, +Y, +Z)$ shared identically by ImpTac-H and ImpTac-R (left) and the $32 \times 32$ ($1{,}024$-node) surface grid (right). \textbf{(d)}~Hybrid real--simulation pipeline combining 5-axis MPS calibration data with FEM-based augmented data to compute 3D tactile fields and resultant forces.}
  \label{fig:calibration}
\end{figure}

\begin{figure}[!h]
  \centering
  \includegraphics[width=0.8\linewidth]{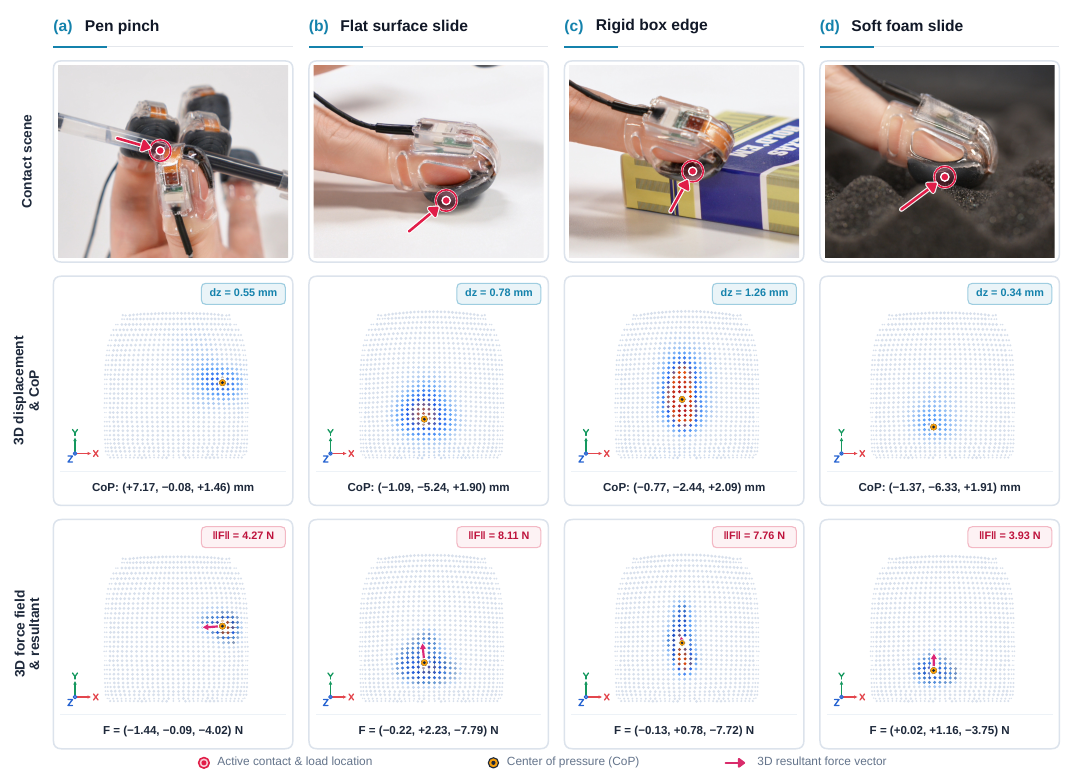}
  \caption[]{\textbf{Representative ImpTac contact scenarios and signal instances.} The top row shows each contact scene. The middle row pairs 3D displacement fields with the center of pressure (CoP) and normal displacement ($dz$). The bottom row shows the corresponding 3D contact force fields, resultant force vectors ($\mathbf{F}$), and force magnitudes ($\|\mathbf{F}\|$).}
  \label{fig:contact_scene}
\end{figure}

ImpTac transmits contact-induced elastomer deformation to the underlying planar sensing chip. Loads of varying magnitudes at different contact locations generate distinct raw tactile images (Figure~\ref{fig:observations}c). To map these raw images to 3D tactile fields and resultant forces, we acquire real-world indentation data using the 5-axis MPS and combine these measurements with FEM-based data augmentation to construct the sensing model (Figures~\ref{fig:calibration} and~\ref{fig:contact_scene}).

\topic{Calibration system.}
To calibrate ImpTac across the entire fingertip pad, we collect indentation data on the 5-axis MPS using diverse indenter geometries. The stage integrates a three-axis motorized $XYZ$ linear stage ($5\,\mu\mathrm{m}$ positioning accuracy) with a motorized rotation stage ($360^\circ$ yaw, stage~A) and a motorized goniometer stage ($\pm 45^\circ$ pitch, stage~B), as shown in Figure~\ref{fig:calibration}a. Each ImpTac module mounts on the rotary assembly while the indenter attaches to the linear stage, enabling controlled contact across varied positions and orientations.
Before data collection, the coordinate frames of the linear and rotary stages are aligned. Indentation trajectories are then planned on the ImpTac computer-aided design (CAD) mesh via virtual collision detection and executed automatically across sampled contact locations, orientations, and depths. The indentation depth spans $0\text{--}2.0\,\mathrm{mm}$ in $0.1\,\mathrm{mm}$ increments. At each pose and depth, we record synchronized tactile images, five-axis position encoder readings, and three-axis contact forces from a commercial three-axis load cell.
Transforming the known indenter surface geometry into the canonical ImpTac coordinate frame $(O; +X, +Y, +Z)$ yields the ground-truth contact point cloud $P_{\mathrm{gt}}$. Simultaneously, the three-axis load cell provides tangential and normal reference forces $(F_x, F_y, F_z)$, from which we compute the resultant force magnitude $F = \sqrt{F_x^2 + F_y^2 + F_z^2}$.

\topic{FEM-based contact modeling and data synthesis.}
Physical indentation on this platform delivers high-precision measurements yet faces two practical limitations. 
First, the limited set of indenter geometries, fixture clearance constraints, and bounded collection throughput restrict the coverage and diversity of ImpTac contact data. Second, the load cell measures only the net resultant force rather than nodal contact stresses. 
High-fidelity finite-element simulation resolves both constraints, provided it handles large-strain nonlinear deformation of the elastomer under simultaneous normal compression and oblique shear. 
Conventional penalty-based and linearized contact solvers often suffer from mesh interpenetration, element inversion, and contact instability under deep or sharp-edge loading. We therefore adopt an \textbf{FEM-based} Incremental Potential Contact solver~\cite{li2020ipc,huangLibuipc}, whose barrier formulation guarantees intersection-free and inversion-free \textbf{rigid--deformable contact}.

From the ImpTac CAD assembly, we build a volumetric tetrahedral mesh governed by a two-zone Mooney--Rivlin hyperelastic model~\cite{mooney1940theory,rivlin1948large} (Figure~\ref{fig:calibration}b). The model partitions the mesh into a softer outer elastomer layer and a stiffer inner structural core, imposing a fixed rim bonded to the rigid housing and unilateral bottom contact against the rigid planar chip under deep indentation. Constitutive stiffness parameters and indenter--elastomer friction are calibrated directly against experimental force--depth trajectories. 
Grounded in this calibrated model, FEM-based simulation performs physics-consistent \textbf{data augmentation} beyond physical data collection. It synthesizes dense volumetric contact states (including nodal displacements, nodal stresses, and contact forces) across wider contact poses, oblique shear directions, and object curvatures, supplying supervision for 3D displacement and contact force fields in downstream tactile estimators (Figure~\ref{fig:calibration}d).

\topic{Multi-level 3D tactile representations.}
A single resultant force or scalar pressure cannot localize where contact occurs on the fingertip pad. Spatially resolved 3D tactile fields overcome this limitation by distinguishing apex compression, edge loading, and tangential shear (Figures~\ref{fig:observations} and~\ref{fig:contact_scene}). We project volumetric contact states onto a $32 \times 32$ surface grid in each ImpTac module's canonical local coordinate frame $(O; +X, +Y, +Z)$ (Figure~\ref{fig:calibration}c). Together, 5-axis MPS calibration and FEM-based tactile modeling provide three aligned levels of tactile representation:
\begin{enumerate}
  \item \textbf{Raw tactile image:} Synchronized raw tactile images directly capture elastomer deformation patterns (Figure~\ref{fig:observations}c). They support multimodal logging, bare-hand tactile perception (Section~\ref{sec:tac2ego}), and real-time tactile feedback (Section~\ref{sec:hopt}).
  \item \textbf{3D displacement field:} Surface nodal displacements $\mathbf{u}_i$ (in $\mathrm{mm}$) capture local normal displacement, center of pressure (CoP), and tangential shear relative to the unloaded surface (Figures~\ref{fig:observations}b and~\ref{fig:contact_scene}).
  \item \textbf{3D contact force field and resultant force:} Nodal contact forces $\mathbf{f}_i$ (in $\mathrm{N}$) separate normal and tangential loads over the same surface grid (Figures~\ref{fig:observations}b and~\ref{fig:contact_scene}). Summing these nodal forces directly yields the 3D resultant force $\mathbf{F}$ and its magnitude $\|\mathbf{F}\|$ (Figure~\ref{fig:observations}d).
\end{enumerate}

In real time, the sensing model reconstructs these 3D tactile fields and resultant forces alongside the 2D CoP trajectory (Figure~\ref{fig:observations}b,d). Figure~\ref{fig:contact_scene} illustrates these representations across four representative contact scenarios.

\begin{figure}[!h]
  \centering
  \includegraphics[width=0.8\linewidth]{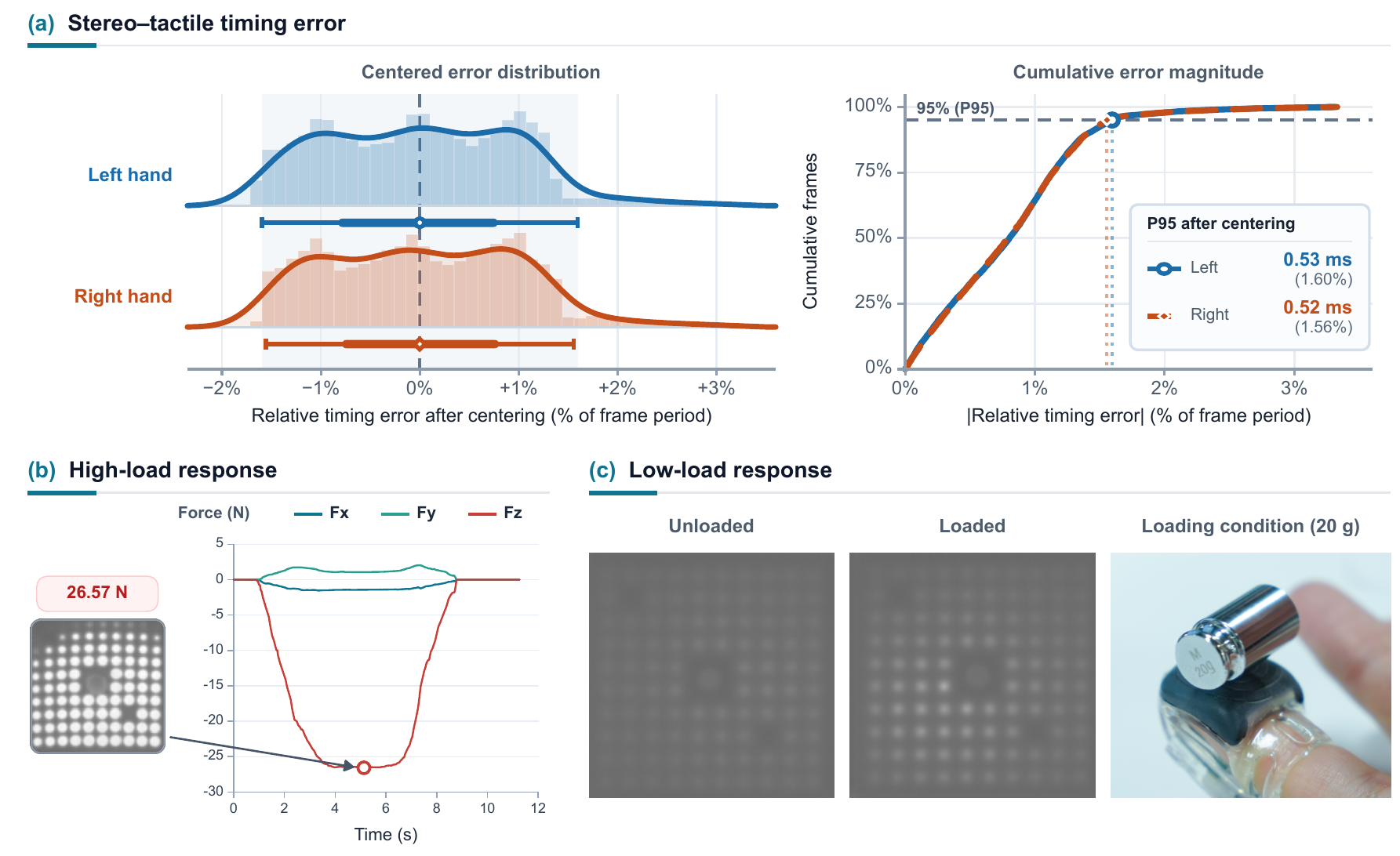}
  \caption[]{\textbf{Empirical Imprint FeelHub timing and force characterization.} \textbf{(a)}~Hardware stereo--tactile timing error showing centered relative timing error distributions (left) and cumulative error magnitudes (right), with 95th-percentile (P95) errors of $0.53$\,ms ($1.60\%$ of a frame period) for the left hand and $0.52$\,ms ($1.56\%$) for the right hand. \textbf{(b)}~High-load response demonstrating normal force sensing beyond the nominal $25$\,N range (measured peak $26.57$\,N) alongside the corresponding raw tactile image. \textbf{(c)}~Low-load response under a $20$\,g calibration weight ($\approx 0.2$\,N), comparing the unloaded and loaded raw tactile images alongside the physical loading setup.}
  \label{fig:indentation}
\end{figure}

\topic{Hardware timing and force characterization.}
Imprint FeelHub synchronizes stereo vision and tactile sensing using a $30$\,Hz trigger and a 1PPS clock reference. Across recorded sessions, the stereo--tactile timing error remains within $0.53$\,ms at the 95th percentile for both hands (Figure~\ref{fig:indentation}a). Under high normal loads, ImpTac operates beyond its nominal $25$\,N range up to $26.57$\,N (Figure~\ref{fig:indentation}b). At the low end, it detects light contact down to $0.2$\,N under a $20$\,g calibration weight (Figure~\ref{fig:indentation}c).

We also evaluate 3D resultant force accuracy on a held-out test set across eight indenter geometries. Across all three axes, the sensing model achieves mean absolute errors (MAEs) of $0.55\%$--$0.67\%$ of full scale. Specifically, the MAE is $0.05$\,N for tangential forces ($F_x, F_y$) and $0.22$\,N for normal force ($F_z$).

\FloatBarrier
\section{Imprint Workbench}\label{sec:pipeline}

Our second architectural principle separates continuous tactile streams from geometrically verified 3D hand poses. This separation preserves occluded contact frames while preventing monocular pose hallucinations. \textbf{Imprint Workbench} realizes this principle as a modular data processing platform for raw FeelHub recordings. Each session undergoes multimodal validation, isolated de-identification, semantic annotation, and geometry-only 3D hand reconstruction in a static scene frame $\{M\}$. Verified outputs are packaged into immutable processed multimodal archives alongside decoupled observation and 3D pose datasets. Interchangeable backends for face detection, vision--language model (VLM) temporal segmentation, 2D landmark detection, stereo depth estimation, and SLAM allow users to balance throughput against accuracy. Existing teleoperation platforms, egocentric video pipelines, and robot-free workflows each cover only part of these capabilities (Table~\ref{tab:pipeline_comparison}). In contrast, Imprint Workbench unifies mandatory de-identification, structured action labeling, verified static-scene 3D poses, and decoupled exports.

Section~\ref{sec:pipe-curation} details the three-stage data processing pipeline and export specification (Table~\ref{tab:data_contract}). Section~\ref{sec:pipe-hand} then presents geometry-only 3D hand pose estimation under fingertip instrumentation and grasping occlusion.

\begin{table}[!htbp]
  \centering
  \caption[]{\textbf{Comparison of embodied manipulation data processing systems.} Existing systems cover only a subset of embodied data capabilities, omitting tactile sensing, isolated de-identification, structured action timelines, geometrically verified 3D hand trajectories, or decoupled observation and pose exports. \textbf{Imprint Workbench} integrates all of these capabilities within a single modular platform. It combines multimodal validation, isolated de-identification, VLM-generated proposals with optional human verification, geometry-only 3D hand reconstruction in a static scene frame $\{M\}$ without model imputation, and structured export separating continuous observation streams from verified 3D hand trajectories (\textcolor{ImprintAccent}{$\checkmark$}: full support;\ \textcolor{PendingInk}{$\triangle$}: partial, proxy, or in-place;\ \textcolor{ImprintMuted}{\textbf{--}}: absent).}
  \label{tab:pipeline_comparison}
  \scriptsize\setlength{\tabcolsep}{1.9pt}\renewcommand{\arraystretch}{1.08}\setlength{\extrarowheight}{0pt}
  \begin{tabularx}{\linewidth}{@{\hspace{4pt}}l c l c c l >{\raggedright\arraybackslash}X c@{\hspace{4pt}}}
    \toprule
    \tableheadrow
    \sffamily\textbf{Pipeline / Engine} & \sffamily\textbf{Year} & \sffamily\textbf{Capture Source} & \sffamily\textbf{Tactile} & \sffamily\textbf{De-Identification} & \sffamily\textbf{Semantic Labels} & \sffamily\textbf{3D Pose Verification} & \sffamily\textbf{Decoupled Export} \\
    \midrule
    \multicolumn{8}{@{\hspace{4pt}}l}{\sffamily\bfseries\color{ImprintAccent}Robot Teleoperation Data Engines} \\
    Open X-Embodiment~\cite{openx2024embodiment} & 2024 & 22 embodiments & \textcolor{ImprintMuted}{\textbf{--}} & \textcolor{ImprintMuted}{\textbf{--}} & Multi-dataset text & Unified robot schema & \textcolor{ImprintMuted}{\textbf{--}} \\
    RH20T~\cite{fang2024rh20t} & 2024 & Multi-arm teleop & \textcolor{PendingInk}{$\triangle$} & \textcolor{ImprintMuted}{\textbf{--}} & Human + language & Multi-camera \textperiodcentered\ force + tactile & \textcolor{ImprintMuted}{\textbf{--}} \\
    3D-ViTac~\cite{huang2024vitac} & 2024 & Teleop + finger pads & \textcolor{ImprintAccent}{$\checkmark$} & \textcolor{ImprintMuted}{\textbf{--}} & Task episodes & RGB-D + tactile 3D cloud & \textcolor{ImprintMuted}{\textbf{--}} \\
    DROID~\cite{khazatsky2024droid} & 2024 & Robot teleop & \textcolor{ImprintMuted}{\textbf{--}} & \textcolor{ImprintMuted}{\textbf{--}} & Manual task & Robot encoders \textperiodcentered\ review & \textcolor{ImprintMuted}{\textbf{--}} \\
    RoboMIND~\cite{wu2025robomind} & 2025 & Multi-robot teleop & \textcolor{ImprintMuted}{\textbf{--}} & \textcolor{ImprintMuted}{\textbf{--}} & Manual + failure tags & Robot encoders \textperiodcentered\ review & \textcolor{ImprintMuted}{\textbf{--}} \\
    AgiBot World~\cite{bu2025agibot} & 2025 & Humanoid teleop & \textcolor{PendingInk}{$\triangle$} & \textcolor{ImprintMuted}{\textbf{--}} & Human review & Robot encoders \textperiodcentered\ verified & \textcolor{ImprintMuted}{\textbf{--}} \\
    \midrule
    \multicolumn{8}{@{\hspace{4pt}}l}{\sffamily\bfseries\color{ImprintAccent}Egocentric Video \& Automated Annotation Engines} \\
    EPIC-KITCHENS-100~\cite{damen2022epickitchens} & 2022 & Head-mounted RGB & \textcolor{ImprintMuted}{\textbf{--}} & \textcolor{PendingInk}{$\triangle$} & Spoken narrations & Video-only (no 3D pose) & \textcolor{ImprintMuted}{\textbf{--}} \\
    Ego-Exo4D~\cite{grauman2024egoexo4d} & 2024 & Aria + multi-view & \textcolor{ImprintMuted}{\textbf{--}} & \textcolor{PendingInk}{$\triangle$} & Human narrations & Multi-view 3D (opt.) & \textcolor{ImprintMuted}{\textbf{--}} \\
    ARCTIC~\cite{fan2023arctic} & 2023 & Multi-view + ego & \textcolor{ImprintMuted}{\textbf{--}} & \textcolor{ImprintMuted}{\textbf{--}} & Object + interaction & Optical markers & \textcolor{ImprintMuted}{\textbf{--}} \\
    HOT3D~\cite{banerjee2025hot3d} & 2025 & Aria / Quest 3 & \textcolor{ImprintMuted}{\textbf{--}} & \textcolor{ImprintMuted}{\textbf{--}} & Object + interaction & Aria 3D tracking & \textcolor{ImprintMuted}{\textbf{--}} \\
    EgoMimic~\cite{kareer2025egomimic} & 2025 & Aria glasses + robot & \textcolor{ImprintMuted}{\textbf{--}} & \textcolor{ImprintMuted}{\textbf{--}} & Task demonstrations & Aria SLAM + 3D hands & \textcolor{ImprintMuted}{\textbf{--}} \\
    EgoDex~\cite{hoque2026egodex} & 2026 & Vision Pro headset & \textcolor{ImprintMuted}{\textbf{--}} & \textcolor{ImprintMuted}{\textbf{--}} & Task scripts & Onboard ARKit stereo & \textcolor{ImprintMuted}{\textbf{--}} \\
    FLORA (NVIDIA)~\cite{leng2026flora} & 2026 & Multi-source video & \textcolor{ImprintMuted}{\textbf{--}} & \textcolor{ImprintMuted}{\textbf{--}} & Auto VLM + rewards & Video-only (no 3D pose) & \textcolor{ImprintMuted}{\textbf{--}} \\
    EgoScale (NVIDIA)~\cite{zheng2026egoscale} & 2026 & Camera + MANUS glove & \textcolor{ImprintMuted}{\textbf{--}} & \textcolor{ImprintMuted}{\textbf{--}} & Action-labeled & Vision + glove retargeting & \textcolor{ImprintMuted}{\textbf{--}} \\
    TactoHand~\cite{xi2026tactohand} & 2026 & Egocentric video & \textcolor{PendingInk}{$\triangle$} & \textcolor{ImprintMuted}{\textbf{--}} & Auto + captions & Vision + filtered meshes & \textcolor{ImprintMuted}{\textbf{--}} \\
    \midrule
    \multicolumn{8}{@{\hspace{4pt}}l}{\sffamily\bfseries\color{ImprintAccent}Robot-Free \& Vision--Tactile Processing Pipelines} \\
    ActionSense (MIT)~\cite{delpreto2022actionsense} & 2022 & Multi-sensor rig & \textcolor{ImprintAccent}{$\checkmark$} & \textcolor{ImprintMuted}{\textbf{--}} & Activity labels & IMU + gaze + RGB-D & \textcolor{ImprintMuted}{\textbf{--}} \\
    DexCap~\cite{wang2024dexcap} & 2024 & SLAM + tracked glove & \textcolor{ImprintMuted}{\textbf{--}} & \textcolor{ImprintMuted}{\textbf{--}} & Task episodes & SLAM + glove \textperiodcentered\ manual correction & \textcolor{ImprintMuted}{\textbf{--}} \\
    UMI~\cite{chi2024umi} & 2024 & Handheld jaw & \textcolor{ImprintMuted}{\textbf{--}} & \textcolor{ImprintMuted}{\textbf{--}} & Task episodes & SLAM 6D jaw & \textcolor{ImprintMuted}{\textbf{--}} \\
    ViTaMIn-B~\cite{li2025vitaminb} & 2025 & Handheld jaw & \textcolor{ImprintAccent}{$\checkmark$} & \textcolor{ImprintMuted}{\textbf{--}} & Task episodes & Quest 6D jaw & \textcolor{ImprintMuted}{\textbf{--}} \\
    FreeTacMan~\cite{wu2025freetacman} & 2026 & Handheld jaw & \textcolor{ImprintAccent}{$\checkmark$} & \textcolor{ImprintMuted}{\textbf{--}} & Task episodes & Optical jaw pose & \textcolor{ImprintMuted}{\textbf{--}} \\
    Touch in the Wild~\cite{zhu2025touchwild} & 2025 & Handheld jaw & \textcolor{ImprintAccent}{$\checkmark$} & \textcolor{ImprintMuted}{\textbf{--}} & Task episodes & VIO jaw pose & \textcolor{ImprintMuted}{\textbf{--}} \\
    DexUMI~\cite{xu2025dexumi} & 2025 & Hand exoskeleton & \textcolor{ImprintAccent}{$\checkmark$} & \textcolor{ImprintMuted}{\textbf{--}} & Task episodes & Joint encoders \textperiodcentered\ inpainting & \textcolor{ImprintMuted}{\textbf{--}} \\
    OpenTouch~\cite{song2025opentouch} & 2025 & Aria + tactile glove & \textcolor{ImprintAccent}{$\checkmark$} & \textcolor{ImprintMuted}{\textbf{--}} & Clip text captions & Rokoko glove (30\,Hz sync) & \textcolor{ImprintMuted}{\textbf{--}} \\
    TouchScale (Tachin)~\cite{li2026touchscale} & 2026 & RGB-D + glove & \textcolor{ImprintAccent}{$\checkmark$} & \textcolor{ImprintMuted}{\textbf{--}} & 2,000 task descriptions & Shared clock \textperiodcentered\ RGB-D & \textcolor{ImprintMuted}{\textbf{--}} \\
    OSMO (Meta)~\cite{yin2026osmo} & 2026 & Tactile glove & \textcolor{ImprintAccent}{$\checkmark$} & \textcolor{ImprintMuted}{\textbf{--}} & Task episodes & Vision + glove matching & \textcolor{ImprintMuted}{\textbf{--}} \\
    Tactus (Meta)~\cite{guan2026tactus} & 2026 & Knit glove & \textcolor{ImprintAccent}{$\checkmark$} & \textcolor{ImprintMuted}{\textbf{--}} & Task episodes & 16-IMU pose & \textcolor{ImprintMuted}{\textbf{--}} \\
    \midrule
    \multicolumn{8}{@{\hspace{4pt}}l}{\sffamily\bfseries\color{ImprintAccent}Decoupled Data Processing Platform (Ours)} \\
    \oursrow
    \textbf{Imprint Workbench (Ours)} & \textbf{2026} & \textbf{Stereo RGB + TUI} & \textcolor{ImprintAccent}{\textbf{$\checkmark$}} & \textcolor{ImprintAccent}{\textbf{$\checkmark$}} & \textbf{VLM + human review} & \textbf{Stereo $\{M\}$ \textperiodcentered\ verified} & \textcolor{ImprintAccent}{\textbf{$\checkmark$}} \\
    \bottomrule
  \end{tabularx}
\end{table}

\begin{figure}[!htbp]
  \centering
  \includegraphics[width=\linewidth]{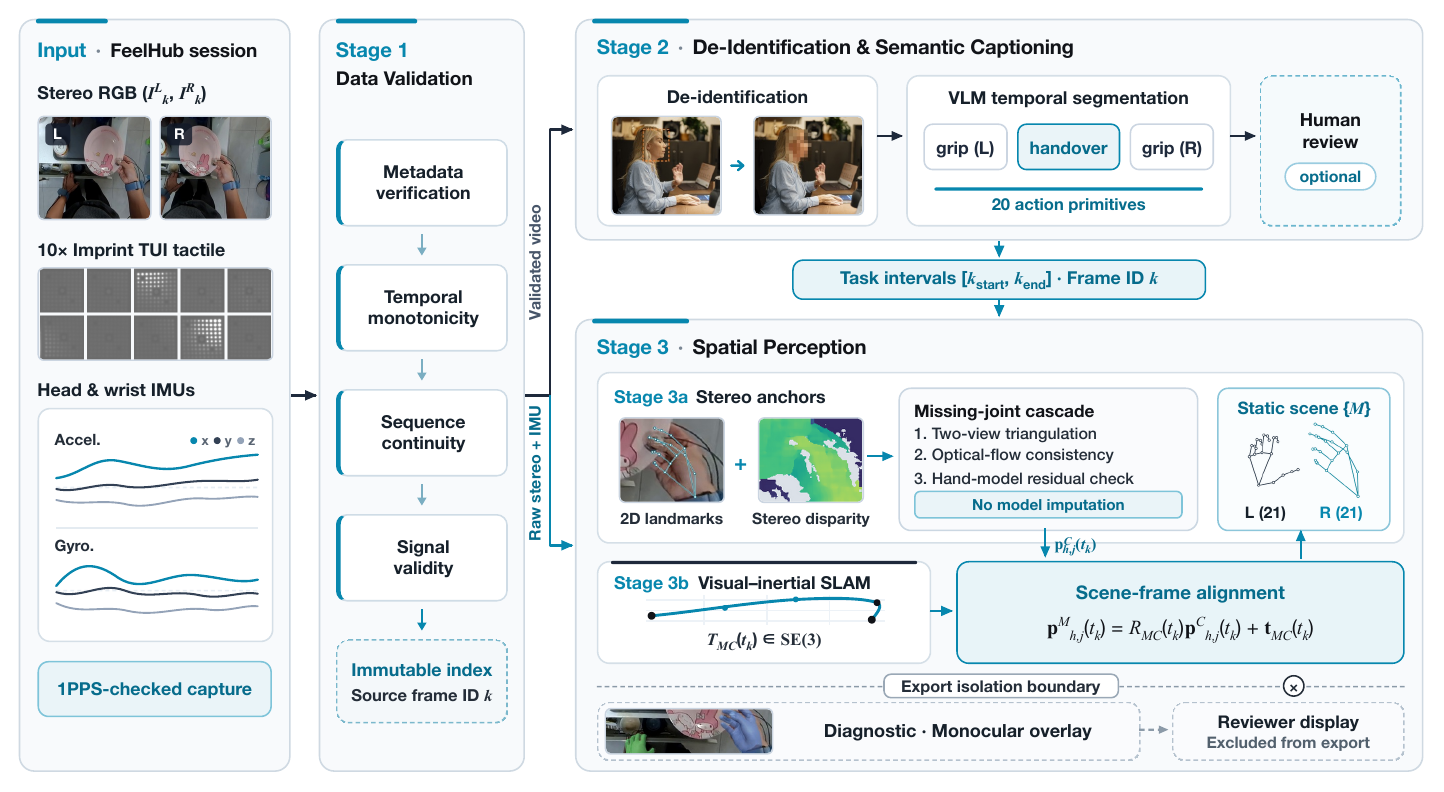}
  \caption[]{\textbf{Three-stage Imprint Workbench data processing pipeline.}
  Raw FeelHub sessions (1PPS-checked $30$\,Hz stereo RGB images $(I_k^L, I_k^R)$, ten tactile images $\{T_{k,c}\}_{c=1}^{10}$, and head and wrist IMUs) first enter \textbf{Stage~1 (Data Validation)} for metadata verification, temporal monotonicity, sequence continuity, and signal-validity checks.
  Validated video then passes to \textbf{Stage~2 (De-Identification and Semantic Captioning)} indexed by an immutable source frame ID $k$, while unaltered raw stereo imagery and IMU streams remain isolated for Stage~3.
  Stage~2 enforces mandatory de-identification before VLM temporal segmentation into 20 action primitives and task intervals $[k_{\mathrm{start}}, k_{\mathrm{end}}]$, with optional human review.
  Next, \textbf{Stage~3 (Spatial Perception)} runs sequentially over those indexed intervals on the raw stereo imagery and head-IMU streams.
  \textbf{Stage~3a} pairs 2D landmarks with stereo disparity to form stereo anchors and runs a three-step missing-joint cascade (two-view triangulation, optical-flow consistency checks, and hand-model residual checking without model imputation).
  \textbf{Stage~3b} applies SLAM ($T_{MC}(t_k)\in\mathrm{SE}(3)$) for scene-frame alignment to the static scene frame $\{M\}$ (Equation~\eqref{eq:scene_transform}), while diagnostic monocular overlays are restricted to reviewer display and excluded from dataset export.}
  \label{fig:pipeline_provenance}
\end{figure}

\subsection{Three-Stage Data Processing Pipeline}\label{sec:pipe-curation}

Each raw FeelHub session stores a manifest, calibration files, synchronized $30$\,Hz stereo RGB images $(I^L_k, I^R_k)$, and ten tactile images $\{T_{k,c}\}_{c=1}^{10}$ indexed by source frame ID $k$ (timestamp $t_k$). Each session also records streams from a co-located head IMU and two $200$\,Hz wrist IMUs~\cite{imprintxTUI,imprintxFeelHub}. Converting these multi-rate logs into auditable training datasets poses three challenges. First, long recordings can suffer from dropped frames, non-monotonic timestamps, and null tactile channels, and the $200$\,Hz IMU streams must be aligned with $30$\,Hz vision--tactile frames. Second, VLM annotation, human review, and dataset release require de-identified video, whereas stereo depth estimation and SLAM require unaltered calibrated imagery. Third, continuous sessions lack task boundaries and structured action labels. Imprint Workbench resolves these challenges through three sequential stages linked end-to-end by source frame ID $k$ (Figure~\ref{fig:pipeline_provenance}).

\topic{Stage 1: Data validation.}
Before algorithmic processing, Imprint Workbench performs four validation checks on every raw session: verifying session metadata and calibration files, auditing temporal monotonicity and 1PPS synchronization, inspecting sequence continuity for dropped or duplicated frames, and enforcing signal validity by rejecting null tactile channels. Validated sessions are indexed by an immutable source frame ID $k$ and passed to Stage~2.

\topic{Stage 2: De-identification and semantic captioning.}
Stage~2 enforces mandatory de-identification before any video enters semantic captioning or dataset export. Unredacted footage is strictly prohibited from external use or release. Using a de-identification pipeline adapted for egocentric video, Stage~2 redacts faces and sensitive visual identifiers to produce a compliant review copy. Meanwhile, unaltered raw stereo images and head-IMU streams remain strictly isolated in restricted internal storage for Stage~3 spatial perception. Applied to the de-identified video, a VLM segments continuous recordings into task intervals $[k_{\mathrm{start}}, k_{\mathrm{end}}]$. The VLM also generates natural-language task descriptions and ordered labels from our 20-class action-primitive taxonomy. When higher temporal or semantic accuracy is required, human reviewers can optionally refine the task boundaries and action labels.

\topic{Stage 3: Spatial perception.}
Using the task intervals $[k_{\mathrm{start}}, k_{\mathrm{end}}]$ from Stage~2, Stage~3 runs sequentially on the unaltered raw stereo images and co-located head-IMU stream. Indexing by source frame ID $k$ limits computation strictly to active task intervals and avoids wasted processing on idle segments. Over each interval, geometry-only 3D hand poses are reconstructed and transformed into a static scene frame $\{M\}$ via SLAM, as detailed in Section~\ref{sec:pipe-hand}.

\topic{Workbench outputs.}
Verified streams from Stages~1--3 are serialized directly into outputs tailored to downstream robotics workflows (Table~\ref{tab:data_contract}). For algorithm developers, Imprint Workbench packages verified sensor streams, calibration files, annotations, and metadata manifests into an immutable processed multimodal archive. For policy and perception training, verified episodes are aligned to a discrete time grid via nearest-sample matching within a strict time tolerance. These aligned episodes are exported in standardized robotics dataset formats as two decoupled streams:
\begin{itemize}
  \item \textbf{Continuous vision--tactile observation streams} retain synchronized $30$\,Hz stereo RGB images, ten tactile images, aligned IMU readings, and 20-class action primitives through occlusion. This export supports vision--tactile perception and Ego2Tac (Section~\ref{sec:tac2ego}).
  \item \textbf{Verified 3D hand-pose trajectories} provide metric scene-frame hand targets (in meters, canonical 21-joint hand order) strictly at time steps passing geometric validation (Section~\ref{sec:pipe-hand}):
  \[
    \mathbf{a}(t_k) = \bigl[\,\mathbf{p}^{M}_{L,1}(t_k)^\top,\dots,\mathbf{p}^{M}_{L,21}(t_k)^\top,\;\mathbf{p}^{M}_{R,1}(t_k)^\top,\dots,\mathbf{p}^{M}_{R,21}(t_k)^\top\,\bigr]^\top \in \mathbb{R}^{126}.
  \]
  This export supports 3D policy learning and dexterous retargeting (Section~\ref{sec:hopt}).
\end{itemize}
Two export guarantees keep every dataset auditable. Under \emph{temporal fidelity}, any missing required sensor packet terminates the trajectory window instead of repeating stale frames or interpolating gaps. Under \emph{leakage-free splitting}, every episode and sub-window inherits an immutable source-recording identifier, keeping all segments from one physical session within a single training, validation, or test split.

\begin{table}[!htbp]
  \centering
  \caption[]{\textbf{Imprint Workbench data export specification.}}
  \label{tab:data_contract}
  \footnotesize\setlength{\tabcolsep}{4pt}\renewcommand{\arraystretch}{1.18}
  \setlength{\ReportTableWidth}{\dimexpr\linewidth-6\tabcolsep\relax}
  \begin{tabular}{@{}>{\raggedright\arraybackslash}p{0.185\ReportTableWidth}>{\raggedright\arraybackslash}p{0.245\ReportTableWidth}>{\raggedright\arraybackslash}p{0.285\ReportTableWidth}>{\raggedright\arraybackslash}p{0.285\ReportTableWidth}@{}}
    \toprule
    \tableheadrow
    \sffamily\textbf{Data Layer} & \sffamily\textbf{Raw FeelHub Input} & \sffamily\textbf{Processed Output} & \sffamily\textbf{Verifiable Guarantee} \\
    \midrule
    Stereo RGB \& tactile & $30$\,Hz stereo RGB images $(I^L_k, I^R_k)$ and ten tactile images $\{T_{k,c}\}_{c=1}^{10}$ & De-identified review copy; time-aligned stereo RGB and ten tactile images & 1PPS-checked, null-frame screened, de-identified before release, no frame hold/interpolation; continuous through occlusion \\
    Inertial streams & Head IMU + two $200$\,Hz wrist IMUs & Head IMU paired with raw stereo imagery for SLAM; all IMU streams grid-aligned & Nearest-sample matching within strict tolerance; supports rapid head motion \\
    Task \& action labels & Unsegmented continuous video logs & Segmented intervals $[k_{\mathrm{start}}, k_{\mathrm{end}}]$, task descriptions, 20-class action primitives & VLM proposals with optional human refinement \\
    3D hand targets & Calibrated stereo imagery without 3D labels & Optional $\mathbf{a}(t_k)\in\mathbb{R}^{126}$ scene-frame hand targets & Geometry-only, no model imputation, four-check geometric gate, monocular predictions excluded \\
    \bottomrule
  \end{tabular}
\end{table}

\subsection{Robust 3D Hand Pose Estimation under Fingertip Occlusion}\label{sec:pipe-hand}

Estimating accurate 3D poses of Imprint TUI-instrumented hands faces two visual obstacles. First, wearing Imprint TUI creates \emph{double occlusion} at the contact interface: ImpTac modules and cabling cover the fingertips, and during grasping the fingers wrap around the object. Standard bare-hand vision models therefore suffer severe landmark drift and silhouette depth bleeding during critical contact frames. Second, natural head motion causes camera-frame hand coordinates to drift even when the hands remain stationary. Over each indexed interval $[k_{\mathrm{start}}, k_{\mathrm{end}}]$, Stage~3 (Spatial Perception) resolves both obstacles strictly through calibrated stereo geometry and SLAM (Figure~\ref{fig:pipeline_provenance}).

\begin{figure}[!htbp]
  \centering
  \includegraphics[width=\linewidth]{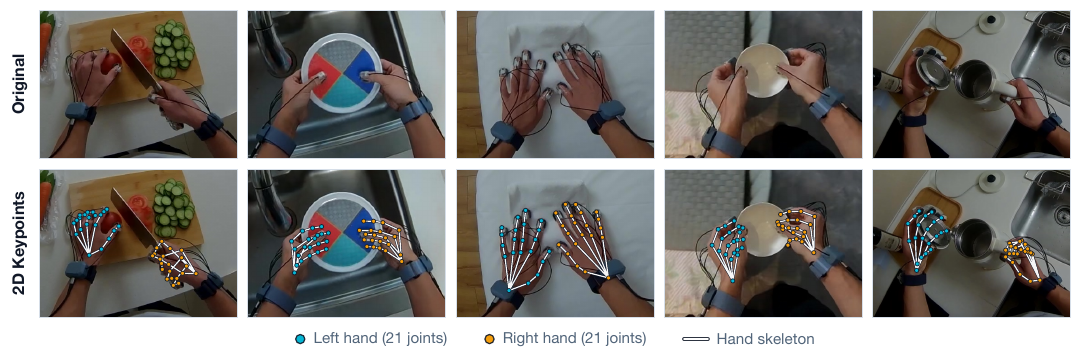}
  \caption[]{\textbf{2D bimanual hand-keypoint detection on Imprint TUI-instrumented hands.}
  Top row: recorded EgoTUI egocentric RGB views across five bimanual manipulation tasks.
  Bottom row: detected 21-joint 2D hand keypoints and skeletons for the left hand (cyan) and right hand (orange).}
  \label{fig:bimanual_keypoints}
\end{figure}

\topic{Stereo 3D anchors.}
On Imprint TUI-instrumented hands, fine-tuned YOLO26~\cite{jocher2026yolo26} achieves a 2D percentage of correct keypoints at a $0.05$ threshold (PCK@0.05) of $93.86\%$, compared with $45.73\%$ for MediaPipe~\cite{zhang2020mediapipe}. Qualitative results across five bimanual manipulation scenes further show that wearing fingertip tactile modules and cabling does not degrade our 2D hand-keypoint localization across open, curled, and contact-rich grasps (Figure~\ref{fig:bimanual_keypoints}). However, fine-tuned YOLO26 fails in cross-scene stereo matching on HOT3D ($0/180$ matched instances), whereas MediaPipe recovers $61/180$ instances. The default pipeline therefore pairs MediaPipe 2D landmarks with rectified semi-global block matching (SGBM) disparity~\cite{hirschmuller2008sgm}. Around sensor-covered fingertips and object edges, each left-view landmark queries SGBM disparity through a $3 \times 3$ local continuity filter. Unstable silhouette bleeding is rejected by this filter before 3D back-projection into the left camera frame.

\begin{figure}[!htbp]
  \centering
  \includegraphics[width=0.92\linewidth]{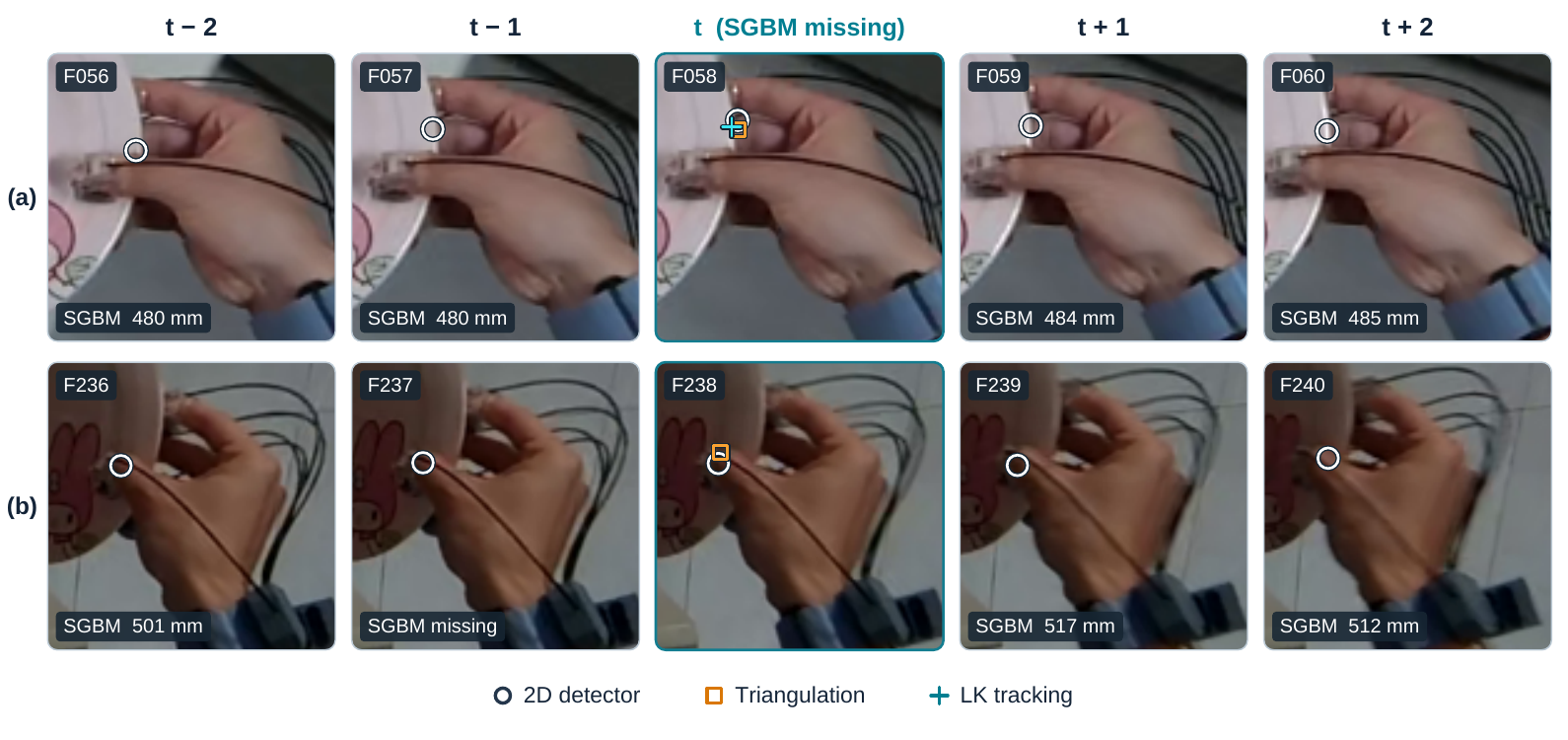}
  \caption[]{\textbf{Retained and rejected fingertip depth estimates under double occlusion.}
  Each row shows five consecutive frames centered on frame $t$ with missing SGBM depth at the target fingertip.
  Circles mark 2D detections, squares mark projected triangulation candidates, and the cross marks the projected Lucas--Kanade (LK) estimate.
  \textbf{(a)}~At frame F058, LK tracking refines the right index fingertip depth from $494$ to $483$\,mm, and MANO residual screening retains this geometric estimate.
  \textbf{(b)}~At frame F238, triangulation places the right middle fingertip at $599$\,mm, while missing depth at frame F237 prevents LK refinement. Because the candidate's $103.7$\,mm residual exceeds the $45$\,mm MANO threshold, the joint remains unavailable without imputation.}
  \label{fig:appb-joint-filtering}
\end{figure}

\topic{Missing-joint completion.}
Under double occlusion, SGBM alone provides sparse anchor joints but rarely yields complete 42-joint frames. To recover missing joints without fabricating geometry, Stage~3 applies a three-step completion cascade while accepted SGBM anchors are held fixed: (i)~calibrated two-view stereo triangulation, (ii)~Lucas--Kanade (LK) optical-flow consistency checks over short windows~\cite{lucas1981lk}, and (iii)~MANO hand-model residual screening~\cite{romero2017mano} against trusted SGBM anchors. Crucially, parametric-model imputation is strictly prohibited: accepted joints retain their measured geometric coordinates, whereas rejected candidates are marked unavailable and \emph{never} replaced by fitted MANO vertices. Across three real-world recordings ($3{,}905$ frames), this cascade raises the yield of complete two-hand frames from $0$ (SGBM alone) to $441$ (Table~\ref{tab:b8}, Figure~\ref{fig:appb-joint-filtering}) while maintaining the P95 three-frame fingertip residual at $11.6$\,mm, close to the $10.7$\,mm SGBM baseline.

\begin{table}[!htbp]
  \centering
  \caption[]{\textbf{42-joint completion yield and temporal consistency.} Rows progressively add geometry-only completion steps without model imputation (shaded row: deployed cascade); 3D trajectory export additionally requires matched SLAM poses and metadata checks.}
  \label{tab:b8}
  \footnotesize\setlength{\tabcolsep}{4pt}\renewcommand{\arraystretch}{1.16}
  \setlength{\ReportTableWidth}{\dimexpr\linewidth-4\tabcolsep\relax}
  \begin{tabular}{@{}>{\raggedright\arraybackslash}p{0.34\ReportTableWidth}>{\centering\arraybackslash}p{0.34\ReportTableWidth}>{\centering\arraybackslash}p{0.32\ReportTableWidth}@{}}
    \toprule
    \tableheadrow
    \sffamily\textbf{Cascade Step} & \sffamily\textbf{Complete 42-Joint Frames $\uparrow$ (of 3,905)} & \sffamily\textbf{Fingertip 3-Frame Residual P95 $\downarrow$ (mm)} \\
    \midrule
    SGBM~\cite{hirschmuller2008sgm} & 0 & \textbf{10.7} \\
    + Stereo triangulation & \textbf{1,343} & 24.9 \\
    + LK tracking~\cite{lucas1981lk} & 1,026 & 16.7 \\
    \oursrow
    \textbf{+ MANO filter~\cite{romero2017mano}} & 441 & 11.6 \\
    \bottomrule
  \end{tabular}
\end{table}

\topic{Monocular comparison.}
Monocular neural hand estimators such as ACE-Ego-Hand~\cite{liu2026aceegohand}, WiLoR~\cite{potamias2025wilor}, and ViDiHand2~\cite{wang2026vidihand2} produce smooth trajectories through occlusion. During physical contact, however, they diverge sharply from stereo geometry. For example, ViDiHand2 exhibits a $68.7$\,mm median 3D discrepancy during a plate grasp. These monocular estimates are therefore excluded from dataset export and restricted to diagnostic display for human reviewers.

\topic{Scene-frame alignment.}
To remove head-motion drift, validated camera-frame joints $\mathbf{p}^{C}_{h,j}(t_k) \in \mathbb{R}^3$ ($h \in \{L, R\}$, $j \in \{1,\dots,21\}$) are transformed into a per-recording static scene frame $\{M\}$:
\begin{equation}\label{eq:scene_transform}
  \mathbf{p}^{M}_{h,j}(t_k) = R_{MC}(t_k)\,\mathbf{p}^{C}_{h,j}(t_k) + \mathbf{t}_{MC}(t_k),
\end{equation}
where $T_{MC}(t_k) = \bigl(R_{MC}(t_k), \mathbf{t}_{MC}(t_k)\bigr) \in \mathrm{SE}(3)$ denotes the camera pose estimated by SLAM using the stereo camera and co-located head IMU. To balance accuracy with offline throughput, the default pipeline uses ORB-SLAM3~\cite{campos2021orbslam3}, which supports both stereo and stereo--inertial tracking. In benchmark evaluation on EuRoC (sequence \texttt{V1\_01\_easy}), ORB-SLAM3 achieves $57.0$ stereo frame pairs/s and a $4.65$\,cm ATE RMSE. Stella VSLAM~\cite{sumikura2019openvslam} provides a lower-drift stereo alternative at $3.58$\,cm ATE RMSE.

Finally, a strict geometric validation gate subjects every candidate 3D pose frame to four mandatory checks prior to export (Table~\ref{tab:data_contract}). Each frame must provide a valid matched SLAM pose, a consistent source frame ID and calibration, unambiguous left--right handedness, and all 42 geometrically validated joints. Because Stage~3 excludes monocular pose estimates, complete 42-joint stereo yield remains bounded by visibility under severe double occlusion.
\FloatBarrier
\section{Application 1: Tac2Ego2Tac}\label{sec:tac2ego}

\begin{figure}[!htb]
  \centering
  \includegraphics[width=0.84\linewidth]{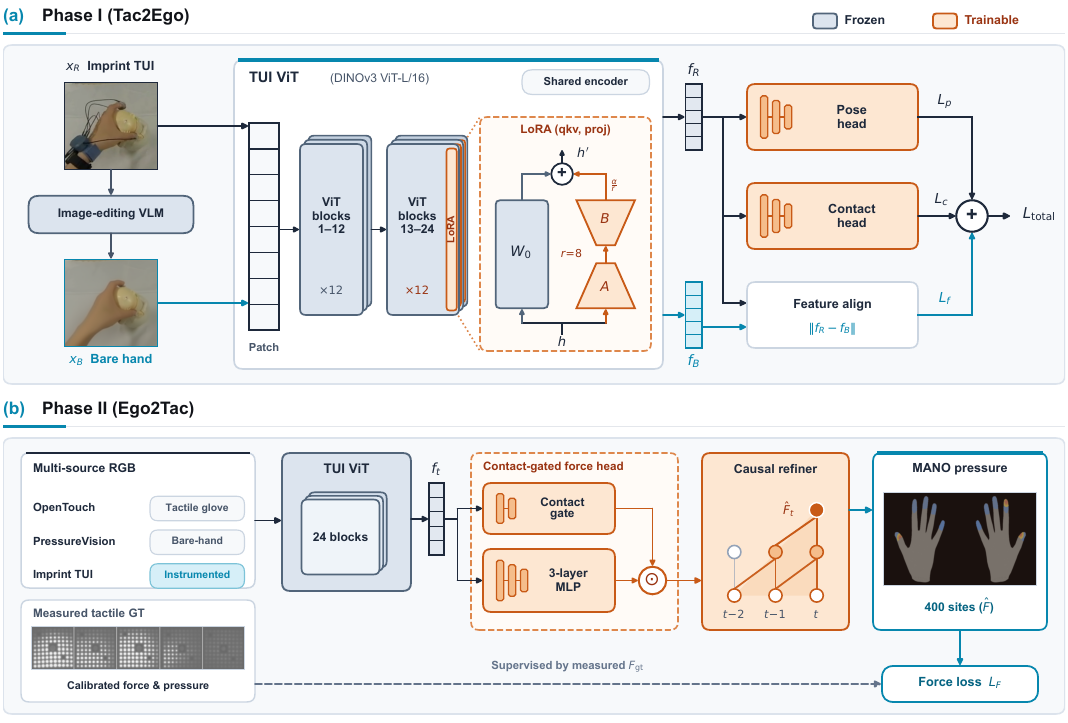}
  \caption[]{\textbf{Two-phase Tac2Ego2Tac architecture.} \textbf{(a)}~Phase~I (\textbf{Tac2Ego}): An image-editing VLM~\cite{wu2025qwenimage} converts Imprint TUI frames $x_R$ into paired bare-hand frames $x_B$. A frozen DINOv3 Vision Transformer (ViT-L/16) backbone with trainable low-rank adaptation (LoRA) adapters in the last 12 blocks then aligns their features $f_R$ and $f_B$ in TUI ViT under joint pose ($L_p$), contact ($L_c$), and feature-distance ($L_f$) losses (Equation~\eqref{eq:tac2ego_encoder}). \textbf{(b)}~Phase~II (\textbf{Ego2Tac}): With TUI ViT frozen, a contact-gated three-layer multilayer perceptron (MLP) and a causal refiner predict normalized pressure over 400 MANO surface sites. Training uses measured tactile ground truth from OpenTouch~\cite{song2025opentouch}, PressureVision~\cite{grady2022pressurevision}, and calibrated EgoTUI recordings ($L_F$).}
  \label{fig:tac2ego_arch}
\end{figure}

Large-scale egocentric video captures diverse bare-hand manipulation yet lacks physical tactile measurements. Conversely, wearable tactile sensors alter hand appearance, creating a visual domain shift for transfer to bare-hand video. Because Imprint TUI limits hardware coverage to the fingertips and wrist, \textbf{Tac2Ego2Tac} bridges this remaining gap in two phases (Figure~\ref{fig:tac2ego_arch}). \textbf{Phase~I (Tac2Ego)} removes the localized hardware from key frames and aligns instrumented and bare-hand features in a shared visual encoder. \textbf{Phase~II (Ego2Tac)} freezes this encoder and trains a force predictor on measured tactile data to infer contact and pressure directly from monocular RGB video.

\subsection{Tac2Ego}\label{sec:tac2ego-method}

\topic{The visual domain gap.}
Existing Ego2Tac supervision approaches fall into two paradigms. Geometry-based pipelines such as FAH~\cite{cao2026fah} and TactoHand~\cite{xi2026tactohand} estimate contact on bare-hand datasets (HOT3D~\cite{banerjee2025hot3d}, ARCTIC~\cite{fan2023arctic}) from 3D hand--object proximity. They preserve natural hand appearance but lack measured force and cannot distinguish light touch from firm grasps. In contrast, tactile glove datasets (OpenTouch~\cite{song2025opentouch}, TouchScale~\cite{li2026touchscale}, TouchAnything~\cite{zhou2026touchanything}) record real contact forces while concealing the hand under fabric and electronics. Per-frame glove removal (Glove2Hand~\cite{zhang2026glove2hand}, TouchSight~\cite{zhou2026touchsight}) must reconstruct hidden palm and finger geometry for every frame. Meanwhile, mixed-domain training (EgoTac~\cite{zhang2026egotac}, HOPE~\cite{jeon2026hope}) leaves an appearance shift between instrumented and bare hands. Imprint TUI narrows this gap at the hardware level. Because the palm and finger shafts remain exposed, visual differences from bare hands are restricted to the distal fingertips, thin dorsal tethers, and wrist cuffs.

\begin{figure}[!htb]
  \centering
    \makebox[\linewidth][l]{\hspace*{-0.014\linewidth}\includegraphics[width=1.018\linewidth]{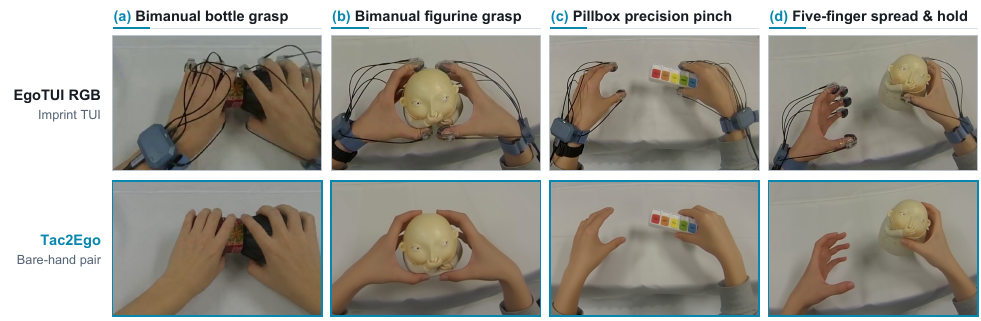}}%
    \caption[]{\textbf{Localized Tac2Ego bare-hand conversion across manipulation scenes.} Top: recorded EgoTUI frames with Imprint TUI worn over exposed bare hands. Bottom: bare-hand counterparts produced by an image-editing VLM~\cite{wu2025qwenimage} across \textbf{(a)}~a bottle grasp, \textbf{(b)}~a figurine grasp, \textbf{(c)}~a pillbox precision pinch, and \textbf{(d)}~a five-finger spread with a single-hand figurine hold. Editing removes only the fingertip modules, dorsal tethers, and wrist cuffs while preserving skin tone, articulation, and object contact geometry for Phase~I alignment ($L_f$).}%
  \label{fig:tac2ego_conversion}
\end{figure}

\topic{Bare-hand synthesis and alignment.}
Phase~I bridges the visual domain gap between instrumented and bare-hand imagery in two steps (Figure~\ref{fig:tac2ego_arch}a). First, we apply an image-editing VLM~\cite{wu2025qwenimage} to selected EgoTUI key frames $x_R$. Editing replaces only the ImpTac-H modules, dorsal tethers, and wrist cuffs with natural skin, producing bare-hand counterparts $x_B$. Across full grasps, precision pinches, and open-hand postures (Figure~\ref{fig:tac2ego_conversion}), the exposed skin tone, finger articulation, and object contact boundaries remain unchanged. Each synthesized frame $x_B$ therefore remains aligned with the measured ImpTac ground truth.

Second, to avoid editing every frame in large datasets, we align both domains within a shared Vision Transformer (\textbf{TUI ViT}) encoder $E(\cdot)$. We freeze a pretrained DINOv3 ViT-L/16 backbone~\cite{simeoni2025dinov3} and insert low-rank adaptation (LoRA) adapters~\cite{hu2022lora} into the self-attention query--key--value (QKV) and output projections of the last 12 blocks. Passing paired frames through $E(\cdot)$ yields features $f_R = E(x_R)$ and $f_B = E(x_B)$. We jointly optimize the LoRA parameters and auxiliary heads under
\begin{equation}\label{eq:tac2ego_encoder}
  L_{\mathrm{total}} = L_p(\hat{\mathbf{y}}_p(f_R), \mathbf{y}_p) + L_c(\hat{\mathbf{y}}_c(f_R), \mathbf{y}_c) + L_f(f_R, f_B),
\end{equation}
where $L_p$ supervises a pose head for 3D MANO hand pose, $L_c$ supervises a contact head for per-region binary contact, and $L_f$ minimizes the feature distance between $f_R$ and $f_B$. Joint optimization with $L_p$ and $L_c$ prevents trivial feature collapse while mapping raw EgoTUI frames into the bare-hand visual feature space. Consequently, synthesized frames $x_B$ are needed only during Phase~I; Phase~II force-regression training operates directly on raw EgoTUI recordings.

\subsection{Ego2Tac}\label{sec:ego2tac}

\topic{Tactile force regression.}
In Phase~II, we freeze the aligned TUI ViT encoder and train a force predictor using its features $f_t$ (Figure~\ref{fig:tac2ego_arch}b). The module combines a contact-gated three-layer multilayer perceptron (MLP) with a short-horizon causal temporal refiner to predict normalized pressure $\hat{F}$ across $400$ MANO surface sites~\cite{romero2017mano}. It is supervised by a force regression loss $L_F$ using three datasets with measured tactile ground truth: OpenTouch~\cite{song2025opentouch} (tactile glove), PressureVision~\cite{grady2022pressurevision} (bare hand), and calibrated EgoTUI sessions recorded with Imprint FeelHub. All models are trained in bfloat16 precision on two NVIDIA H100 GPUs.

\begin{figure}[!htb]
  \centering
  \includegraphics[width=0.84\linewidth]{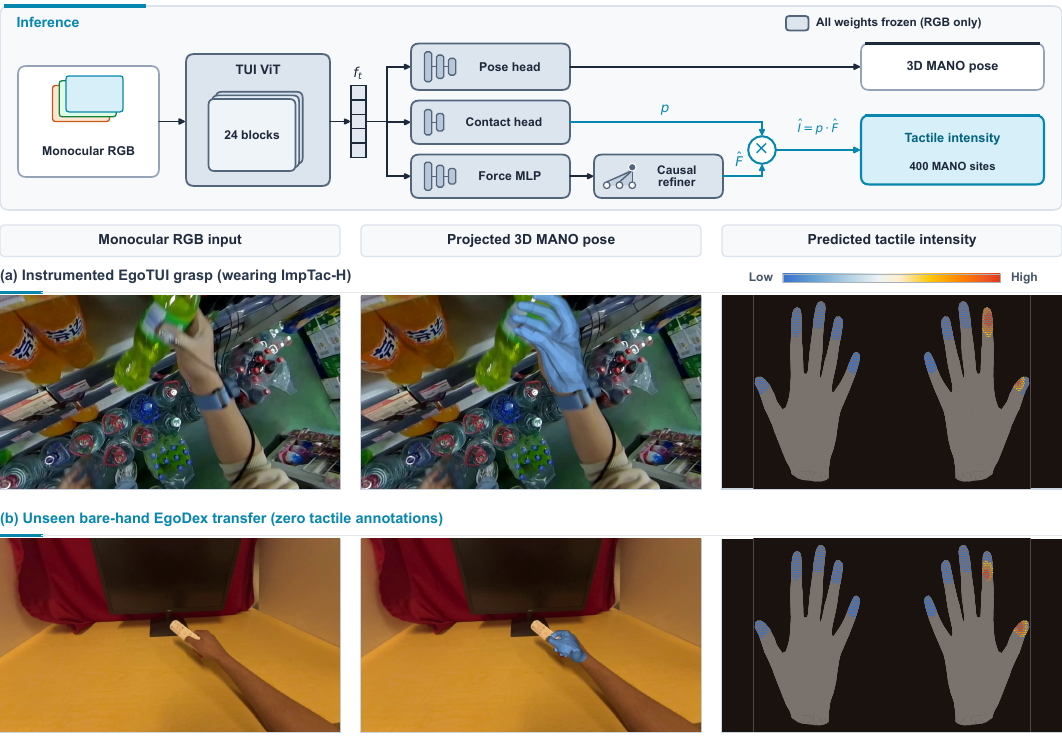}
  \caption[]{\textbf{Monocular RGB inference with the frozen Tac2Ego2Tac model.} Using the same frozen TUI ViT encoder and force head (top), the model predicts MANO hand pose and contact-weighted tactile intensity $\hat{I} = p \cdot \hat{F}$ from monocular RGB. Results are shown on \textbf{(a)}~an instrumented EgoTUI supermarket bottle grasp performed with ImpTac-H and \textbf{(b)}~an unseen bare-hand EgoDex~\cite{hoque2026egodex} remote-control grasp with no tactile annotations.}
  \label{fig:inference}
\end{figure}

At inference, all weights remain frozen and the system takes only monocular RGB input (Figure~\ref{fig:inference}, top). From the shared feature $f_t$, the Phase~I pose and contact heads output the 3D MANO pose and per-region contact probability $p_i \in [0,1]$, while the Phase~II force branch outputs normalized pressure $\hat{F}_i$. Multiplying $p_i$ and $\hat{F}_i$ yields per-region tactile intensity $\hat{I}_i = p_i \cdot \hat{F}_i$, allowing one frozen model to operate across both instrumented recordings and bare-hand video.

\topic{Cross-domain benchmarks and generalization.}
We evaluate the trained Ego2Tac model on the held-out test splits of \textbf{OpenTouch}~\cite{song2025opentouch} (\textbf{OT}, tactile glove) and \textbf{PressureVision}~\cite{grady2022pressurevision} (\textbf{PV}, bare hand). Following each benchmark's protocol, we report per-region intensity MAE ($\downarrow$) and contact F1 at a $0.5$ threshold ($\uparrow$) separately for each domain (Table~\ref{tab:tac2ego_main}).

\begin{table}[!htb]
  \centering
  \caption[]{\textbf{Monocular Ego2Tac benchmarks on OpenTouch and PressureVision.} Evaluated on held-out OpenTouch~\cite{song2025opentouch} (OT, tactile glove) and PressureVision~\cite{grady2022pressurevision} (PV, bare hand) splits. Under multi-domain evaluation, Tac2Ego2Tac lowers bare-hand PV intensity MAE by $35.2\%$ relative to HOPE ($0.57$ vs.\ $0.88$) and by $88.9\%$ relative to EgoTac ($5.12$). It also achieves the lowest MAE on OT ($1.21$). Bold indicates the best value in each column, including ties; all numbers are rounded to two decimal places (\textsuperscript{\dag}\,reported as $0.847$ in~\cite{jeon2026hope}).}
  \label{tab:tac2ego_main}
  \footnotesize\setlength{\tabcolsep}{5pt}\renewcommand{\arraystretch}{1.18}
  \setlength{\ReportTableWidth}{\dimexpr\linewidth-8\tabcolsep\relax}
  \begin{tabular}{@{}>{\raggedright\arraybackslash}p{0.32\ReportTableWidth}>{\centering\arraybackslash}p{0.17\ReportTableWidth}>{\centering\arraybackslash}p{0.17\ReportTableWidth}>{\centering\arraybackslash}p{0.17\ReportTableWidth}>{\centering\arraybackslash}p{0.17\ReportTableWidth}@{}}
    \toprule
    \tableheadrow
    \sffamily\textbf{Method} & \sffamily\textbf{OT MAE $\downarrow$} & \sffamily\textbf{OT F1 $\uparrow$} & \sffamily\textbf{PV MAE $\downarrow$} & \sffamily\textbf{PV F1 $\uparrow$} \\
    \midrule
    EgoTac~\cite{zhang2026egotac} & 2.79 & 0.81 & 5.12 & 0.71 \\
    HOPE~\cite{jeon2026hope} & 1.23 & \textbf{0.89} & 0.88 & \textbf{0.85}\textsuperscript{\dag} \\
    \oursrow
    \textbf{Tac2Ego2Tac (Ours)} & \textbf{1.21} & 0.85 & \textbf{0.57} & \textbf{0.85} \\
    \bottomrule
  \end{tabular}
\end{table}

On bare-hand PressureVision, Tac2Ego2Tac reduces intensity MAE by $35.2\%$ relative to HOPE ($0.57$ vs.\ $0.88$) and by $88.9\%$ relative to EgoTac ($5.12$), while matching HOPE in contact F1 ($0.85$ vs.\ $0.85$; reported as $0.847$ in~\cite{jeon2026hope}). On OpenTouch, it achieves the lowest intensity MAE ($1.21$ vs.\ $1.23$ and $2.79$) and attains $0.85$ contact F1 (vs.\ $0.89$). Note that in Phase~II, the force predictor is trained jointly on OpenTouch, PressureVision, and EgoTUI. The PressureVision score therefore reflects multi-domain supervised evaluation rather than strict zero-shot transfer; controlled ablations isolating the net EgoTUI gain are left to future work (Section~\ref{sec:conclusion}). Qualitatively, the frozen model localizes fingertip tactile intensity on both an instrumented EgoTUI grasp and an unseen bare-hand EgoDex~\cite{hoque2026egodex} clip without tactile labels (Figure~\ref{fig:inference}).

\begin{figure}[!htbp]
  \centering
    \makebox[\linewidth][l]{\hspace*{0.053\linewidth}\includegraphics[width=0.870\linewidth]{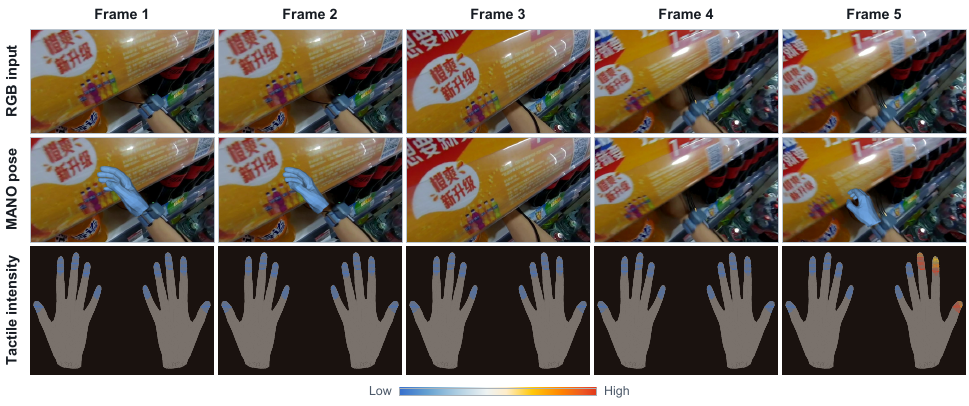}}%
  \caption[]{\textbf{Monocular RGB failure under shelf occlusion.} In a shelf-occluded FAH reach sequence~\cite{cao2026fah}, predicted tactile intensity remains near the baseline across the first four occluded frames and increases on the right fingertips only once the hand re-emerges from behind the shelf edge in Frame~5.}
  \label{fig:occlusion_failure}
\end{figure}

\topic{Physical limits under occlusion.}
Monocular RGB inference still faces fundamental visual limits. When contact occurs behind an occluder, RGB imagery cannot capture surface deformation or applied loads. In a shelf-occluded FAH sequence~\cite{cao2026fah} (Figure~\ref{fig:occlusion_failure}), predicted tactile intensity remains near the baseline across the first four occluded frames, even where projected hand poses appear. Intensity rises on the right fingertips only after the hand re-emerges in Frame~5. Transparent objects, severe motion blur, and surface deformability outside the training range similarly degrade force-prediction accuracy. Thus, Ego2Tac extends tactile perception to unoccluded bare-hand video yet cannot replace physical sensors under severe occlusion or during precision manipulation. Section~\ref{sec:hopt} next demonstrates how direct ImpTac sensing enables contact-aware dexterous retargeting and tactile-informed dexterous manipulation.

\FloatBarrier
\section{Application 2: Tac2Dex}\label{sec:hopt}

\begin{figure}[!htbp]
  \centering
  \includegraphics[width=0.8\linewidth]{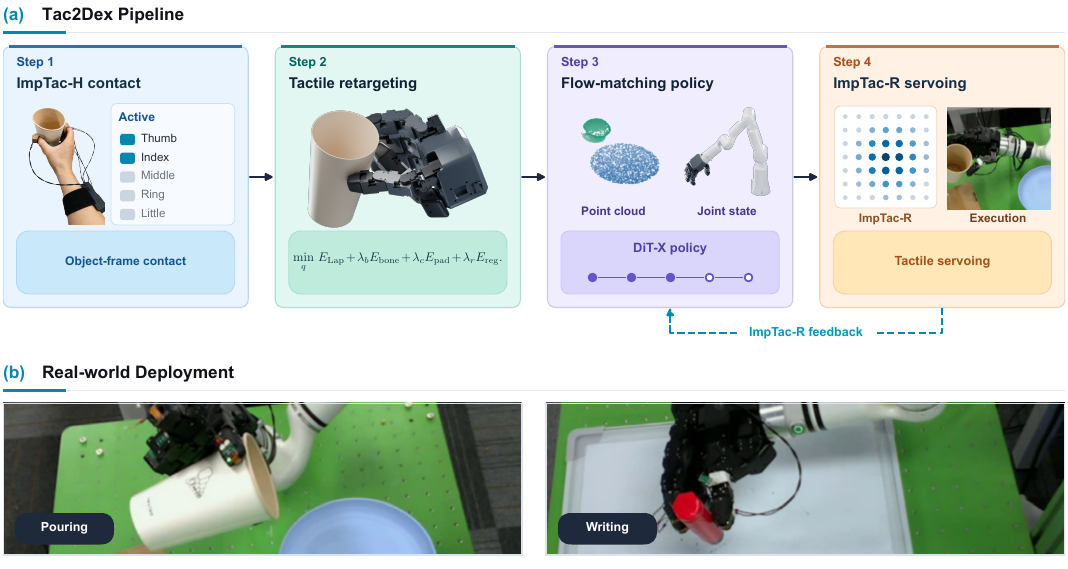}
  \caption[]{\textbf{From human contact to robot manipulation.}
  \textbf{(a)}~ImpTac-H contacts are transformed into the object frame to constrain tactile retargeting (Steps~1--2). A flow-matching DiT-X policy maps point clouds and joint states to motion and force targets (Step~3). Real-time ImpTac-R feedback closes the tactile servoing loop (Step~4).
  \textbf{(b)}~The Linker Hand pours from a paper cup and writes with a marker.}
  \label{fig:hopt}
\end{figure}

In this section, we introduce Tac2Dex. Contact-aware retargeting converts multimodal human manipulation data acquired by Imprint FeelHub into high-quality dexterous hand demonstrations. We use these demonstrations to train robot manipulation policies for real-world hardware deployment. Figure~\ref{fig:hopt} illustrates the overall pipeline.

\subsection{From Imprint FeelHub Human Data to Robot Demonstrations}\label{sec:hopt-retarget}

\begin{figure}[!htbp]
  \centering
  \includegraphics[width=0.8\linewidth]{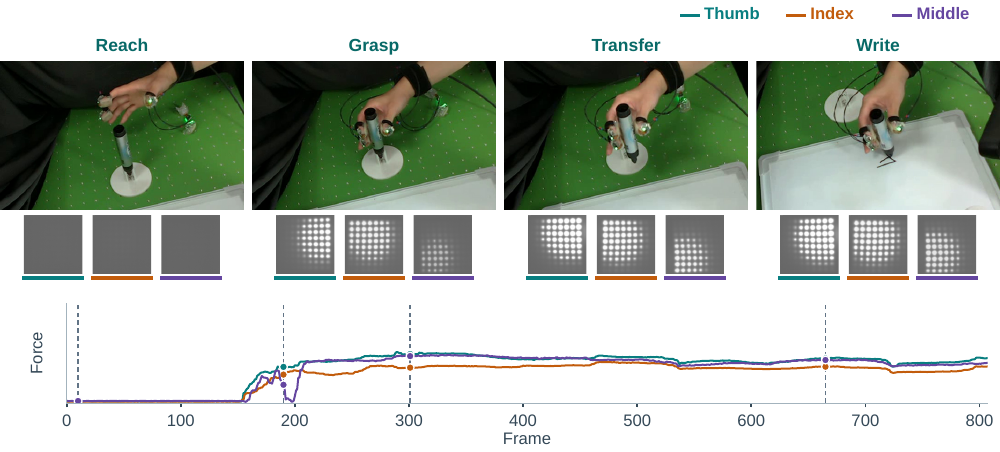}
  \caption[]{\textbf{Example of synchronized video, ImpTac-H tactile images and contact forces.} Each column pairs a video frame with the corresponding ImpTac-H tactile images. The curves show the magnitude of the measured force at each fingertip.}
  \label{fig:tac2dex-humandata}
\end{figure}

We employ Imprint FeelHub to acquire visual and tactile data during human manipulation. From the visual stream, we extract 3D hand poses (Section~\ref{sec:pipeline}) and track 6-DoF object poses using FoundationPose~\cite{wen2024foundationpose}. From the tactile stream, contact forces and contact locations are extracted. Figure~\ref{fig:tac2dex-humandata} shows a representative data example of hand writing using a marker pen.

\begin{figure}[!htbp]
  \centering
  \includegraphics[width=\linewidth]{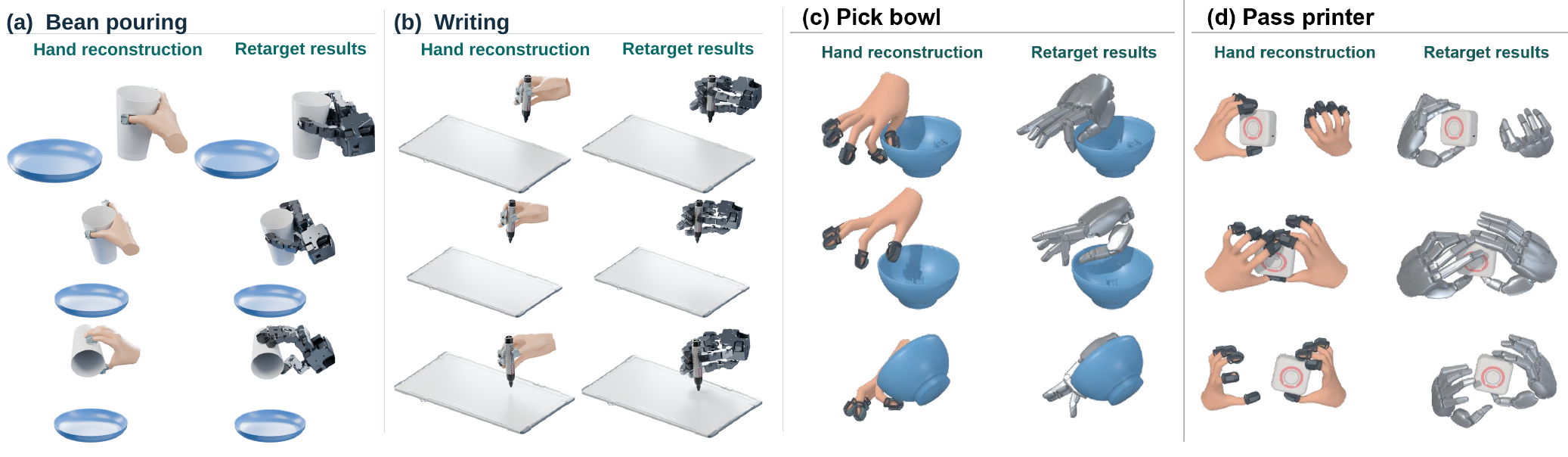}
  \caption[]{\textbf{Human hand reconstruction and contact-aware retargeting.} In each task, the left column shows the reconstructed human hand wearing ImpTac-H. The right column shows the retargeted dexterous hand pose and object.}
  \label{fig:tac2dex-retargeting}
\end{figure}

\topic{Contact-Aware Retargeting.}
Following TopoRetarget~\cite{wu2026toporetarget}, we construct a distance-weighted graph Laplacian over hand keypoints and object surface samples.
We use ImpTac-H measurements to guide fingertip placement and suppress slip during sustained contact.
Let $q$ denote the sequence of wrist poses and finger joint angles of the dexterous hand.
We solve
\begin{equation}\label{eq:hopt_retarget}
\begin{aligned}
\min_q\quad & E_{\mathrm{Lap}}(q)
              + \lambda_b E_{\mathrm{bone}}(q)
              + \lambda_c E_{\mathrm{pad}}(q)
              + \lambda_r E_{\mathrm{reg}}(q).
\end{aligned}
\end{equation}
The term $E_{\mathrm{Lap}}$ preserves the relative hand--object geometry, based on the reference data from human hand-object trajectories. $E_{\mathrm{bone}}$ enforces the kinematic constraints of the robot hand.
Enabled by the physical isomorphism between ImpTac-H and ImpTac-R, $E_{\mathrm{pad}}$ aligns the ImpTac-R CoP and surface normal with the corresponding ImpTac-H targets in the object frame.
The regularizer $E_{\mathrm{reg}}$ smooths the trajectory and suppresses slip during sustained contact.
It penalizes tangential motion of the contact point relative to the object between consecutive frames.
The coefficients $\lambda_b$, $\lambda_c$, and $\lambda_r$ weight the kinematic, contact, and regularization terms, respectively.
Some examples of hand-object interaction reconstruction and dexterous hand trajectories obtained via retargeting are shown in Figure \ref{fig:tac2dex-retargeting}.

\begin{figure}[!htbp]
  \centering
  \includegraphics[width=0.7\linewidth]{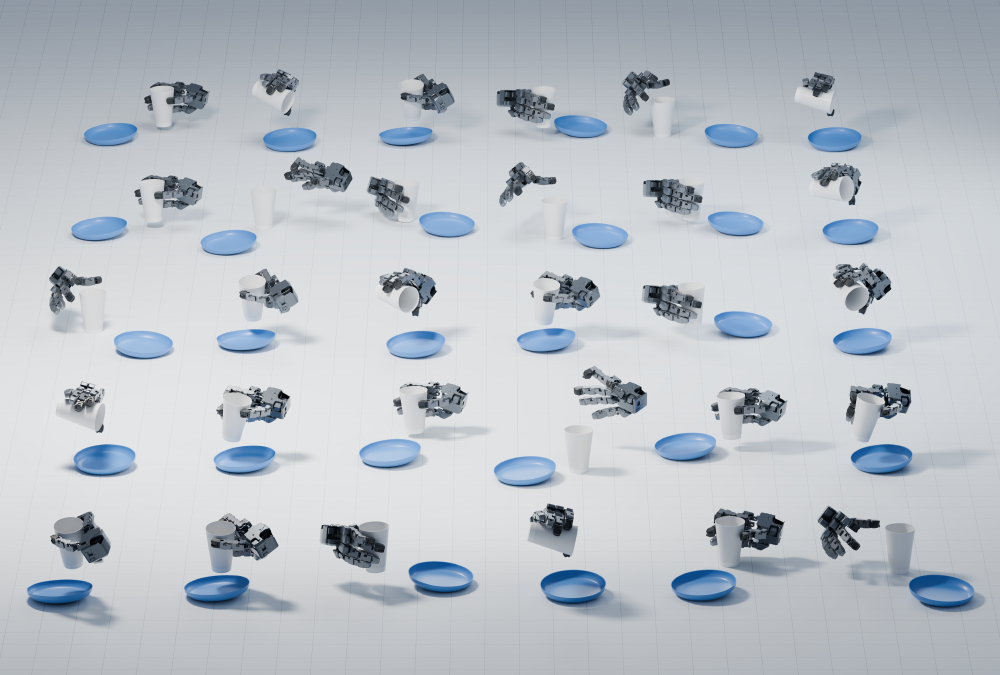}
  \caption[]{\textbf{Selected frames from spatially augmented pouring trajectories.}}
  \label{fig:tac2dex_aug}
\end{figure}

\topic{Spatial augmentation of robot demonstrations.}
To increase the diversity of robot data, we apply spatial augmentation to the retargeted robot demonstrations. 
The core principle is to preserve relative poses between the dexterous hand and interacting objects during physical contact, while varying initial poses and intermediate transport trajectories. Taking bean pouring as an example, the initial positions of the cup and receiving dish are randomized independently. We adapt the wrist approach trajectory toward the relocated cup and maintain the original hand-to-cup relative pose throughout grasping and transport. Trajectory planning then generates a smooth transport path toward the dish, after which the cup follows its original pouring trajectory relative to the dish.
Figure \ref{fig:tac2dex_aug} shows some frames from the augmented trajectory for bean pouring task.

\topic{Performance Evaluation of Contact-Aware Retargeting.}
We benchmark Tac2Dex against five kinematic and geometric retargeting baselines: REGRIND~\cite{feng2026regrind}, TopoRetarget~\cite{wu2026toporetarget}, DexEngine (IK)~\cite{yu2026dexengine}, and the Vector and DexPilot variants of AnyTeleop~\cite{qin2023anyteleop}. All methods take identical human hand motions and object trajectories as input reference. For a comprehensive comparison, the contact-aware retargeting performance is evaluated across object tracking accuracy and hand--object contact fidelity using the following metrics:
\begin{itemize}
    \item \textit{Interpenetration Violation Rate ($\mathrm{IVR}_{0.5}$, $\downarrow$).}
  Let $\mathcal{T}$ denote the set of all trajectory frames.
  At frame $t$, $p_t$ is the maximum penetration depth between the robot hand and object meshes.
  The metric $\mathrm{IVR}_{0.5}$ measures the percentage of frames in which $p_t$ exceeds $0.5$\,mm.
  We also include the approaching phase because premature contact can displace the object before the fingers close around it.
  \begin{align}
        \mathrm{IVR}_{0.5} &= \frac{100}{|\mathcal{T}|} \sum_{t \in \mathcal{T}} \mathbf{1}\!\left[p_t > 0.5\,\mathrm{mm}\right]. \label{eq:ivr}
  \end{align}

  \item \textit{Active-Contact Satisfaction Rate ($\mathrm{CSR}_{2}$, $\uparrow$).}
  Let $\mathcal{F}_t$ denote the fingers in contact according to ImpTac-H at frame $t$.
  The set $\mathcal{T}_{\mathrm{c}}=\{t\in\mathcal{T}:\mathcal{F}_t\neq\varnothing\}$ contains all frames with at least one contact finger.
  For each $f\in\mathcal{F}_t$, $d_{tf}$ is the unsigned distance from the ImpTac-R pad center $\mathbf{c}_{tf}$ to the nearest point on the object surface $\mathcal{S}_t$.
  A frame satisfies the criterion when \emph{every} active pad center lies within $2$\,mm of the object surface.
  This metric evaluates how well a dexterous hand reproduces the contact patterns of a human hand.
  \begin{align}
      \mathrm{CSR}_{2}   &= \frac{100}{|\mathcal{T}_{\mathrm{c}}|} \sum_{t \in \mathcal{T}_{\mathrm{c}}} \mathbf{1}\!\left[\max_{f \in \mathcal{F}_t} d_{tf} \le 2\,\mathrm{mm}\right],
  \qquad d_{tf} = \min_{\mathbf{y} \in \mathcal{S}_t} \lVert \mathbf{c}_{tf} - \mathbf{y} \rVert_2. \label{eq:contact_completeness}
  \end{align}

  \item \textit{Contact-Feasible Smoothness Index ($\mathrm{FSI}$, $\uparrow$).}
  We evaluate kinematic smoothness jointly with interpenetration, active-contact satisfaction, and motion acceleration.
  The mean wrist linear acceleration $a_w$ is normalized by standard gravity $g = 9.81\,\mathrm{m/s^2}$, and the mean finger-joint angular acceleration $a_f$ is normalized by the reference angular acceleration $\alpha_0=10\,\mathrm{rad/s^2}$. Here, $\bigl[1+\tfrac{1}{2}(a_w/g+a_f/\alpha_0)\bigr]^{-1}$ defines the dimensionless smoothness term. Achieving a high $\mathrm{FSI}$ requires smooth motion, minimal interpenetration, and simultaneous proximity of all contacting fingertips to the object surface.
  \begin{align}
      \mathrm{FSI}       &= \left(1 - \frac{\mathrm{IVR}_{0.5}}{100}\right)\frac{\mathrm{CSR}_{2}}{100} \cdot \frac{100}{1 + \tfrac{1}{2}\!\left(a_w / g + a_f / \alpha_0\right)}. \label{eq:fsi}
  \end{align}

  \item \textit{Object Pose Error ($e^p$, $e^R$, $\downarrow$) and Tracking Success Rate (SR, $\uparrow$)}. Let $(\mathbf{x}_t^\star, \mathbf{R}_t^\star)$ denote the reference object position and orientation at frame $t$, and let $(\mathbf{x}_{it}, \mathbf{R}_{it})$ denote the tracked object pose in rollout $i$ under the retargeted robot trajectory. Translation error is measured by the Euclidean distance, while rotation error is defined as the relative rotation angle,
\begin{equation}\label{eq:hopt_pose_errors}
  e^p_{it}=\lVert\mathbf{x}_{it}-\mathbf{x}_t^\star\rVert_2,
  \qquad
  e^R_{it}=\arccos\!\left(
  \frac{\operatorname{tr}\!\left((\mathbf{R}_t^\star)^\top\mathbf{R}_{it}\right)-1}{2}
  \right).
\end{equation}
$\mathcal{T}$ is the set of all frames, and let $\mathcal{I}$ contains the rollouts that completed the entire sequence without a failure. For position and rotation tolerances $(\delta_p,\delta_R)$, the tracking success rate is defined as
\begin{equation}\label{eq:hopt_tracking_success}
  \mathrm{SR}(\delta_p,\delta_R)=\frac{100}{N}\sum_{i\in\mathcal{I}}
  \mathbf{1}\!\left[\max_{t\in\mathcal{T}} e^p_{it}\leq\delta_p\right]
  \mathbf{1}\!\left[\max_{t\in\mathcal{T}} e^R_{it}\leq\delta_R\right].
\end{equation}
  
\end{itemize}

\begin{figure}[!htbp]
  \centering
    \includegraphics[width=0.90\linewidth]{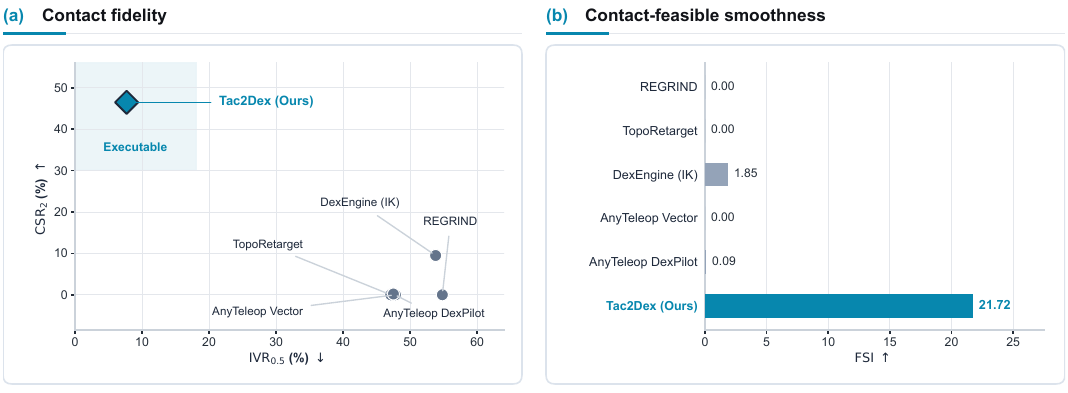}%
  \caption[]{\textbf{Contact fidelity and smoothness across retargeting methods.}
  \textbf{(a)}~The upper-left region combines low interpenetration ($\mathrm{IVR}_{0.5}$) with high active-contact satisfaction ($\mathrm{CSR}_{2}$).
  \textbf{(b)}~The contact-feasible smoothness index $\mathrm{FSI}$ of various methods. }
  \label{fig:hopt_pareto}
\end{figure}

Figure~\ref{fig:hopt_pareto} summarizes the retargeting results. Under position control, excessive interpenetration ($\mathrm{IVR}_{0.5}$) can induce large reaction forces, saturate joint torques, or deform the object; thus, the upper-left region of Figure~\ref{fig:hopt_pareto}a represents the desirable regime combining reliable contact with low interpenetration, where Tac2Dex substantially outperforms all baselines.

Quantitatively, REGRIND, TopoRetarget, and both AnyTeleop variants exhibit interpenetration violation rates of $47.1\%\text{--}54.8\%$, while their active-contact satisfaction rates remain at $0.0\%\text{--}0.2\%$ ($\mathrm{FSI} \le 0.09$). DexEngine (IK) performs better, reaching a $9.5\%$ active-contact satisfaction rate alongside a $53.8\%$ interpenetration violation rate. Enabled by contact alignment between ImpTac-H and ImpTac-R together with anti-slip constraints, Tac2Dex reduces $\mathrm{IVR}_{0.5}$ to $7.7\%$. Meanwhile, $\mathrm{CSR}_2$ reaches $46.5\%$, representing a $4.9\times$ improvement over the strongest baseline, and $\mathrm{FSI}$ reaches $21.72$, which is $11.7\times$ the DexEngine (IK) score of $1.85$.

\begin{table}[!htbp]
  \centering
  \caption[]{\textbf{Object pose tracking accuracy in simulation.}
  The cup pose tracking results during bean pouring. 
  Mean pose errors include all frames from all rollouts.
  Bold indicates the best value in each column.}
  \label{tab:hopt_tracking}
  \footnotesize\setlength{\tabcolsep}{3pt}\renewcommand{\arraystretch}{1.18}
  \setlength{\ReportTableWidth}{\dimexpr\linewidth-10\tabcolsep\relax}
  \begin{tabular}{@{}>{\raggedright\arraybackslash}p{0.28\ReportTableWidth}*{3}{>{\centering\arraybackslash}p{0.14\ReportTableWidth}}>{\centering\arraybackslash}p{0.16\ReportTableWidth}>{\centering\arraybackslash}p{0.14\ReportTableWidth}@{}}
    \toprule
    \tableheadrow
    \sffamily\textbf{Retargeting method} &
    \multicolumn{3}{c}{\sffamily\textbf{Tracking success $\mathrm{SR}$ (\%) $\uparrow$}} &
    \multicolumn{2}{c@{}}{\sffamily\textbf{Mean pose error $\downarrow$}} \\
    \cmidrule(lr){2-4}\cmidrule(l){5-6}
    & $3$\,cm / $30^\circ$ & $1$\,cm / $10^\circ$ & $5$\,mm / $5^\circ$
    & \shortstack{Translation\\(mm)} & \shortstack{Rotation\\($^\circ$)} \\
    \midrule
    REGRIND & \textbf{100.00} & 96.88 & 28.13 & 1.09 & 0.89 \\
    TopoRetarget & 96.88 & 78.13 & 50.00 & 1.48 & 1.61 \\
    DexEngine (IK) & 90.63 & 3.13 & 0.00 & 3.06 & 5.99 \\
    AnyTeleop Vector & \textbf{100.00} & \textbf{100.00} & 25.00 & 1.36 & 1.39 \\
    AnyTeleop DexPilot & \textbf{100.00} & \textbf{100.00} & 0.00 & 1.83 & 2.44 \\
    \oursrow
    \textbf{Tac2Dex (Ours)} & \textbf{100.00} & \textbf{100.00} & \textbf{71.88} & \textbf{0.98} & \textbf{0.82} \\
    \bottomrule
  \end{tabular}
\end{table}

Furthermore, we evaluate object pose trajectory accuracy after retargeting. Table~\ref{tab:hopt_tracking} reports the cup pose tracking results during bean pouring. Our method achieves the lowest mean translation error ($0.98\,\mathrm{mm}$) and mean rotation error ($0.82^\circ$). In terms of tracking success rate, all methods exceed $90\%$ under the loose tolerance of $3\,\mathrm{cm}$ and $30^\circ$. When the tolerance tightens to $5\,\mathrm{mm}$ and $5^\circ$, however, our method demonstrates a clear advantage with a $71.88\%$ success rate, whereas the success rates of DexEngine (IK) and AnyTeleop DexPilot drop to $0\%$.

\subsection{Flow-Matching-Based Policy and Real-World Deployment}\label{sec:hopt-policy}

We train a DiT-X diffusion transformer policy on the retargeted demonstrations using flow matching~\cite{yan2025maniflow,lipman2023flowmatching}. To mitigate the visual domain gap, the manipulated object and dexterous hand scene are represented as 3D point clouds. PointNet~\cite{qi2017pointnet} extracts geometric features from the object point cloud, which are combined with tactile forces, wrist pose, and finger joint angles to form the conditioning vector $c$. Conditioned on $c$, the policy outputs an action chunk $A$ that pairs dexterous hand motion commands (wrist pose and finger joint targets) with predicted fingertip force targets.

At inference, the policy operates in a receding-horizon loop: the robot executes the first few steps of each action chunk and replans from updated multimodal observations. 
In parallel, a local tactile controller tracks the predicted fingertip force targets using real-time ImpTac-R feedback. Because ImpTac-H and ImpTac-R share identical structure and a canonical local coordinate frame (Section~\ref{sec:hardware}), contact and force targets transfer directly across the two sensors without domain adaptation.

\begin{figure}[!htbp]
  \centering
  \includegraphics[width=0.92\linewidth]{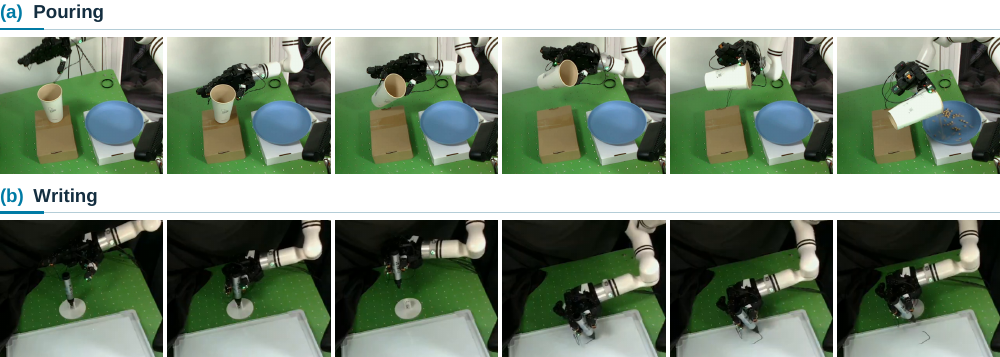}
  \caption[]{\textbf{Real-world execution with ImpTac-R feedback.}
  \textbf{(a)}~The hand lifts the cup and pours the beans into the dish.
  \textbf{(b)}~The hand grasps the marker, lifts it from the stand, and writes on the board. Each row follows one continuous execution.}
  \label{fig:tac2dex_physical}
\end{figure}

In the real world, we deploy the DiT-X policy and tactile controller on a five-finger Linker Hand equipped with ImpTac-R (Figure~\ref{fig:tac2dex_physical}).
In pouring, tactile feedback helps maintain a stable grasp on the paper cup as the load shifts.
In writing, the controller adjusts the wrist position along the board normal to regulate the force at the marker tip.

\FloatBarrier
\section{Limitations and Conclusion}\label{sec:conclusion}

Scaling contact-rich dexterous manipulation requires high-dimensional tactile sensing without compromising egocentric visual observation or human--robot hardware parity. In this report, we present \textbf{EgoTUI}, which addresses this challenge through four integrated components centered on \textbf{Imprint TUI}. First, at the hardware and physics layer (Section~\ref{sec:hardware}), \textbf{Imprint TUI} mounts identical ImpTac modules on human fingers (\textbf{ImpTac-H}) and robotic fingers (\textbf{ImpTac-R}) in a shared coordinate frame while leaving the palm and finger shafts uncovered. Deployed within \textbf{Imprint FeelHub} under hardware-triggered synchronization, Imprint TUI pairs 5-axis MPS calibration with FEM-based data augmentation to train a sensing model that maps raw tactile images to spatially resolved 3D displacement and contact force fields, along with resultant forces. Second, at the data layer (Section~\ref{sec:pipeline}), \textbf{Imprint Workbench} converts raw FeelHub recordings into validated, de-identified multimodal datasets with semantic captions and 3D spatial annotations---using stereo geometry and SLAM to recover world-coordinate 3D hand poses---while retaining continuous vision--tactile streams through occlusion without unverified pose estimates. Third, for bare-hand perception (Section~\ref{sec:tac2ego}), \textbf{Tac2Ego2Tac} uses the palm and finger shafts left exposed by Imprint TUI for localized Tac2Ego conversion and one-time encoder alignment, reducing PressureVision intensity MAE by $35.2\%$ without per-frame image editing. Fourth, for human-to-robot manipulation (Section~\ref{sec:hopt}), \textbf{Tac2Dex} takes advantage of ImpTac-H/R physical isomorphism for tactile-aware retargeting. Against five baselines, it achieves the lowest object pose tracking errors ($0.98\,\mathrm{mm}$ in translation and $0.82^\circ$ in rotation),
reduces $\mathrm{IVR}_{0.5}$ by a factor of $6.1$, increases $\mathrm{CSR}_{2}$ by a factor of $4.9$, and improves $\mathrm{FSI}$ by a factor of $11.7$. We also successfully deploy pouring and writing tasks in the real world, showing the effectiveness of the vision--tactile infrastructure EgoTUI and Tac2Dex framework.

\topic{Limitations and future work.}
Three main directions guide the ongoing development of EgoTUI:
\begin{enumerate}\setlength{\itemsep}{2pt}\setlength{\topsep}{2pt}
  \item \textit{Large-scale data collection and open-source release:} We plan to expand egocentric vision--tactile data collection with Imprint FeelHub and Imprint Workbench and release open-source multimodal datasets to the community, enabling systematic study of how high-dimensional, temporally stable tactile signals can advance egocentric video learning.
  \item \textit{Native EgoTUI pretraining models:} We plan to develop pretraining models natively designed for the ego+tac paradigm, integrating the high-dimensional tactile signals captured by EgoTUI into the egocentric data paradigm at multiple levels to enhance tactile understanding of hand--object contact relationships and improve performance on fine-grained manipulation tasks.
  \item \textit{Exploring the application potential of EgoTUI:} We further plan to explore a broad range of downstream applications enabled by EgoTUI, including Tac2Ego, Ego2Tac, tactile-informed human-to-robot retargeting, and their combination with Tac2Dex to enable retargeting directly from unlabeled human video.
\end{enumerate}

\FloatBarrier
\clearpage
\bibliographystyle{IEEEtranN}
\bibliography{references/references}

@IEEEtranBSTCTL{egotui:bibstyle,
  CTLuse_forced_etal = {yes},
  CTLmax_names_forced_etal = {6},
  CTLnames_show_etal = {3},
  CTLdash_repeated_names = {no}
}

@misc{imprintxFeelHub,
  author = {{ImprintX}},
  title = {{Imprint FeelHub Bimanual Data Collection}},
  url = {https://imprintx.com/en/products/imprint-egotac},
  note = {Product documentation, accessed December 4, 2026}
}

@misc{imprintxTUI,
  author = {{ImprintX}},
  title = {{Imprint TUI (Tactile Universal Interface)}},
  url = {https://imprintx.com/en/products/imprint-glove},
  note = {Product documentation, accessed December 4, 2026}
}

@inproceedings{openx2024embodiment,
  author = {{Open X-Embodiment Collaboration}},
  title = {{Open X-Embodiment: Robotic Learning Datasets and RT-X Models}},
  booktitle = {2024 IEEE International Conference on Robotics and Automation (ICRA)},
  pages = {6892--6903},
  year = {2024},
  eprint = {2310.08864},
  archiveprefix = {arXiv},
  doi = {10.1109/icra57147.2024.10611477},
  url = {https://doi.org/10.1109/icra57147.2024.10611477}
}

@inproceedings{khazatsky2024droid,
  author = {Khazatsky, Alexander and Pertsch, Karl and Nair, Suraj and Balakrishna, Ashwin and Dasari, Sudeep and Karamcheti, Siddharth and Nasiriany, Soroush and Srirama, Mohan and Chen, Lawrence and Ellis, Kirsty and Fagan, Peter and Hejna, Joey and Itkina, Masha and Lepert, Marion and Ma, Yecheng and Miller, Patrick and Wu, Jimmy and Belkhale, Suneel and Dass, Shivin and Ha, Huy and Jain, Arhan and Lee, Abraham and Lee, Youngwoon and Memmel, Marius and Park, Sungjae and Radosavovic, Ilija and Wang, Kaiyuan and Zhan, Albert and Black, Kevin and Chi, Cheng and Hatch, Kyle and Lin, Shan and Lu, Jingpei and Mercat, Jean and Rehman, Abdul and Sanketi, Pannag and Sharma, Archit and Simpson, Cody and Vuong, Quan and Walke, Homer and Wulfe, Blake and Xiao, Ted and Yang, Jonathan and Yavary, Arefeh and Zhao, Tony and Agia, Christopher and Baijal, Rohan and Castro, Mateo and Chen, Daphne and Chen, Qiuyu and Chung, Trinity and Drake, Jaimyn and Foster, Ethan and Gao, Jensen and Herrera, David and Heo, Minho and Hsu, Kyle and Hu, Jiaheng and Jackson, Donovon and Le, Charlotte and Li, Yunshuang and Lin, Roy and Ma, Zehan and Maddukuri, Abhiram and Mirchandani, Suvir and Morton, Daniel and Nguyen, Tony and O'Neill, Abigail and Scalise, Rosario and Seale, Derick and Son, Victor and Tian, Stephen and Tran, Emi and Wang, Andrew and Wu, Yilin and Xie, Annie and Yang, Jingyun and Yin, Patrick and Zhang, Yunchu and Bastani, Osbert and Berseth, Glen and Bohg, Jeannette and Goldberg, Ken and Gupta, Abhinav and Gupta, Abhishek and Jayaraman, Dinesh and Lim, Joseph and Malik, Jitendra and Martín-Martín, Roberto and Ramamoorthy, Subramanian and Sadigh, Dorsa and Song, Shuran and Wu, Jiajun and Yip, Michael and Zhu, Yuke and Kollar, Thomas and Levine, Sergey and Finn, Chelsea},
  title = {{DROID: A Large-Scale In-The-Wild Robot Manipulation Dataset}},
  booktitle = {Robotics: Science and Systems XX},
  year = {2024},
  eprint = {2403.12945},
  archiveprefix = {arXiv},
  doi = {10.15607/rss.2024.xx.120},
  url = {https://www.roboticsproceedings.org/rss20/p120.html}
}

@inproceedings{bu2025agibot,
  author = {Bu, Qingwen and Cai, Jisong and Chen, Li and Cui, Xiuqi and Ding, Yan and Feng, Siyuan and He, Xindong and Huang, Xu and others},
  title = {{AgiBot World Colosseo: A Large-Scale Manipulation Platform for Scalable and Intelligent Embodied Systems}},
  booktitle = {2025 IEEE/RSJ International Conference on Intelligent Robots and Systems (IROS)},
  pages = {3549--3556},
  year = {2025},
  eprint = {2503.06669},
  archiveprefix = {arXiv},
  doi = {10.1109/iros60139.2025.11247088},
  url = {https://doi.org/10.1109/iros60139.2025.11247088}
}

@inproceedings{grauman2022ego4d,
  author = {Grauman, Kristen and Westbury, Andrew and Byrne, Eugene and Chavis, Zachary and Furnari, Antonino and Girdhar, Rohit and Hamburger, Jackson and Jiang, Hao and Liu, Miao and Liu, Xingyu and Martin, Miguel and Nagarajan, Tushar and Radosavovic, Ilija and Ramakrishnan, Santhosh Kumar and Ryan, Fiona and Sharma, Jayant and Wray, Michael and Xu, Mengmeng and Xu, Eric Zhongcong and Zhao, Chen and Bansal, Siddhant and Batra, Dhruv and Cartillier, Vincent and Crane, Sean and Do, Tien and Doulaty, Morrie and Erapalli, Akshay and Feichtenhofer, Christoph and Fragomeni, Adriano and Fu, Qichen and Gebreselasie, Abrham and Gonz\'alez, Cristina and Hillis, James and Huang, Xuhua and Huang, Yifei and Jia, Wenqi and Khoo, Weslie and Kol\'a\v{r}, J\'achym and Kottur, Satwik and Kumar, Anurag and Landini, Federico and Li, Chao and Li, Yanghao and Li, Zhenqiang and Mangalam, Karttikeya and Modhugu, Raghava and Munro, Jonathan and Murrell, Tullie and Nishiyasu, Takumi and Price, Will and Ruiz, Paola and Ramazanova, Merey and Sari, Leda and Somasundaram, Kiran and Southerland, Audrey and Sugano, Yusuke and Tao, Ruijie and Vo, Minh and Wang, Yuchen and Wu, Xindi and Yagi, Takuma and Zhao, Ziwei and Zhu, Yunyi and Arbel\'aez, Pablo and Crandall, David and Damen, Dima and Farinella, Giovanni Maria and Fuegen, Christian and Ghanem, Bernard and Ithapu, Vamsi Krishna and Jawahar, C. V. and Joo, Hanbyul and Kitani, Kris and Li, Haizhou and Newcombe, Richard and Oliva, Aude and Park, Hyun Soo and Rehg, James M. and Sato, Yoichi and Shi, Jianbo and Shou, Mike Zheng and Torralba, Antonio and Torresani, Lorenzo and Yan, Mingfei and Malik, Jitendra},
  title = {{Ego4D: Around the World in 3,000 Hours of Egocentric Video}},
  booktitle = {Proceedings of the IEEE/CVF Conference on Computer Vision and Pattern Recognition (CVPR)},
  pages = {18995--19012},
  year = {2022},
  eprint = {2110.07058},
  archiveprefix = {arXiv},
  url = {https://openaccess.thecvf.com/content/CVPR2022/html/Grauman_Ego4D_Around_the_World_in_3000_Hours_of_Egocentric_Video_CVPR_2022_paper.html},
  month = {June}
}

@inproceedings{grauman2024egoexo4d,
  author = {Grauman, Kristen and Westbury, Andrew and Torresani, Lorenzo and Kitani, Kris and Malik, Jitendra and Afouras, Triantafyllos and Ashutosh, Kumar and Baiyya, Vijay and Bansal, Siddhant and Boote, Bikram and Byrne, Eugene and Chavis, Zach and Chen, Joya and Cheng, Feng and Chu, Fu-Jen and Crane, Sean and Dasgupta, Avijit and Dong, Jing and Escobar, Maria and Forigua, Cristhian and Gebreselasie, Abrham and Haresh, Sanjay and Huang, Jing and Islam, Md Mohaiminul and Jain, Suyog and Khirodkar, Rawal and Kukreja, Devansh and Liang, Kevin J and Liu, Jia-Wei and Majumder, Sagnik and Mao, Yongsen and Martin, Miguel and Mavroudi, Effrosyni and Nagarajan, Tushar and Ragusa, Francesco and Ramakrishnan, Santhosh Kumar and Seminara, Luigi and Somayazulu, Arjun and Song, Yale and Su, Shan and Xue, Zihui and Zhang, Edward and Zhang, Jinxu and Castillo, Angela and Chen, Changan and Fu, Xinzhu and Furuta, Ryosuke and Gonzalez, Cristina and Gupta, Prince and Hu, Jiabo and Huang, Yifei and Huang, Yiming and Khoo, Weslie and Kumar, Anush and Kuo, Robert and Lakhavani, Sach and Liu, Miao and Luo, Mi and Luo, Zhengyi and Meredith, Brighid and Miller, Austin and Oguntola, Oluwatumininu and Pan, Xiaqing and Peng, Penny and Pramanick, Shraman and Ramazanova, Merey and Ryan, Fiona and Shan, Wei and Somasundaram, Kiran and Song, Chenan and Southerland, Audrey and Tateno, Masatoshi and Wang, Huiyu and Wang, Yuchen and Yagi, Takuma and Yan, Mingfei and Yang, Xitong and Yu, Zecheng and Zha, Shengxin Cindy and Zhao, Chen and Zhao, Ziwei and Zhu, Zhifan and Zhuo, Jeff and Arbelaez, Pablo and Bertasius, Gedas and Damen, Dima and Engel, Jakob and Farinella, Giovanni Maria and Furnari, Antonino and Ghanem, Bernard and Hoffman, Judy and Jawahar, C.V. and Newcombe, Richard and Park, Hyun Soo and Rehg, James M. and Sato, Yoichi and Savva, Manolis and Shi, Jianbo and Shou, Mike Zheng and Wray, Michael},
  title = {{Ego-Exo4D: Understanding Skilled Human Activity from First- and Third-Person Perspectives}},
  booktitle = {Proceedings of the IEEE/CVF Conference on Computer Vision and Pattern Recognition (CVPR)},
  pages = {19383--19400},
  year = {2024},
  eprint = {2311.18259},
  archiveprefix = {arXiv},
  url = {https://openaccess.thecvf.com/content/CVPR2024/html/Grauman_Ego-Exo4D_Understanding_Skilled_Human_Activity_from_First-_and_Third-Person_Perspectives_CVPR_2024_paper.html},
  month = {June}
}

@inproceedings{hoque2026egodex,
  author = {Ryan Hoque and Peide Huang and David J. Yoon and Mouli Sivapurapu and Jian Zhang},
  title = {{EgoDex: Learning Dexterous Manipulation from Large-Scale Egocentric Video}},
  booktitle = {International Conference on Learning Representations (ICLR)},
  year = {2026},
  eprint = {2505.11709},
  archiveprefix = {arXiv},
  primaryclass = {cs.CV},
  url = {https://proceedings.iclr.cc/paper_files/paper/2026/hash/07fcc6e2b89439d3ee5ab60939aaa6a0-Abstract-Conference.html}
}

@misc{dyna2026dyna2,
  author = {{Dyna Robotics}},
  title = {{Dyna-2: A 1-Million-Hour Scaling Law for World-Action Models}},
  year = {2026},
  howpublished = {Research report},
  url = {https://www.dyna.co/dyna-2},
  month = {August}
}

@article{yuan2017gelsight,
  author = {Yuan, Wenzhen and Dong, Siyuan and Adelson, Edward},
  title = {{GelSight: High-Resolution Robot Tactile Sensors for Estimating Geometry and Force}},
  journal = {Sensors},
  volume = {17},
  number = {12},
  pages = {2762},
  year = {2017},
  doi = {10.3390/s17122762},
  url = {https://doi.org/10.3390/s17122762}
}

@article{lambeta2020digit,
  author = {Lambeta, Mike and Chou, Po-Wei and Tian, Stephen and Yang, Brian and Maloon, Benjamin and Most, Victoria Rose and Stroud, Dave and Santos, Raymond and Byagowi, Ahmad and Kammerer, Gregg and Jayaraman, Dinesh and Calandra, Roberto},
  title = {{DIGIT: A Novel Design for a Low-Cost Compact High-Resolution Tactile Sensor With Application to In-Hand Manipulation}},
  journal = {IEEE Robotics and Automation Letters},
  volume = {5},
  number = {3},
  pages = {3838--3845},
  year = {2020},
  doi = {10.1109/LRA.2020.2977257},
  url = {https://doi.org/10.1109/LRA.2020.2977257}
}

@inproceedings{chi2024umi,
  author = {Chi, Cheng and Xu, Zhenjia and Pan, Chuer and Cousineau, Eric and Burchfiel, Benjamin and Feng, Siyuan and Tedrake, Russ and Song, Shuran},
  title = {{Universal Manipulation Interface: In-The-Wild Robot Teaching Without In-The-Wild Robots}},
  booktitle = {Robotics: Science and Systems XX},
  year = {2024},
  doi = {10.15607/RSS.2024.XX.045},
  url = {https://doi.org/10.15607/RSS.2024.XX.045}
}

@article{liu2025vitamin,
  author = {Fangchen Liu and Chuanyu Li and Yihua Qin and Jing Xu and Pieter Abbeel and Rui Chen},
  title = {{ViTaMIn: Learning Contact-Rich Tasks Through Robot-Free Visuo-Tactile Manipulation Interface}},
  journal = {arXiv preprint arXiv:2504.06156},
  year = {2025},
  eprint = {2504.06156},
  url = {https://arxiv.org/abs/2504.06156}
}

@inproceedings{wu2025freetacman,
  author = {Wu, Longyan and Yu, Checheng and Ren, Jieji and Chen, Li and Jiang, Yufei and Huang, Ran and Gu, Guoying and Li, Hongyang},
  title = {{FreeTacMan: Robot-free Visuo-Tactile Data Collection System for Contact-rich Manipulation}},
  booktitle = {2026 IEEE International Conference on Robotics and Automation (ICRA)},
  pages = {5367--5374},
  year = {2026},
  doi = {10.1109/ICRA57385.2026.11696142},
  url = {https://doi.org/10.1109/ICRA57385.2026.11696142}
}

@inproceedings{zhu2025touchwild,
  author = {Zhu, Xinyue and Huang, Binghao and Li, Yunzhu},
  title = {{Touch in the Wild: Learning Fine-Grained Manipulation with a Portable Visuo-Tactile Gripper}},
  booktitle = {Advances in Neural Information Processing Systems 38},
  pages = {170711--170740},
  year = {2025},
  doi = {10.52202/085713-5143},
  url = {https://doi.org/10.52202/085713-5143}
}

@inproceedings{wang2024dexcap,
  author = {Wang, Chen and Shi, Haochen and Wang, Weizhuo and Zhang, Ruohan and Fei-Fei, Li and Liu, Karen},
  title = {{DexCap: Scalable and Portable Mocap Data Collection System for Dexterous Manipulation}},
  booktitle = {Robotics: Science and Systems XX},
  year = {2024},
  doi = {10.15607/RSS.2024.XX.043},
  url = {https://doi.org/10.15607/RSS.2024.XX.043}
}

@inproceedings{xu2025dexumi,
  author = {Xu, Mengda and Zhang, Han and Hou, Yifan and Xu, Zhenjia and Fan, Linxi and Veloso, Manuela and Song, Shuran},
  title = {{DexUMI: Using Human Hand as the Universal Manipulation Interface for Dexterous Manipulation}},
  booktitle = {Proceedings of The 9th Conference on Robot Learning},
  publisher = {PMLR},
  series = {Proceedings of Machine Learning Research},
  volume = {305},
  pages = {437--459},
  year = {2025},
  url = {https://proceedings.mlr.press/v305/xu25b.html}
}

@article{song2025opentouch,
  author = {Yuxin Ray Song and Jinzhou Li and Rao Fu and Devin Murphy and Kaichen Zhou and Rishi Shiv and Yaqi Li and Haoyu Xiong and Crystal Elaine Owens and Yilun Du and Yiyue Luo and Xianyi Cheng and Antonio Torralba and Wojciech Matusik and Paul Pu Liang},
  title = {{OPENTOUCH: Bringing Full-Hand Touch to Real-World Interaction}},
  journal = {arXiv preprint arXiv:2512.16842},
  year = {2025},
  eprint = {2512.16842},
  archiveprefix = {arXiv},
  primaryclass = {cs.CV},
  doi = {10.48550/arXiv.2512.16842},
  url = {https://arxiv.org/abs/2512.16842}
}

@article{li2026touchscale,
  author = {Dayou Li and Hao Wang and Qianqian Yang and Zihao Zhu and Haoquan Fang and Ziyao Zeng and Yan Han and Zihan Wang and Yan Wang and Baoru Huang and Dilin Wang and Kenji Shimada and Yiyue Luo and Manling Li and Teresa Lv and Mustafa Mukadam and Rakesh Ranjan and Ruohan Zhang and Qi He and Changliu Liu and Xu Chen and Marco Pavone and Bangya Liu and Jiachen Li and Masayoshi Tomizuka and Zhiwen Fan},
  title = {{TouchScale: 500 Hours of Human Vision and Touch for Visual-Tactile Learning}},
  journal = {arXiv preprint arXiv:2610.10288},
  year = {2026},
  eprint = {2610.10288},
  archiveprefix = {arXiv},
  primaryclass = {cs.CV},
  doi = {10.48550/arXiv.2610.10288},
  url = {https://arxiv.org/abs/2610.10288}
}

@article{han2026lingbottouch,
  author = {Bing Han and Yichuan Peng and Haoyu Dong and Yuanmeng Hu and Yongyi Jia and Fangjing Wang and Kecheng Zheng and Yiming Zhang and Yanhong Zeng and Xiaoqing Zhang and Chen Song and Rundong Zou and Anqi Dong and Yuan Guan and Ka Leong Cheng and Xing Zhu and Yujun Shen and Nan Xue and Wei Ning},
  title = {{Learning Heterogeneous Tactile Representation for General Dexterous Manipulation}},
  journal = {arXiv preprint arXiv:2611.12806},
  year = {2026},
  eprint = {2611.12806},
  archiveprefix = {arXiv},
  primaryclass = {cs.RO},
  url = {https://arxiv.org/abs/2611.12806}
}

@article{li2020ipc,
  author = {Li, Minchen and Ferguson, Zachary and Schneider, Teseo and Langlois, Timothy and Zorin, Denis and Panozzo, Daniele and Jiang, Chenfanfu and Kaufman, Danny M.},
  title = {{Incremental Potential Contact: Intersection- and Inversion-Free, Large-Deformation Dynamics}},
  journal = {ACM Transactions on Graphics},
  volume = {39},
  number = {4},
  year = {2020},
  doi = {10.1145/3386569.3392425},
  url = {https://doi.org/10.1145/3386569.3392425}
}

@misc{huangLibuipc,
  author = {Kemeng Huang and Xinyu Lu and Zhaofeng Luo and Bowen Ren and Juntian Zheng and Yongli Wu and Huancheng Lin and Floyd M. Chitalu and Minchen Li and Taku Komura},
  title = {{libuipc: library of unified incremental potential contact}},
  url = {https://spirimirror.github.io/libuipc-web/},
  note = {Software and project documentation, accessed December 4, 2026}
}

@article{campos2021orbslam3,
  author = {Carlos Campos and Richard Elvira and Gómez Rodríguez, Juan J. and José M. M. Montiel and Juan D. Tardós},
  title = {{ORB-SLAM3: An Accurate Open-Source Library for Visual, Visual--Inertial, and Multimap SLAM}},
  journal = {IEEE Transactions on Robotics},
  volume = {37},
  number = {6},
  pages = {1874--1890},
  year = {2021},
  eprint = {2007.11898},
  archiveprefix = {arXiv},
  doi = {10.1109/tro.2021.3075644},
  url = {https://doi.org/10.1109/TRO.2021.3075644}
}

@inproceedings{zhang2020mediapipe,
  author = {Fan Zhang and Valentin Bazarevsky and Andrey Vakunov and Andrei Tkachenka and George Sung and Chuo-Ling Chang and Matthias Grundmann},
  title = {{MediaPipe Hands: On-device Real-time Hand Tracking}},
  booktitle = {CVPR Workshop on Computer Vision for Augmented and Virtual Reality (CV4ARVR)},
  year = {2020},
  eprint = {2006.10214},
  archiveprefix = {arXiv},
  primaryclass = {cs.CV},
  url = {https://arxiv.org/abs/2006.10214}
}

@article{liu2026aceegohand,
  author = {Yufei Liu and Xixi Wang and Hao Li and Ganlong Zhao and Kaitong Cai and Chengkai Jin and Chunxiao Liu and Jianbo Liu and Siyuan Huang and Xingang Pan and Hongsheng Li},
  title = {{ACE-Ego-Hand: Repurposing Video Diffusion Models for Occlusion-Robust Egocentric 3D Hand Motion Recovery}},
  journal = {arXiv preprint arXiv:2608.20308},
  year = {2026},
  eprint = {2608.20308},
  archiveprefix = {arXiv},
  primaryclass = {cs.CV},
  url = {https://arxiv.org/abs/2608.20308}
}

@misc{wu2025qwenimage,
  author = {Chenfei Wu and Jiahao Li and Jingren Zhou and Junyang Lin and Kaiyuan Gao and Kun Yan and Sheng-ming Yin and Shuai Bai and Xiao Xu and Yilei Chen and Yuxiang Chen and Zecheng Tang and Zekai Zhang and Zhengyi Wang and An Yang and Bowen Yu and Chen Cheng and Dayiheng Liu and Deqing Li and Hang Zhang and Hao Meng and Hu Wei and Jingyuan Ni and Kai Chen and Kuan Cao and Liang Peng and Lin Qu and Minggang Wu and Peng Wang and Shuting Yu and Tingkun Wen and Wensen Feng and Xiaoxiao Xu and Yi Wang and Yichang Zhang and Yongqiang Zhu and Yujia Wu and Yuxuan Cai and Zenan Liu},
  title = {{Qwen-Image Technical Report}},
  year = {2025},
  howpublished = {arXiv:2508.02324},
  eprint = {2508.02324},
  archiveprefix = {arXiv},
  doi = {10.48550/arXiv.2508.02324},
  url = {https://arxiv.org/abs/2508.02324}
}

@misc{simeoni2025dinov3,
  author = {Oriane Siméoni and Huy V. Vo and Maximilian Seitzer and Federico Baldassarre and Maxime Oquab and Cijo Jose and Vasil Khalidov and Marc Szafraniec and Seungeun Yi and Michaël Ramamonjisoa and Francisco Massa and Daniel Haziza and Luca Wehrstedt and Jianyuan Wang and Timothée Darcet and Théo Moutakanni and Leonel Sentana and Claire Roberts and Andrea Vedaldi and Jamie Tolan and John Brandt and Camille Couprie and Julien Mairal and Hervé Jégou and Patrick Labatut and Piotr Bojanowski},
  title = {{DINOv3}},
  year = {2025},
  howpublished = {arXiv:2508.10104},
  eprint = {2508.10104},
  archiveprefix = {arXiv},
  doi = {10.48550/arXiv.2508.10104},
  url = {https://arxiv.org/abs/2508.10104}
}

@inproceedings{hu2022lora,
  author = {Edward J. Hu and Yelong Shen and Phillip Wallis and Zeyuan Allen-Zhu and Yuanzhi Li and Shean Wang and Lu Wang and Weizhu Chen},
  title = {{LoRA: Low-Rank Adaptation of Large Language Models}},
  booktitle = {International Conference on Learning Representations (ICLR)},
  year = {2022},
  eprint = {2106.09685},
  archiveprefix = {arXiv},
  url = {https://openreview.net/forum?id=nZeVKeeFYf9}
}

@inproceedings{grady2022pressurevision,
  author = {Patrick Grady and Chengcheng Tang and Samarth Brahmbhatt and Christopher D. Twigg and Chengde Wan and James Hays and Charles C. Kemp},
  title = {{PressureVision: Estimating Hand Pressure from a Single RGB Image}},
  booktitle = {European Conference on Computer Vision (ECCV)},
  pages = {328--345},
  year = {2022},
  eprint = {2203.10385},
  archiveprefix = {arXiv},
  doi = {10.1007/978-3-031-20068-7_19},
  url = {https://doi.org/10.1007/978-3-031-20068-7_19}
}

@inproceedings{zhang2026egotac,
  author = {Wenkang Zhang and Chengbo Yuan and Zicheng Zhang and Zhengxue Cheng and Yang Gao},
  title = {{EgoTac: In-the-wild Tactile Prediction from Egocentric Vision}},
  booktitle = {Advances in Neural Information Processing Systems (NeurIPS)},
  year = {2026},
  eprint = {2608.15060},
  archiveprefix = {arXiv},
  url = {https://arxiv.org/abs/2608.15060}
}

@inproceedings{jeon2026hope,
  author = {Subin Jeon and Byungjun Kim and Hanbyul Joo},
  title = {{HOPE: Hand-Object Pressure Estimation from Monocular Videos}},
  booktitle = {Advances in Neural Information Processing Systems (NeurIPS)},
  year = {2026},
  eprint = {2608.06192},
  archiveprefix = {arXiv},
  url = {https://arxiv.org/abs/2608.06192}
}

@misc{feng2026regrind,
  author = {Yunhai Feng and Natalie Leung and Jiaxuan Wang and Lujie Yang and Haozhi Qi and Preston Culbertson},
  title = {{A Minimalist Retargeting-Guided Reinforcement Learning Recipe for Dexterous Manipulation}},
  year = {2026},
  howpublished = {arXiv:2607.11874},
  eprint = {2607.11874},
  archiveprefix = {arXiv},
  doi = {10.48550/arXiv.2607.11874},
  url = {https://arxiv.org/abs/2607.11874}
}

@inproceedings{potamias2025wilor,
  author = {Rolandos Alexandros Potamias and Jinglei Zhang and Jiankang Deng and Stefanos Zafeiriou},
  title = {{WiLoR}: End-to-End {3D} Hand Localization and Reconstruction in-the-Wild},
  booktitle = {Proceedings of the IEEE/CVF Conference on Computer Vision and Pattern Recognition},
  pages = {12242--12254},
  year = {2025},
  eprint = {2409.12259},
  archiveprefix = {arXiv},
  doi = {10.1109/CVPR52734.2025.01143},
  url = {https://openaccess.thecvf.com/content/CVPR2025/html/Potamias_WiLoR_End-to-end_3D_Hand_Localization_and_Reconstruction_in-the-wild_CVPR_2025_paper.html}
}

@article{romero2017mano,
  author = {Javier Romero and Dimitrios Tzionas and Michael J. Black},
  title = {Embodied Hands: Modeling and Capturing Hands and Bodies Together},
  journal = {ACM Transactions on Graphics},
  volume = {36},
  number = {6},
  pages = {245:1--245:17},
  year = {2017},
  doi = {10.1145/3130800.3130883},
  url = {https://doi.org/10.1145/3130800.3130883},
  articleno = {245}
}

@article{hirschmuller2008sgm,
  author = {Heiko Hirschm{\"u}ller},
  title = {Stereo Processing by Semiglobal Matching and Mutual Information},
  journal = {IEEE Transactions on Pattern Analysis and Machine Intelligence},
  volume = {30},
  number = {2},
  pages = {328--341},
  year = {2008},
  doi = {10.1109/TPAMI.2007.1166},
  url = {https://doi.org/10.1109/TPAMI.2007.1166}
}

@misc{cao2026fah,
  author = {Jinkun Cao},
  title = {{Fast and Accurate Hand Estimation in Pixels, Interaction and World Space}},
  year = {2026},
  howpublished = {arXiv:2611.07711},
  eprint = {2611.07711},
  archiveprefix = {arXiv},
  doi = {10.48550/arXiv.2611.07711},
  url = {https://arxiv.org/abs/2611.07711}
}

@inproceedings{banerjee2025hot3d,
  author = {Prithviraj Banerjee and Sindi Shkodrani and Pierre Moulon and Shreyas Hampali and Shangchen Han and Fan Zhang and Linguang Zhang and Jade Fountain and Edward Miller and Selen Basol and Richard Newcombe and Robert Wang and Jakob Julian Engel and Tomas Hodan},
  title = {{HOT3D: Hand and Object Tracking in 3D from Egocentric Multi-View Videos}},
  booktitle = {Proceedings of the IEEE/CVF Conference on Computer Vision and Pattern Recognition (CVPR)},
  pages = {7061--7071},
  year = {2025},
  doi = {10.1109/CVPR52734.2025.00662},
  url = {https://openaccess.thecvf.com/content/CVPR2025/html/Banerjee_HOT3D_Hand_and_Object_Tracking_in_3D_from_Egocentric_Multi-View_CVPR_2025_paper.html}
}

@inproceedings{fan2023arctic,
  author = {Zicong Fan and Omid Taheri and Dimitrios Tzionas and Muhammed Kocabas and Manuel Kaufmann and Michael J. Black and Otmar Hilliges},
  title = {{ARCTIC: A Dataset for Dexterous Bimanual Hand-Object Manipulation}},
  booktitle = {Proceedings of the IEEE/CVF Conference on Computer Vision and Pattern Recognition (CVPR)},
  pages = {12943--12954},
  year = {2023},
  doi = {10.1109/CVPR52729.2023.01244},
  url = {https://doi.org/10.1109/CVPR52729.2023.01244}
}

@inproceedings{zhang2026glove2hand,
  author = {Xinyu Zhang and Ziyi Kou and Chuan Qin and Mia Huang and Ergys Ristani and Ankit Kumar and Lele Chen and Kun He and Abdeslam Boularias and Li Guan},
  title = {{Glove2Hand: Synthesizing Natural Hand-Object Interaction from Multi-Modal Sensing Gloves}},
  booktitle = {Proceedings of the IEEE/CVF Conference on Computer Vision and Pattern Recognition (CVPR)},
  year = {2026},
  eprint = {2603.20850},
  archiveprefix = {arXiv},
  url = {https://mlzxy.github.io/glove2hand/}
}

@misc{zhou2026touchsight,
  author = {Danyan Zhou and Jinxuan Lu and Jiawei Lin and Tianxing Chen and Chuqiao Lyu and Wenbo Ding},
  title = {{TouchSight: Bare-Handed Tactile Prediction from Egocentric Video via Generative Visual Augmentation}},
  year = {2026},
  howpublished = {arXiv:2609.20414},
  eprint = {2609.20414},
  archiveprefix = {arXiv},
  doi = {10.48550/arXiv.2609.20414},
  url = {https://arxiv.org/abs/2609.20414}
}

@inproceedings{lipman2023flowmatching,
  author = {Yaron Lipman and Ricky T. Q. Chen and Heli Ben-Hamu and Maximilian Nickel and Matt Le},
  title = {{Flow Matching for Generative Modeling}},
  booktitle = {International Conference on Learning Representations (ICLR)},
  year = {2023},
  eprint = {2210.02747},
  archiveprefix = {arXiv},
  url = {https://openreview.net/forum?id=PqvMRDCJT9t}
}

@article{jocher2026yolo26,
  author = {Glenn Jocher and Jing Qiu and Mengyu Liu and Shuai Lyu and Fatih Cagatay Akyon and Muhammet Esat Kalfaoglu},
  title = {{Ultralytics YOLO26}: Unified Real-Time End-to-End Vision Models},
  journal = {arXiv preprint arXiv:2606.03748},
  year = {2026},
  eprint = {2606.03748},
  archiveprefix = {arXiv},
  url = {https://arxiv.org/abs/2606.03748}
}

@article{wang2026vidihand2,
  author = {Yuxi Wang and Yufei Liu and Chengkai Jin and Qingyue Chen and Wenqi Ouyang and Tianyi Wei and Kerui Ren and Siyuan Huang and Zhiqi Shen and Hongsheng Li and Xingang Pan},
  title = {{ViDiHand2}: Unifying Video Diffusion Priors and Hand Geometry for {3D} Hand Motion Reconstruction in the Wild},
  journal = {arXiv preprint arXiv:2611.30597},
  year = {2026},
  eprint = {2611.30597},
  archiveprefix = {arXiv},
  url = {https://arxiv.org/abs/2611.30597}
}

@inproceedings{sumikura2019openvslam,
  author = {Shinya Sumikura and Mikiya Shibuya and Ken Sakurada},
  title = {{OpenVSLAM}: A Versatile Visual {SLAM} Framework},
  booktitle = {Proceedings of the 27th ACM International Conference on Multimedia},
  pages = {2292--2295},
  year = {2019},
  doi = {10.1145/3343031.3350539},
  url = {https://doi.org/10.1145/3343031.3350539}
}

@inproceedings{lucas1981lk,
  author = {Bruce D. Lucas and Takeo Kanade},
  title = {An Iterative Image Registration Technique with an Application to Stereo Vision},
  booktitle = {Proceedings of the Seventh International Joint Conference on Artificial Intelligence},
  pages = {674--678},
  year = {1981},
  url = {https://ijcai.org/proceedings/1981/127}
}

@inproceedings{wen2024foundationpose,
  author = {Bowen Wen and Wei Yang and Jan Kautz and Stan Birchfield},
  title = {{FoundationPose: Unified 6D Pose Estimation and Tracking of Novel Objects}},
  booktitle = {Proceedings of the IEEE/CVF Conference on Computer Vision and Pattern Recognition (CVPR)},
  pages = {17868--17879},
  year = {2024},
  eprint = {2312.08344},
  archiveprefix = {arXiv},
  doi = {10.1109/CVPR52733.2024.01692},
  url = {https://doi.org/10.1109/CVPR52733.2024.01692}
}

@misc{wu2026toporetarget,
  author = {Jielin Wu and Shenzhe Yao and Guanqi He and Xiaohan Liu and Zhaoqing Zeng and Xiangrui Jiang and Han Yang and Wentao Zhang and Hang Zhao},
  title = {{TopoRetarget: Interaction-Preserving Retargeting for Dexterous Manipulation}},
  year = {2026},
  howpublished = {arXiv:2606.16272},
  eprint = {2606.16272},
  archiveprefix = {arXiv},
  doi = {10.48550/arXiv.2606.16272},
  url = {https://arxiv.org/abs/2606.16272}
}

@inproceedings{qi2017pointnet,
  author = {Charles R. Qi and Hao Su and Kaichun Mo and Leonidas J. Guibas},
  title = {{PointNet: Deep Learning on Point Sets for 3D Classification and Segmentation}},
  booktitle = {IEEE Conference on Computer Vision and Pattern Recognition (CVPR)},
  pages = {77--85},
  year = {2017},
  eprint = {1612.00593},
  archiveprefix = {arXiv},
  doi = {10.1109/CVPR.2017.16},
  url = {https://stanford.edu/~rqi/pointnet/}
}

@inproceedings{yan2025maniflow,
  author = {Ge Yan and Jiyue Zhu and Yuquan Deng and Shiqi Yang and Ri-Zhao Qiu and Xuxin Cheng and Marius Memmel and Ranjay Krishna and Ankit Goyal and Xiaolong Wang and Dieter Fox},
  title = {{ManiFlow: A General Robot Manipulation Policy via Consistency Flow Training}},
  booktitle = {Proceedings of the 9th Conference on Robot Learning (CoRL)},
  series = {Proceedings of Machine Learning Research},
  volume = {305},
  pages = {2268--2293},
  year = {2025},
  eprint = {2509.01819},
  archiveprefix = {arXiv},
  url = {https://proceedings.mlr.press/v305/yan25a.html}
}

@misc{yu2026dexengine,
  author = {Wongyun Yu and Honggeun Kim and Donguk Lee and Minchan Kim and Kyoung Whan Choe and Minsu Cho},
  title = {{DexEngine: Scaling Human Demonstrations into Physically Executable Whole-Robot Data}},
  year = {2026},
  howpublished = {arXiv:2611.33579},
  eprint = {2611.33579},
  archiveprefix = {arXiv},
  doi = {10.48550/arXiv.2611.33579},
  url = {https://arxiv.org/abs/2611.33579}
}

@inproceedings{qin2023anyteleop,
  author = {Yuzhe Qin and Wei Yang and Binghao Huang and Van Wyk, Karl and Hao Su and Xiaolong Wang and Yu-Wei Chao and Dieter Fox},
  title = {{AnyTeleop: A General Vision-Based Dexterous Robot Arm-Hand Teleoperation System}},
  booktitle = {Robotics: Science and Systems XIX},
  year = {2023},
  eprint = {2307.04577},
  archiveprefix = {arXiv},
  doi = {10.15607/RSS.2023.XIX.015},
  url = {https://roboticsproceedings.org/rss19/p015.html}
}

@article{parasuraman2000levels,
  author = {Parasuraman, Raja and Sheridan, Thomas B. and Wickens, Christopher D.},
  title = {{A Model for Types and Levels of Human Interaction with Automation}},
  journal = {IEEE Transactions on Systems, Man, and Cybernetics - Part A: Systems and Humans},
  volume = {30},
  number = {3},
  pages = {286--297},
  year = {2000},
  doi = {10.1109/3468.844354},
  url = {https://doi.org/10.1109/3468.844354}
}

@article{beer2014lora,
  author = {Beer, Jenay M. and Fisk, Arthur D. and Rogers, Wendy A.},
  title = {{Toward a Framework for Levels of Robot Autonomy in Human-Robot Interaction}},
  journal = {Journal of Human-Robot Interaction},
  volume = {3},
  number = {2},
  pages = {74--99},
  year = {2014},
  doi = {10.5898/JHRI.3.2.Beer},
  url = {https://doi.org/10.5898/JHRI.3.2.Beer}
}

@article{yang2017loa,
  author = {Yang, Guang-Zhong and Cambias, James and Cleary, Kevin and Daimler, Eric and Drake, James and Dupont, Pierre E. and Hata, Nobuhiko and Kazanzides, Peter and Martel, Sylvain and Patel, Rajni V. and Santos, Veronica J. and Taylor, Russell H.},
  title = {{Medical Robotics---Regulatory, Ethical, and Legal Considerations for Increasing Levels of Autonomy}},
  journal = {Science Robotics},
  volume = {2},
  number = {4},
  pages = {eaam8638},
  year = {2017},
  doi = {10.1126/scirobotics.aam8638},
  url = {https://doi.org/10.1126/scirobotics.aam8638}
}

@techreport{sae2021j3016,
  author = {{SAE International}},
  title = {{Taxonomy and Definitions for Terms Related to Driving Automation Systems for On-Road Motor Vehicles (J3016\_202104)}},
  institution = {SAE International},
  year = {2021}
}

@article{johansson2009coding,
  author = {Johansson, Roland S. and Flanagan, J. Randall},
  title = {{Coding and Use of Tactile Signals from the Fingertips in Object Manipulation Tasks}},
  journal = {Nature Reviews Neuroscience},
  volume = {10},
  number = {5},
  pages = {345--359},
  year = {2009},
  doi = {10.1038/nrn2621},
  url = {https://doi.org/10.1038/nrn2621}
}

@article{dahiya2010tactile,
  author = {Dahiya, Ravinder S. and Metta, Giorgio and Valle, Maurizio and Sandini, Giulio},
  title = {{Tactile Sensing---From Humans to Humanoids}},
  journal = {IEEE Transactions on Robotics},
  volume = {26},
  number = {1},
  pages = {1--20},
  year = {2010},
  doi = {10.1109/TRO.2009.2033627},
  url = {https://doi.org/10.1109/TRO.2009.2033627}
}

@article{billard2019trends,
  author = {Billard, Aude and Kragic, Danica},
  title = {{Trends and Challenges in Robot Manipulation}},
  journal = {Science},
  volume = {364},
  number = {6446},
  pages = {eaat8414},
  year = {2019},
  doi = {10.1126/science.aat8414},
  url = {https://doi.org/10.1126/science.aat8414}
}

@article{pan2012programming,
  author = {Pan, Zengxi and Polden, Joseph and Larkin, Nathan and Van Duin, Stephen and Norrish, John},
  title = {{Recent Progress on Programming Methods for Industrial Robots}},
  journal = {Robotics and Computer-Integrated Manufacturing},
  volume = {28},
  number = {2},
  pages = {87--94},
  year = {2012},
  doi = {10.1016/j.rcim.2011.08.004},
  url = {https://doi.org/10.1016/j.rcim.2011.08.004}
}

@article{pedersen2016skills,
  author = {Pedersen, Mikkel Rath and Nalpantidis, Lazaros and Andersen, Rasmus Skovgaard and Schou, Casper and B{\o}gh, Simon and Kr{\"u}ger, Volker and Madsen, Ole},
  title = {{Robot Skills for Manufacturing: From Concept to Industrial Deployment}},
  journal = {Robotics and Computer-Integrated Manufacturing},
  volume = {37},
  pages = {282--291},
  year = {2016},
  doi = {10.1016/j.rcim.2015.04.002},
  url = {https://doi.org/10.1016/j.rcim.2015.04.002}
}

@article{villani2018hrc,
  author = {Villani, Valeria and Pini, Fabio and Leali, Francesco and Secchi, Cristian},
  title = {{Survey on Human--Robot Collaboration in Industrial Settings: Safety, Intuitive Interfaces and Applications}},
  journal = {Mechatronics},
  volume = {55},
  pages = {248--266},
  year = {2018},
  doi = {10.1016/j.mechatronics.2018.02.009},
  url = {https://doi.org/10.1016/j.mechatronics.2018.02.009}
}

@article{ravichandar2020lfd,
  author = {Ravichandar, Harish and Polydoros, Athanasios S. and Chernova, Sonia and Billard, Aude},
  title = {{Recent Advances in Robot Learning from Demonstration}},
  journal = {Annual Review of Control, Robotics, and Autonomous Systems},
  volume = {3},
  number = {1},
  pages = {297--330},
  year = {2020},
  doi = {10.1146/annurev-control-100819-063206},
  url = {https://doi.org/10.1146/annurev-control-100819-063206}
}

@article{mason2018toward,
  author = {Mason, Matthew T.},
  title = {{Toward Robotic Manipulation}},
  journal = {Annual Review of Control, Robotics, and Autonomous Systems},
  volume = {1},
  number = {1},
  pages = {1--28},
  year = {2018},
  doi = {10.1146/annurev-control-060117-104848},
  url = {https://doi.org/10.1146/annurev-control-060117-104848}
}

@article{cui2021toward,
  author = {Cui, Jinda and Trinkle, Jeff},
  title = {{Toward Next-Generation Learned Robot Manipulation}},
  journal = {Science Robotics},
  volume = {6},
  number = {54},
  pages = {eabd9461},
  year = {2021},
  doi = {10.1126/scirobotics.abd9461},
  url = {https://doi.org/10.1126/scirobotics.abd9461}
}

@article{kroemer2021review,
  author = {Kroemer, Oliver and Niekum, Scott and Konidaris, George},
  title = {{A Review of Robot Learning for Manipulation: Challenges, Representations, and Algorithms}},
  journal = {Journal of Machine Learning Research},
  volume = {22},
  number = {30},
  pages = {1--82},
  year = {2021}
}

@article{suresh2024neuralfeels,
  author = {Suresh, Sudharshan and Qi, Haozhi and Wu, Tingfan and Fan, Taosha and Pineda, Luis and Lambeta, Mike and Malik, Jitendra and Kalakrishnan, Mrinal and Calandra, Roberto and Kaess, Michael and Ortiz, Joseph and Mukadam, Mustafa},
  title = {{NeuralFeels with Neural Fields: Visuotactile Perception for In-Hand Manipulation}},
  journal = {Science Robotics},
  volume = {9},
  number = {96},
  pages = {eadl0628},
  year = {2024},
  doi = {10.1126/scirobotics.adl0628},
  url = {https://doi.org/10.1126/scirobotics.adl0628}
}

@article{zhao2025ftac,
  author = {Zhao, Zihang and Li, Wanlin and Li, Yuyang and Liu, Tengyu and Li, Boren and Wang, Meng and Du, Kai and Liu, Hangxin and Zhu, Yixin and Wang, Qining and Althoefer, Kaspar and Zhu, Song-Chun},
  title = {{Embedding High-Resolution Touch Across Robotic Hands Enables Adaptive Human-Like Grasping}},
  journal = {Nature Machine Intelligence},
  year = {2025},
  doi = {10.1038/s42256-025-01053-3},
  url = {https://doi.org/10.1038/s42256-025-01053-3}
}

@article{leng2026flora,
  author = {Leng, Sicong and Man, Yunze and Li, Zhiqi and Wang, Jing and Zhang, Yuhe and Punamiya, Ryan and Patki, Siddharth and Zheng, Kaiyuan and Cao, Zi-ang and Yu, Zhiding and Liu, Sifei and Xu, Danfei and Levin, Ben and Kautz, Jan and Zhu, Yuke and Bjorck, Johan and Fan, Linxi},
  title = {{FLORA: An Open Model Suite for Scaling Robotics Data Engines}},
  journal = {arXiv preprint arXiv:2610.31779},
  year = {2026},
  eprint = {2610.31779},
  archiveprefix = {arXiv},
  url = {https://arxiv.org/abs/2610.31779}
}

@inproceedings{wu2025robomind,
  author = {Wu, Kun and Hou, Chengkai and Liu, Jiaming and Che, Zhengping and Ju, Xiaozhu and Yang, Zhuqin and Li, Meng and Zhao, Yinuo and Xu, Zhiyuan and Yang, Guang and Liu, Shichao and Zhang, Shanghang and Tang, Jian},
  title = {{RoboMIND: Benchmark on Multi-Embodiment Intelligence Normative Data for Robot Manipulation}},
  booktitle = {Robotics: Science and Systems XXI},
  year = {2025},
  eprint = {2412.13877},
  archiveprefix = {arXiv},
  url = {https://arxiv.org/abs/2412.13877}
}

@article{lambeta2024digit360,
  author = {Lambeta, Mike and Wu, Tingfan and Sengul, Ali and Most, Victoria Rose and Black, Nolan and Sawyer, Kevin and Mercado, Romeo and Qi, Haozhi and Sohn, Alexander and Taylor, Byron and Tydingco, Norb and Kammerer, Gregg and Stroud, Dave and Khatha, Jake and Jenkins, Kurt and Most, Kyle and Stein, Neal and Chavira, Ricardo and Craven-Bartle, Thomas and Sanchez, Eric and Ding, Yitian and Malik, Jitendra and Calandra, Roberto},
  title = {{Digitizing Touch with an Artificial Multimodal Fingertip}},
  journal = {arXiv preprint arXiv:2411.02479},
  year = {2024},
  eprint = {2411.02479},
  archiveprefix = {arXiv},
  url = {https://arxiv.org/abs/2411.02479}
}

@article{li2026supertac,
  author = {Li, Shou-Jie and Wu, Tong and Xu, Jianle and Huang, Yan and Zhang, Zongwen and Zhao, Hong-Fa and Xu, Qing-Hao and Wang, Zi-Han and Ye, Linqi and Yang, Yang and Lyu, Chuqiao and Mu, Shi-Long and Wang, Xue-Qian and Xie, Zhao-Qian and Wu, Chang-Sheng and Yu, Xin-Ge and Ding, Wen-Bo},
  title = {{Biomimetic multimodal tactile sensing enables human-like robotic perception}},
  journal = {Nature Sensors},
  volume = {1},
  pages = {52--62},
  year = {2026}
}

@article{li2025vitaminb,
  author = {Li, Chuanyu and Liu, Chaoyi and Wang, Daotan and Zhang, Shuyu and Li, Lusong and Zeng, Zecui and Liu, Fangchen and Xu, Jing and Chen, Rui},
  title = {{ViTaMIn-B: A Reliable and Efficient Visuo-Tactile Bimanual Manipulation Interface}},
  journal = {arXiv preprint arXiv:2511.05858},
  year = {2025},
  eprint = {2511.05858},
  archiveprefix = {arXiv},
  url = {https://arxiv.org/abs/2511.05858}
}

@article{zhou2026touchanything,
  author = {Zhou, Jianyi and Gao, Ziteng and Hong, Feiyang and Liu, Zirui and Zhang, Guannan and Dai, Weisheng and Zhen, Ruichen and Lyu, Chuqiao and Wu, Haotian and Mao, Yinian and Wang, Xushi and Jiang, Yuxiang and Ding, Wenbo and Yang, Shuo},
  title = {{TouchAnything: A Dataset and Framework for Bimanual Tactile Estimation from Egocentric Video}},
  journal = {arXiv preprint arXiv:2605.13083},
  year = {2026},
  eprint = {2605.13083},
  archiveprefix = {arXiv},
  url = {https://arxiv.org/abs/2605.13083}
}

@article{bao2026ego2real,
  author = {Bao, Ange and Zhang, Haishan and Xie, Lingzi and Li, Shuang and Zhao, Pei and Shi, Ling and Huang, Bidan},
  title = {{Ego2Real: Learning Bimanual Dexterous Manipulation from Egocentric Visuo-Tactile Demonstrations}},
  journal = {arXiv preprint arXiv:2611.32101},
  year = {2026},
  eprint = {2611.32101},
  archiveprefix = {arXiv},
  url = {https://arxiv.org/abs/2611.32101}
}

@article{yin2026osmo,
  author = {Yin, Jessica and Qi, Haozhi and Wi, Youngsun and Kundu, Sayantan and Lambeta, Mike and Yang, William and Wang, Changhao and Wu, Tingfan and Malik, Jitendra and Hellebrekers, Tess},
  title = {{OSMO: Open-Source Tactile Glove for Human-to-Robot Skill Transfer}},
  journal = {IEEE Robotics and Automation Letters},
  volume = {11},
  number = {7},
  pages = {8347--8354},
  year = {2026},
  eprint = {2512.08920},
  archiveprefix = {arXiv},
  url = {https://arxiv.org/abs/2512.08920}
}

@article{guan2026tactus,
  author = {Guan, Li and Granberry, Rachael and Aseeri, Sahar and Rostami, Sahar and Niehues, Taylor and Marri, Sai Dhanooshi and others},
  title = {{Tactus: Tactile \& Pose Sensing Glove for Natural Dexterity Data Collection}},
  journal = {arXiv preprint arXiv:2610.39076},
  year = {2026},
  eprint = {2610.39076},
  archiveprefix = {arXiv},
  url = {https://arxiv.org/abs/2610.39076}
}

@article{zheng2026egoscale,
  author = {Zheng, Ruijie and Niu, Dantong and Xie, Yuqi and Wang, Jing and Xu, Mengda and Jiang, Yunfan and Casta\~{n}eda, Fernando and Hu, Fengyuan and Tan, You Liang and Fu, Letian and Darrell, Trevor and Huang, Furong and Zhu, Yuke and Xu, Danfei and Fan, Linxi},
  title = {{EgoScale: Scaling Dexterous Manipulation with Diverse Egocentric Human Data}},
  journal = {arXiv preprint arXiv:2602.16710},
  year = {2026},
  eprint = {2602.16710},
  archiveprefix = {arXiv},
  url = {https://arxiv.org/abs/2602.16710}
}

@article{luo2026beingh07,
  author = {Luo, Hao and Zhang, Wanpeng and Feng, Yicheng and Zheng, Sipeng and Xu, Haiweng and Xu, Chaoyi and Xi, Ziheng and Fu, Yuhui and Lu, Zongqing},
  title = {{Being-H0.7: A Latent World-Action Model from Egocentric Videos}},
  journal = {arXiv preprint arXiv:2605.00078},
  year = {2026},
  eprint = {2605.00078},
  archiveprefix = {arXiv},
  url = {https://arxiv.org/abs/2605.00078}
}

@article{xi2026tactohand,
  author = {Xi, Ziheng and Li, Weibo and Yu, Jiayi and Zheng, Sipeng and Zhang, Wanpeng and Xu, Haiweng and Luo, Hao and Mao, Chuan and Lu, Zongqing},
  title = {{TactoHand: Learning Geometry-Based Dense Hand-Surface Interaction Fields from Video}},
  journal = {arXiv preprint arXiv:2610.39585},
  year = {2026},
  eprint = {2610.39585},
  archiveprefix = {arXiv},
  url = {https://arxiv.org/abs/2610.39585}
}

@article{wardcherrier2018tactip,
  author = {Ward-Cherrier, Benjamin and Pestell, Nicholas and Cramphorn, Luke and Winstone, Benjamin and Giannaccini, Maria Elena and Rossiter, Jonathan and Lepora, Nathan F.},
  title = {{The TacTip Family: Soft Optical Tactile Sensors with 3D-Printed Biomimetic Morphologies}},
  journal = {Soft Robotics},
  volume = {5},
  number = {2},
  pages = {216--227},
  year = {2018},
  doi = {10.1089/soro.2017.0052},
  url = {https://doi.org/10.1089/soro.2017.0052}
}

@article{sundaram2019stag,
  author = {Sundaram, Subramanian and Kellnhofer, Petr and Li, Yunzhu and Zhu, Jun-Yan and Torralba, Antonio and Matusik, Wojciech},
  title = {{Learning the signatures of the human grasp using a scalable tactile glove}},
  journal = {Nature},
  volume = {569},
  pages = {698--702},
  year = {2019},
  doi = {10.1038/s41586-019-1234-z},
  url = {https://doi.org/10.1038/s41586-019-1234-z}
}

@inproceedings{bhirangi2025anyskin,
  author = {Bhirangi, Raunaq M. and Pattabiraman, Venkatesh and Erciyes, Enes and Cao, Yifeng and Hellebrekers, Tess and Pinto, Lerrel},
  title = {{AnySkin: Plug-and-play Skin Sensing for Robotic Touch}},
  booktitle = {IEEE International Conference on Robotics and Automation (ICRA)},
  pages = {16563--16570},
  year = {2025},
  eprint = {2409.08276},
  archiveprefix = {arXiv},
  doi = {10.1109/ICRA55743.2025.11128638},
  url = {https://doi.org/10.1109/ICRA55743.2025.11128638}
}

@inproceedings{huang2024vitac,
  author = {Huang, Binghao and Wang, Yixuan and Yang, Xinyi and Luo, Yiyue and Li, Yunzhu},
  title = {{3D-ViTac: Learning Fine-Grained Manipulation with Visuo-Tactile Sensing}},
  booktitle = {Proceedings of the 8th Conference on Robot Learning (CoRL)},
  year = {2024},
  eprint = {2410.24091},
  archiveprefix = {arXiv},
  url = {https://arxiv.org/abs/2410.24091}
}

@inproceedings{liu2025forcemimic,
  author = {Liu, Wenhai and Wang, Junbo and Wang, Yiming and Wang, Weiming and Lu, Cewu},
  title = {{ForceMimic: Force-Centric Imitation Learning with Force-Motion Capture System for Contact-Rich Manipulation}},
  booktitle = {IEEE International Conference on Robotics and Automation (ICRA)},
  year = {2025},
  eprint = {2410.07554},
  archiveprefix = {arXiv},
  url = {https://arxiv.org/abs/2410.07554}
}

@inproceedings{fang2024airexo,
  author = {Fang, Hongjie and Fang, Hao-Shu and Wang, Yiming and Ren, Jieji and Chen, Jingjing and Zhang, Ruo and Wang, Weiming and Lu, Cewu},
  title = {{AirExo: Low-Cost Exoskeletons for Learning Whole-Arm Manipulation in the Wild}},
  booktitle = {IEEE International Conference on Robotics and Automation (ICRA)},
  year = {2024},
  eprint = {2309.14975},
  archiveprefix = {arXiv},
  url = {https://arxiv.org/abs/2309.14975}
}

@inproceedings{zhang2025doglove,
  author = {Zhang, Han and Hu, Songbo and Yuan, Zhecheng and Xu, Huazhe},
  title = {{DOGlove: Dexterous Manipulation with a Low-Cost Open-Source Haptic Force Feedback Glove}},
  booktitle = {Robotics: Science and Systems XXI},
  year = {2025},
  eprint = {2502.07730},
  archiveprefix = {arXiv},
  url = {https://arxiv.org/abs/2502.07730}
}

@inproceedings{delpreto2022actionsense,
  author = {DelPreto, Joseph and Liu, Chao and Luo, Yiyue and Foshey, Michael and Li, Yunzhu and Torralba, Antonio and Matusik, Wojciech and Rus, Daniela},
  title = {{ActionSense: A Multimodal Dataset and Recording Framework for Human Activities Using Wearable Sensors in a Kitchen Environment}},
  booktitle = {Advances in Neural Information Processing Systems (NeurIPS) Datasets and Benchmarks Track},
  year = {2022},
  url = {https://action-sense.csail.mit.edu}
}

@inproceedings{fang2024rh20t,
  author = {Fang, Hao-Shu and Fang, Hongjie and Tang, Zhenyu and Liu, Jirong and Wang, Chenxi and Wang, Junbo and Zhu, Haoyi and Lu, Cewu},
  title = {{RH20T: A Comprehensive Robotic Dataset for Learning Diverse Skills in One-Shot}},
  booktitle = {IEEE International Conference on Robotics and Automation (ICRA)},
  year = {2024},
  eprint = {2307.00595},
  archiveprefix = {arXiv},
  url = {https://arxiv.org/abs/2307.00595}
}

@article{damen2022epickitchens,
  author = {Damen, Dima and Doughty, Hazel R. and Farinella, Giovanni Maria and Furnari, Antonino and Kazakos, Evangelos and Ma, Jian and Moltisanti, Davide and Munro, Jonathan P. N. and Perrett, Toby J. and Price, Will and Wray, Michael},
  title = {{Rescaling Egocentric Vision: Collection, Pipeline and Challenges for EPIC-KITCHENS-100}},
  journal = {International Journal of Computer Vision},
  volume = {130},
  number = {1},
  pages = {33--55},
  year = {2022},
  eprint = {2006.13256},
  archiveprefix = {arXiv},
  doi = {10.1007/s11263-021-01531-2},
  url = {https://doi.org/10.1007/s11263-021-01531-2}
}

@inproceedings{kareer2025egomimic,
  author = {Kareer, Simar and Patel, Dhruv and Punamiya, Ryan and Mathur, Pranay and Cheng, Shuo and Wang, Chen and Hoffman, Judy and Xu, Danfei},
  title = {{EgoMimic: Scaling Imitation Learning via Egocentric Video}},
  booktitle = {IEEE International Conference on Robotics and Automation (ICRA)},
  year = {2025},
  eprint = {2410.24221},
  archiveprefix = {arXiv},
  url = {https://arxiv.org/abs/2410.24221}
}

@article{mooney1940theory,
  author = {Mooney, M.},
  title = {{A Theory of Large Elastic Deformation}},
  journal = {Journal of Applied Physics},
  volume = {11},
  number = {9},
  pages = {582--592},
  year = {1940},
  doi = {10.1063/1.1712836},
  url = {https://doi.org/10.1063/1.1712836}
}

@article{rivlin1948large,
  author = {Rivlin, R. S.},
  title = {{Large Elastic Deformations of Isotropic Materials. IV. Further Developments of the General Theory}},
  journal = {Philosophical Transactions of the Royal Society of London. Series A, Mathematical and Physical Sciences},
  volume = {241},
  number = {835},
  pages = {379--397},
  year = {1948},
  doi = {10.1098/rsta.1948.0024},
  url = {https://doi.org/10.1098/rsta.1948.0024}
}

\end{document}